\pdfoutput=1
\documentclass[11pt]{article}
\usepackage[letterpaper,margin=1in]{geometry}
\usepackage[T1]{fontenc}
\usepackage{lmodern}
\usepackage{amsmath,amssymb,amsthm}
\usepackage[numbers,square]{natbib}
\usepackage{hyperref}
\hypersetup{pdfauthor={Juan Xia},hidelinks,pdftitle={When Pairwise Separation Overstates Binary Decision Learnability under Sparse Low-Rank Observations}}
\newtheorem{theorem}{Theorem}
\newtheorem{lemma}[theorem]{Lemma}
\newtheorem{proposition}[theorem]{Proposition}

\theoremstyle{definition}

\theoremstyle{remark}

\title{When Pairwise Separation Overstates Binary Decision Learnability under Sparse Low-Rank Observations}
\author{Juan Xia}
\date{December 2026}
\begin{document}
\maketitle
\begin{abstract}
We study the limits of learning a binary decision from incomplete low-rank reference measurements, noisy anchors, calibration and response observations. The target is the sign of a scalar contrast. Conditional on the observed mask, we measure learnability by the best worst-case improvement over random guessing, rather than by reconstruction accuracy. In a calibrated rank-two Gaussian model under the stated unit-row, anchor and observation-count conditions, two masks have identical labeled row and column counts, the same one-entry ambiguity-erasure cost and minimum opposing-mean distances of order $N^{-1}$ for $N$ rows, yet their minimax gains have orders $N^{-1}$ and $N^{-3/2}$. Both risks approach one half. Matching bounds combine latent-assignment mixtures with mask-aware randomized determinant votes, and yield a computable observation-design score for the two-column family. With known exact loading sharing and independent sampling in the specified bounded-budget regime near half coverage, the gain is of order $(C-N/2)_+/N^{3/2}$ with high probability, where $C$ is the largest row-component size. With anchor coverage and known exact sharing, we characterize exact ambiguity for a fixed number of specified blocks when every other block hits fewer rows than the rank. In a regular three-block family, exact pairwise distance can reverse the ordering of minimax gains even at a fixed optimal capacity-erasure profile. These results give model-specific limits and constructive decision rules for learning with incomplete observations; they do not establish supervised generalization or a general separation between simple and composite testing.
\end{abstract}
\noindent\textbf{Keywords:} learning with missing observations, binary decision rules, minimax risk, low-rank models, observation design.
\section{Introduction}
When a decision rule uses an incomplete low-rank representation,
the availability of measurements can constrain its accuracy even
before any particular estimator or architecture is selected.
We study a concrete binary learning task: infer whether a calibrated
level exceeds a response using an incomplete matrix of reference
measurements and noisy side information. If two panels have the same
number of measurements in each row and column, and their closest
opposite-label signals are equally separated in order, can a learner
nevertheless face different fundamental limits?

Here learning means constructing a rule from the observed measurements
and mask to predict one unknown binary target, under conditional
worst-case zero-one loss. There is no separate labeled training set.
Our objective is not to reconstruct the matrix or to fit a classifier
with a population generalization guarantee. We ask how the observation
design controls the best attainable decision accuracy, and construct
mask-dependent rules that achieve the stated rates.

Consider a rank-two Gaussian model with $N=2n$ unit rows and the
anchor and count conditions of Section~\ref{sec:gap107}. Two columns
hit $n+r$ and $n$ rows, respectively, with $1\le r\le n$. Each
remaining column hits at most one row. Give each column its own
block. The smaller hit set can lie inside the larger one or meet
it in only $r$ rows. In both designs we can fill the other columns
so that even the labeled marginal counts agree.

For a mask $M$, write $G_M=1/2-R_M$ for the gain over guessing
under minimax error $R_M$. If $H_M$ is half the infimum distance
between opposite means, the Gaussian pair bound gives $G_M\le\Phi(H_M)-1/2$.
Theorem~\ref{thm:bridge107} gives the comparison below. Deletions count the fewest
reference entries one must erase to make opposite signs indistinguishable.
\begin{center}
\begin{tabular}{lccc}
Hit sets & Deletions & Half-distance $H_M$ & Gain $G_M$\\ \hline
Nested & $r$ & $\asymp\sqrt r/N$ & $\asymp r/N^{3/2}$\\
Minimum overlap & $r$ & $\asymp\sqrt r/N$ & $\asymp\sqrt r/N$
\end{tabular}
\end{center}
At $r=1$ the risks both tend to $1/2$, yet the gains differ by
a factor of order $\sqrt N$. Any positive prediction using only the
counts and deletion cost has multiplicative error $\Omega(N^{1/4})$
on at least one design. The geometric mean of the rates attains this order (Section~\ref{sec:attain172}).

\paragraph{Where the information resides.}
In the nested design, balance forces some mass in a second latent
direction within the larger column. Its location can be hidden among
many rows even after the learner sees the noisy anchors. In the other
design, each shared row supplies a known starting point for comparisons
across the union of the two columns. Its direction is still unknown.
A randomized pairing extracts enough information to attain the pair
bound up to constants. Theorems~\ref{thm:one107} and~\ref{thm:bridge107}
quantify how uncertainty about location affects the sign decision.

\paragraph{What happens under random sampling?}
Join rows observed in the same block of columns with a shared loading.
At rank two with unit rows, known blocks and full anchor coverage,
opposite signs can have identical laws exactly when no component
exceeds $N/2$ rows, for large $N$.
Even two connected fixed masks can have different gain rates. Theorem~\ref{thm:window108}
identifies a random regime where the excess over half coverage
does determine the rate with high probability. The transition occurs
when a giant component already occupies a macroscopic fraction of the
rows. A limit law for the component size \cite{dong2022clt} still leaves
open how to use its edges in a test. We construct weighted matchings that retain the information
in weakly attached rows.

\paragraph{What survives at higher rank?}
When $K\ge3$, two overlapping blocks can connect every row and each
still miss a direction. For instance, take $n$ copies of each of $K$
orthogonal directions. Let one block miss only the first direction and
the other miss only the last. Equation~\eqref{eq:lift105} gives identical
laws for opposite signs with a suitable choice of axes.
Theorem~\ref{thm:cap110} gives a criterion for exact ambiguity for any
fixed number of specified blocks. Theorem~\ref{thm:product110} computes
the positive rate in a regular three-block family. Two constraints
compete, and a larger exact $H_M$ can accompany a smaller gain even
when the entire optimal capacity-erasure curve is fixed.

\paragraph{Relation to learning with incomplete observations.}
In supervised prediction with missing covariates, Le Morvan et al.
\cite{morvan2020missing} show that a linear fully observed model can
induce a nonlinear optimal predictor, with interactions involving
missingness patterns in their Gaussian setting. Their objective is
prediction from labeled examples with missing covariates. Sell, Berrett
and Cannings \cite{sell2024missing} derive minimax excess-risk rates
for nonparametric binary classification with missing features, using
ANOVA structure and a labeled training sample. Our loss and source of
information are different: we have no labeled sample, and the mask
indexes a structured experiment whose
unknown target is the sign of a calibrated contrast. The results below
quantify decision accuracy conditional on that mask, rather than
excess risk relative to a Bayes classifier on new examples. For a
restricted but explicit family, the bounds also provide a score
computed from the observation layout that is comparable to the
optimal guaranteed advantage. Such a score concerns information
available to a decision rule, not the prediction performance of an
arbitrary trained model.

\paragraph{Relation to statistical testing.}
A gap between pairwise and composite testing is elementary.
In standard Gaussian noise, test zero against the $2^s$ vectors
with coordinates $\pm a/\sqrt s$, $0<a\le1$. Every opposing pair
is distance $a$ apart. The uniform mixture has chi-square divergence
$\cosh(a^2/s)^s-1=O(a^4/s)$ from the null, so guaranteed gain
is at most $O(a^2/\sqrt s)$. Geometry also affects separation at
fixed error for convex nulls \cite{blanchard2018} and nested cones
\cite{wei2019cones}. Our question is more specific: can the observation pattern change
the order of the gain even when the marginal counts and the order
of the closest-pair distance agree? The matching bounds in
Theorems~\ref{thm:one107} and~\ref{thm:bridge107} answer this for
explicit legal masks, not for arbitrary composite tests.

For convex Gaussian mean sets the nearest-pair test is optimal
\cite[Sec.~2.3.1]{goldenshluger2015testing}. In our model the mean
hulls intersect, ruling out a single deterministic affine threshold
(Appendix~\ref{sec:pairs109}). Mixing the observation laws preserves
information that convexifying the means loses. We use classical
mixture arguments \cite{cailow2011,caiwu2014} while retaining the
anchors and exact balance in every alternative. Guarantees for unions
of convex sets \cite{goldenshluger2015testing,juditsky2020union} and
optimal recovery \cite{donoho1994} concern different geometric
assumptions or losses (Section~\ref{sec:compare173}).

Matrix completion asks which entries can be reconstructed
\cite{bhojanapalli2014universal,kiraly2015algebraic,chatterjee2019completion}.
Deterministic sampling criteria for finite or unique completion
are already available \cite{pimentel2015deterministic}.
Chen, Xi and Yu \cite{chenxi2025} relate entrywise recovery to
connectivity, resistance and paths. Here the unknown sign involves
a calibration and a response observed through separate channels.
Our earlier paper \cite{paper1} concerns prediction of a new arm's
held-out outcomes, with clipped normalized squared-error loss and expected minimax risk. Its two information quantities
control representation and new-arm estimation. Here the target is
the sign of a contrast of two scalars, with separate calibration,
anchor and response channels. We condition on the realized mask before
taking the worst parameter and use unweighted sign error outside a
margin. Neither the earlier prediction bounds nor its experiments are
used to establish the results below. Value-weighted regret under partial
identification \cite{montiel2026,yata2021} is also a different loss,
although on a fixed-gap slice the two losses are proportional.

\section{Model and a two-point bound}\label{sec:group105}
\paragraph{Experiment.}
Fix an integer $K\ge2$ and a known bound $R\ge1$. Let $N=Kn$.
An unknown matrix $V$ with rows $v_i^{\mathsf T}$ satisfies
\begin{equation}\label{eq:cap105}
 V^{\mathsf T}V=nI_K,\qquad \max_i\|v_i\|\le R .
\end{equation}
Thus $U=V/\sqrt n$ has orthonormal columns. At $R=1$ all row
norms of $V$ are one. For $R>1$ even zero rows are allowed.
Let $c=\sqrt K$. All retained observations are independent normals
of variance one given the mask and the parameter. The table gives their means and counts.
\begin{center}
\begin{tabular}{lll}
Channel & Mean & Observations\\ \hline
Reference & $v_i^{\mathsf T}F_j/\sqrt n$ & each $(i,j)$ with probability $p$\\
Calibration & $(1+u)F_{j1}$ & one $Y_j$ per column\\
Anchor & $c v_{ik}/\sqrt n$ & $B$ trials per $(i,k)$, each kept with probability $p_a$\\
Response & $1+v$ & $l$ replicates
\end{tabular}
\end{center}
Here $1\le i\le N$, $1\le j\le m$, $1\le k\le K$. The scalar $v$
is distinct from the row vectors $v_i$. All mask bits are independent
of each other and the noise. Write
\[
 L=mp\to\infty,\quad l=\lfloor L\rfloor,\quad
 n/L\to\tau>0,\quad J=Bp_a,\quad J/L\to\gamma>0,\quad p\to p_0.
\]
Here $\tau,\gamma$ are finite and $p_0\in[0,1]$. We test the sign
of $u-v$ at $|u-v|\ge\Delta$, where
\[
 \Delta=\kappa\sqrt{1/l+(1+p)/(KL)},\qquad
 |u|,|v|,\max_j\|F_j-ce_1\|\le\epsilon,\qquad
 \epsilon\to0,\quad\sqrt L\,\epsilon\to\infty
\]
and $\kappa>0$ is fixed. Calibration alone confounds $u$ with $F_{j1}$.
The anchors locate the reference rows in noisy coordinates. The learner
sees all four channels and the mask $M$ of retained entries.
Let $D_M$ denote the concatenated retained observations and
$y(\theta)=\operatorname{sgn}(u-v)\in\{-1,+1\}$ the single
unknown target label. A mask-aware decision rule maps $(M,D_M)$,
possibly using independent randomness, to $\{-1,+1\}$.
The loss is the indicator of an incorrect label.

A known partition $\mathcal P$ groups columns into blocks of sizes $h_b$.
A block hits a row if it retains an entry there. In block $b$,
$\|F_j-z_b\|\le\xi$ for some unknown center $z_b$. Our main results
assume exact sharing ($\xi=0$). The class $\Theta$ includes the margin
and all the above constraints.
For a decision $\delta$ let $e_\theta(\delta,M)$ be the conditional
error on mask $M$, and put
\begin{equation}\label{eq:risks105}
 R_M=\inf_\delta\sup_{\theta\in\Theta}e_\theta(\delta,M),\qquad
 R_{\mathrm{pre}}=\inf_\delta\sup_{\theta\in\Theta}E_M e_\theta(\delta,M).
\end{equation}
Both rules see $M$. Only $R_M$ lets the worst parameter depend on $M$.
Thus $R_{\mathrm{pre}}\le E_M R_M$. We study $R_M$. Randomization is
allowed. For $l\ge2$ it can also be implemented without external
randomness: the response sample mean is sufficient for $v$, and the
standardized difference of two responses is independent of the full
sample mean and all other channels. Its standard normal cdf is uniform;
its binary digits supply independent streams. Replacing a randomized
rule by its conditional action probability given the sufficient data
therefore preserves its errors.
Our measure of testing power is $G_M=1/2-R_M$.
Equivalently, the optimal guaranteed conditional decision accuracy is
$1/2+G_M$. We use learnability only in this decision-theoretic sense;
a positive but vanishing gain does not imply consistent classification.
For the random masks in Section~\ref{sec:window108} define
\begin{equation}\label{eq:weight105}
 \alpha=Np,\qquad
 w=\sum_{b\in\mathcal P}\frac{h_b}{m}
       \min\{1,(\alpha h_b)^{K-1}\}.
\end{equation}
At rank two, $Lw$ measures the sampling budget weighted by
the opportunity for a second row to appear in the same block.

Write $\Phi$ and $\phi$ for the standard normal cdf and density.
We use $\asymp$ for two-sided bounds up to positive constants
independent of the mask and size under the stated assumptions.

\paragraph{How a missing direction hides the sign.}
Take $n$ copies of each of $K$ orthonormal directions $w_k$ with
$e_1^{\mathsf T}w_k=1/\sqrt K$. Complete the flat first column to an
orthogonal matrix to obtain them. In each block $b$, let $k(b)$ be a
least-hit direction counting all retained entries, and $r_b$ its
count. For the two signs use $u_\pm=\pm\Delta$, $v=0$ and
\begin{equation}\label{eq:lift105}
 F_j^\pm=ce_1+c\big\{(1\pm\Delta)^{-1}-1\big\}\sqrt K\,w_{k(b)}
 \qquad (j\in b).
\end{equation}
The perturbation is at most $K\Delta/(1-\Delta)=o(\epsilon)$.
Calibration means equal $c$ and only the selected entries differ.
The half-distance $H$ of this pair satisfies $H\ge H_M$ and
\begin{equation}\label{eq:dist105}
 H^2=\frac{K^2\Delta^2}{n(1-\Delta^2)^2}\sum_b r_b,
 \qquad G_M\le\Phi(H)-1/2 .
\end{equation}

At $K=2$ join rows hit by a common block. Let $b_M$ be the fewest
reference deletions leaving every component of size at most $n$.
For $R=1$, known exact sharing, large $n$ and an anchor per row and
coordinate, this is the cost of matching opposite laws (Section~\ref{sec:edit106}).
See Proposition~\ref{prop:anchor144} for the anchor-free case.

\section{When the nearest pair overstates testing power}\label{sec:gap107}

We first fix the mask. Any block hitting fewer than $K$ rows leaves
a direction available for a loading correction.

Write $H_M$ for half the infimum Euclidean distance between
opposite mean vectors in the four channels. Testing any such pair gives $G_M\le\Phi(H_M)-1/2$. Throughout this section $\xi=0$,
the partition is known and every per-coordinate anchor count lies
between $c_1 n$ and $C_1 n$ for fixed positive constants. Each
row has at most $C_1 n$ retained reference entries in total.
The original conditions on $L,n,\Delta,\epsilon$ remain in force.
The mask is fixed unless a sampling law is stated.

\begin{theorem}[one informative block]\phantomsection\label{thm:one107}
Fix $K\ge2$ and $R\ge1$. A distinguished block hits $d$ distinct
rows in at most $C_2 N$ entries for fixed $C_2$. Every other block
hits fewer than $K$ distinct rows. Define the excess
\[
 r=\big(n-R^2(N-d)\big)_+ .
\]
If $r=0$, then $H_M=G_M=0$ for all sufficiently large sizes.
For every $0<r\le n$, uniformly over such designs,
\begin{equation}\label{eq:one107}
 H_M\asymp\frac{\sqrt r}{N},\qquad
 G_M\asymp\frac{r}{N^{3/2}} .
\end{equation}
Constants may depend on the fixed cap $R$. At $R=1$,
$r=(d-(K-1)n)_+$ is an integer. The attaining randomized rule
uses linear work in $N$ at fixed rank after data aggregation.
\end{theorem}

\begin{theorem}[two halves with observed bridges]\phantomsection\label{thm:bridge107}
Let $K=2$ and $R=1$. Two blocks hit disjoint sets of $n$ rows
each, once per row. There are $1\le r\le n$ additional blocks each
hitting one row in each half once, with distinct endpoints across
these bridges. All remaining blocks hit at most one row. Then
\begin{equation}\label{eq:bridge107}
 b_M=r,\qquad H_M\asymp G_M\asymp\sqrt r/N .
\end{equation}
A single block with $n+r$ distinct rows hit once each and otherwise
single-row blocks has the same $b_M=r$. The ratio of advantages
is therefore of order $\sqrt{N/r}$.
Alternatively, take two single-column blocks with hit sets $I,J$
of sizes $n+r,n$, and all other blocks hitting at most one row.
Write $t=|I\cap J|$ and $k=n+r-t$. Uniformly for $r\le t\le n$,
\[
 b_M=\min(t,k),\quad H_M\asymp\sqrt{\min(t,k)}/N,\quad
 G_M\asymp\min\{k/N^{3/2},\sqrt t/N\}.
\]
The two-column designs can match labeled row and column counts.
At $t=r$ the gain is of order $\sqrt{N/r}$ times that at $t=n$.
\end{theorem}

For the two-column comparison take singleton blocks, $L=n$, $m=N^4$
and $p=n/m$. Fill each row to $n$ observations with fresh singleton
columns. The number of filler columns is $Nn-2n-r$ for either overlap,
so their labels can agree. These masks need not be typical.

\subsection{Why the exceptional direction is hard to find}
For the single block fill the first $K-1$ directions with
$n$ unit rows each. Place as much mass as possible in the last
direction on the missed rows, leaving mass $r$ to hide among the
observed rows. For $r>0$ put $q=\lceil r\rceil$, $\rho=\sqrt{r/q}$.
Section~\ref{sec:pairs109} constructs $q$ disjoint pools of sizes
$s\gtrsim N/q$, each containing one exceptional row of length
$\rho$ in the last direction. Use a fixed orientation at $R=1$
and a fair independent orientation at $R>1$. Correct along that
direction in the informative block. The construction gives
$H_M\lesssim\sqrt r/N$. For the reverse bound, the hit-row
Gram matrix has smallest eigenvalue at least $r$ by \eqref{eq:cap105}.
Anchors control the difference of the two frames, and calibration
and response force loading separation of order $\Delta$ whenever
the full mean distance is small. The references then imply
$H_M\gtrsim\sqrt r\,\Delta/\sqrt n$. See Section~\ref{sec:mix172}.

\paragraph{Likelihood calculation.}
Choose independently across pools with the same prior under both
signs. The observations outside them have a common law. Within a
pool take the product background law $P_0$ of the ordinary or zero
rows. Include all their reference and anchor entries. Write
$L_{i,\pm}$ for the exceptional likelihood ratio on row $i$
with orientation averaged as specified, and $D_i=L_{i,+}-L_{i,-}$.
We claim
\begin{equation}\label{eq:mom107}
 E_0D_i=0,\quad E_0 L_{i,-}^{-1}=O(1),\qquad
 E_0D_i^2+E_0(D_i^2/L_{i,-})=O(\rho^4/N^2).
\end{equation}
At $R=1$ we have $\rho=1$. The two Gaussian shifts relative
to the background have bounded norms by the count conditions and
differ by $O(1/N)$. For likelihoods $L_a$ of unit-covariance
Gaussian shifts, $E_0 L_a L_b=\exp(a^{\mathsf T}b)$, so the
likelihood map is Lipschitz in $L^2(P_0)$ on bounded balls.
Also $E_0L_b^{-1}=\exp(\|b\|^2)$ and
$E_0[(L_a-L_b)^2/L_b]=\exp(\|a-b\|^2)-1$.

For $R>1$ the background is zero. The orientation mixture has
likelihood
\[
 J_a(x)=e^{-\|a\|^2/2}\cosh(a^{\mathsf T}x).
\]
The two shift norms are $O(\rho)$, with difference $O(\rho/N)$.
Here the total row count controls the ordinary references and
the bounded multiplicity controls the difference.
The likelihood is bounded below by a positive constant and
$\|J_a\|_2^2=\cosh(\|a\|^2)$. Differentiating
$E_0J_aJ_b=\cosh(a^{\mathsf T}b)$ in a unit direction in each
argument and setting $b=a$ bounds the squared derivative norm by
$\sinh(\|a\|^2)+\|a\|^2\cosh(\|a\|^2)=O(\rho^2)$ along the
segment. This proves \eqref{eq:mom107}, even for arbitrarily
small positive excess.

The pool densities relative to $P_0$ are $s^{-1}\sum_i L_{i,\pm}$.
By convexity of the reciprocal the pool chi-square divergence
is at most
\begin{equation}\label{eq:pool107}
 s^{-3}\sum_{i,j,k} E_0[D_iD_j/L_{k,-}]=O(\rho^4/(sN^2)).
\end{equation}
Terms with $i\ne j$ vanish by centering and independence, even
when $k=i$ or $k=j$. Multiplying one plus these divergences over
the independent pools gives total chi-square divergence
$O(q^2\rho^4/N^3)=O(r^2/N^3)$. The equal-prior advantage is half
the total variation distance, giving $G_M\lesssim r/N^{3/2}$.
Composite testing and sparse mixtures are classical tools
\cite{cailow2011,caiwu2014}. Here the allocation enforces the frame
constraints exactly and accounts for the available side information.

\subsection{A bounded test with no additive approximation error}\label{sec:bounded107}

\begin{lemma}[independent tuple votes]\phantomsection\label{lem:weighted107}
Write $V_g$ for the matrix of rows in tuple $g$. Take $1\le T\le C N$ tuples of $K$ distinct rows each. Each
tuple uses one reference per row and one calibration, all within
a common block. Suppose each row occurs in at most $C$ tuples.
There is a randomized test with advantage at each admissible
parameter at least
\begin{equation}\label{eq:votes107}
 \frac{c_4}{N\sqrt T}\sum_g\det(V_g)^2.
\end{equation}
Fair dummy votes with zero determinant are allowed.
\end{lemma}
\begin{proof}
Fix the tuples independently of the observed values. Make independent
Gaussian copies where needed by data thinning \cite{neufeld2024}.
Explicitly, for $Z\sim\mathcal N(\mu,\sigma^2)$ requested $j$ times,
return $Z+\sqrt j\,\sigma(G_i-\bar G)$ for $j$ independent standard
normals $G_i$ drawn independently of $Z$. These variables have mean
$\mu$, variance $j\sigma^2$ and zero cross-covariances. Use independent
randomness for each original scalar. No parameter is needed.

For each tuple form two independent square matrices with means
\[
 M_1=V_g,\qquad
 M_2=\begin{pmatrix}
 V_g&V_g F/\sqrt n\\
 (1+v)e_1^{\mathsf T}&(1+u)F_1/\sqrt n
 \end{pmatrix}.
\]
Use two copies of anchor averages scaled by $\sqrt n/c$ for the $V_g$
entries, raw references for the last column above the bottom row,
a response average in the bottom left and a calibration divided
by $\sqrt n$ in the bottom right. Start the other bottom entries
at zero. Each rescaled anchor has bounded variance and at most
$2C$ requests. References have bounded reuse. The scaled calibration
and response have variances $1/n$ and $1/l$, allowing up to $T$
requests. Pad all entries independently with centered Gaussian
noise to achieve a common variance within each row, including
the initially zero entries. Use any known row variances bounded
above and bounded away from zero that dominate the input variances.
Let $S_j$ be the diagonal matrix of row standard deviations in
matrix $j$. After division by these scales the observations have
the form $S_j^{-1}M_j+Z_j$ with independent standard normal entries
in $Z_j$. The row divisions do not affect determinant signs.

\paragraph{A Gaussian identity.}
For a $k$ by $k$ standard Gaussian noise matrix $Z$ and any
deterministic $M$,
\begin{equation}\label{eq:ball107}
 E\operatorname{sgn}\det(M+Z)=\det(M)\,J_k(M),\quad
 J_k(M)=(2\pi)^{-k/2}\int_{\|y\|<1}\exp(-\|My\|^2/2)\,dy .
\end{equation}
To verify this, put $X=M+Z$. For almost every realization,
\[
 \operatorname{sgn}\det X=(2\pi)^{-k/2}
       \int_{\mathbb R^k}\det X\,\exp(-\|Xx\|^2/2)\,dx.
\]
The absolute integral including the prefactor is one by change
of variables, justifying Fubini. At fixed $x$ complete the square
in each independent row. The normalizing factor of the weight is
$(1+\|x\|^2)^{-k/2}\exp\{-\|Mx\|^2/(2(1+\|x\|^2))\}$.
The weighted distribution has independent rows with mean matrix
$M(I+xx^{\mathsf T})^{-1}$. Multilinearity gives determinant
expectation $\det M/(1+\|x\|^2)$ under this distribution.
The substitution $y=x/\sqrt{1+\|x\|^2}$ has Jacobian determinant
$(1+\|x\|^2)^{-k/2-1}$, giving \eqref{eq:ball107}.

Vote plus when the two observed determinants have the same sign.
Their product of mean determinants before row scaling is
\[
 \det M_1\det M_2=\det(V_g)^2 F_1(u-v)/\sqrt n
\]
by subtracting a linear combination of the first $K$ columns
from the last. Since $J_k$ is bounded above and bounded away
from zero on bounded matrices at fixed dimension, the signed
expectation of the vote is this product times a uniformly positive
bounded factor, even as the frame approaches singularity.
No ball integral needs to be evaluated by the test.

Each vote is correct with probability $1/2+\delta_g$ where
$c_5\det(V_g)^2/N\le\delta_g\le C_5\epsilon/\sqrt n$.
Take a majority, adding one fair vote for even $T$. The
independent-vote bound in Section~\ref{sec:forced169} gives
advantage at least a constant times
$\min\{\sum_g\delta_g/\sqrt T,1\}$, without a small-bias
assumption. Since the sum is $O(T\epsilon/\sqrt n)$ and
$T=O(N)$, this proves \eqref{eq:votes107} for all sufficiently
large sizes. The auxiliary stream is independent of the
response average and the other channels.
\end{proof}

\paragraph{Attaining the rates.}
In Theorem~\ref{thm:one107}, permute the hit rows and take $T=\lfloor d/K\rfloor$
disjoint tuples. By Cauchy--Binet their expected sum of squared determinants
is $T\det(V_I^{\mathsf T}V_I)/\binom dK\gtrsim r$, where $I$ is the hit set.
For $r>0$ the omitted Gram eigenvalues $nx_j$ satisfy
$\sum_jx_j\le 1-r/n$, so $\prod_j(1-x_j)\ge r/n$.

For the two columns in Theorem~\ref{thm:bridge107}, pair each shared row
with its image under a uniform permutation of the union. Each pair
shares a column. Use a fair vote at fixed points. For any shared row
$i$, balance gives $\sum_j\det(V_{ij})^2=n$. At most $n-k$ terms
lie outside the union, each at most one. The expected sum for the
$t$ pairs is therefore at least $tk/(n+k)$. Lemma~\ref{lem:weighted107}
gives gain $\gtrsim k\sqrt t/N^2$. Since $k+t=n+r$, this matches
the smaller of the pair and mixture bounds. Section~\ref{sec:attain172}
also gives the bridge schedule and the matching converses.

\section{Random masks near half coverage}\label{sec:window108}

With $K=2$, $R=1$ and a known partition, join rows hit by the same
block. We draw the mask but still evaluate risk conditional on it.
Let ${\mathcal C}$ be a largest component, $C=|{\mathcal C}|$ and $r=(C-n)_+$.
For block size $h_b$ put $t_b=-h_b\log(1-p)$, $u_b=Nt_b$ and
\[
 \psi=\sum_b t_b(1-e^{-u_b/2}),\qquad
 v_N=\sum_b t_b u_b e^{-u_b/2}(1-e^{-u_b/2}).
\]
These are deterministic. The excess $r$ is observable after
sampling. Write $X\asymp_{\mathbb P}Y$ for nonnegative variables
when, for every $\eta>0$, some $0<a<A<\infty$ give
$aY\le X\le AY$ with probability at least $1-\eta$ eventually.
This convention includes simultaneous zeros.

\begin{theorem}[advantage for unequal blocks]\phantomsection\label{thm:window108}
Let $Lw=O(1)$, $\psi\to\log 2$ and $\xi=0$. For each fixed $h>0$
there are constants $0<c_h<A_h$ such that, except on a set of
masks of probability $O_h(N^{-h})$,
\begin{equation}\label{eq:window108}
 c_h\frac{(C-n)_+}{N^{3/2}}\le G_M\le
 A_h\frac{(C-n)_+}{N^{3/2}} .
\end{equation}
If $\sqrt N(\psi-\log 2)\to z$ and $v_N\to v_*$, then
\[
 \Pr(G_M=0)\longrightarrow \Phi(-z/\sqrt{1+v_*}).
\]
Under these additional crossing-window assumptions, under the
conditional law given $G_M>0$, both $G_M\asymp_{\mathbb P}N^{-1}$
and $H_M/G_M\to\infty$ in probability. For bounded $z_N=\sqrt N(\psi-\log 2)$,
$\Pr(0<NG_M\le t)\asymp t$ uniformly for $K_*/\sqrt N\le t\le1$
with a sufficiently large fixed $K_*$, by \eqref{eq:small163}.
\end{theorem}

In Appendix~\ref{sec:proof106}, $D_n$ counts row thresholds crossed by step $n$.
Given activation times it is binomial. Under the stated convergence,
$2(D_n-n)/\sqrt N\Rightarrow\mathcal N(z,1+v_*)$. The events $C\le n$ and $D_n\le n$
can differ. The disagreement bound \eqref{eq:strip185} and binomial smoothing give
$|\Pr(G_M=0)-\Phi(-z_N/\sqrt{1+v_N})|=O(N^{-1/2})$ for bounded $z_N$
by \eqref{eq:quant147}. A test that discards even $o(N)$ weakly
attached rows may lose the entire excess.

\subsection{A deterministic test from edge weights}

For $C>n$ assign nonnegative weights $a_{ij}$ to the edges of ${\mathcal C}$.
Let $\mathcal L_a$ be their Laplacian, with quadratic form
$\sum_{i<j}a_{ij}(x_i-x_j)^2$. Write $P_{\mathcal C}=I-\mathbf1\mathbf1^{\mathsf T}/C$
and $d_i(a)=\sum_j a_{ij}$. Define
\begin{equation}\label{eq:cost108}
 B({\mathcal C})=\min_{\mathcal L_a\succeq P_{\mathcal C}}
       \left(C^{-1}\sum_{i\in {\mathcal C}}d_i(a)^3\right)^{1/3}.
\end{equation}
The constraint is feasible by scaling any connected spanning graph.
Bounded objective sublevel sets are compact. This convex optimization
uses only the mask. It charges a high load on a few rows through
a third moment instead of imposing a maximum load. Reweighted
spectral gaps and their relation to expansion are studied by
\cite{kwok2022}. Here the choice of cost comes from implementing
a test by a distribution over matchings.

\begin{lemma}[scheduling weighted pairs]\phantomsection\label{lem:match108}
Under the count conditions of Section~\ref{sec:gap107}, for $C>n$
and $\xi=0$,
\[
                 G_M\ \ge\ c_0 r/(N^{3/2} B({\mathcal C})).
\]
Any feasible cost can replace the minimum.
\end{lemma}
\begin{proof}
Write $z_i=e^{2\mathrm i\theta_i}$ for doubled row angles.
Since $\sum_i z_i=0$, $|\sum_{{\mathcal C}}z_i|\le N-C$. Consequently
\begin{equation}\label{eq:energy108}
 4\sum_{i<j}a_{ij}\det(V_{ij})^2
 \ge C-C^{-1}(N-C)^2=2Nr/C ,
\end{equation}
where $V_{ij}$ has rows $i,j$. We applied the constraint to
the real and imaginary parts separately.

Schedule each positive edge for time $a_{ij}$, without simultaneous
incident edges, and write $T(t)$ for the matching size. The
single-horizon construction in Section~\ref{sec:schedule161} gives
\[
 Z=\int\sqrt{T(t)}\,dt\le 6\sqrt C
       \left(C^{-1}\sum_i d_i(a)^3\right)^{1/3}.
\]
The schedule depends only on the mask and weights.

Draw one time with density $\sqrt{T(t)}/Z$. Use
Lemma~\ref{lem:weighted107} on that matching, choosing one
witnessing block per edge in advance. A row occurs at most once
and a calibration can be shared. The density cancels the
$1/\sqrt T$ in the guarantee. This yields at least
$c_2\sum_{i<j} a_{ij}\det(V_{ij})^2/(NZ)$.
Now apply \eqref{eq:energy108}.
\end{proof}

\subsection{Why sparse connections are affordable}

We prove that $B({\mathcal C})=O_{\mathbb P}(1)$ on $n<C\le2N/3$, taking
it as zero off that event for this bound. For the Erd\H{o}s--R\'enyi giant,
Benjamini, Kozma and Wormald \cite{benjamini2014} obtain an expander with attached pieces
of exponentially decaying sizes. Here one block can generate
a whole clique, so we count incidences across a bipartite cut.
The proof uses random incidence deletion to analyze the
original mask. The test itself uses the observed mask.

\paragraph{Connected sets after deletion.}
Call a set $S$ of $s\le N/3$ rows admissible here if some collection
of blocks connects it using only their incidences inside $S$, and
at most $\delta s$ incidences cross the resulting bipartite cut.
Crossings count hits outside $S$ of selected blocks and hits
inside $S$ of unselected blocks. Define $l_i$ as the largest
size of such a set containing $i$, with default one. For a
sufficiently small fixed $\delta>0$ we claim
\begin{equation}\label{eq:tail108}
                \Pr(l_i\ge s)\le A e^{-b s}.
\end{equation}

Delete each present incidence independently with fixed probability
$\beta>0$. In the thinned model a given root has component size
exactly $s\le N/3$ with probability at most $A e^{-b_0s}$,
uniformly for all sufficiently small $\beta$, as verified in
Section~\ref{sec:details108}. In the original mask choose one
witness of size $s$ containing that root if possible. A spanning
tree of its row graph can be kept by retaining at most $2(s-1)$
specified incidences. They are disjoint from the cut. Keeping
them and deleting all crossings gives exactly this root component,
with conditional probability at least
$(1-\beta)^{2s}\beta^{\delta s}$. Choose $\beta$ small and then
$\delta$ small so the negative logarithm per row is below $b_0/2$.
Summing over sizes proves \eqref{eq:tail108}.

\paragraph{From cuts to weights.}
For each block let $S_b$ be its distinct hit rows, $d_b=|S_b|$.
Put $p_{ij}=\sum_{b:\ i,j\in S_b}1/d_b$ for $i\ne j$,
$D_i=1+\#\{b:i\in S_b,\ d_b\ge2\}$ and
$h_{ij}=p_{ij}\max(l_i,l_j)$. For every $S\subset {\mathcal C}$ with
$|S|\le C/2$ we have
\begin{equation}\label{eq:cut108}
       \sum_{i\in S,j\notin S}h_{ij}\ge \tfrac12\min(1,\delta)|S|.
\end{equation}
Assign a block to the inside if strictly more than half its rows
are in $S$. Split $S$ into connected pieces using only inside
blocks restricted to $S$. For a piece $A$, select just the inside
blocks touching it. Each such block has all its inside rows in
$A$. Let $k_A$ count its bipartite cut incidences as defined above.
The clique cut charged to rows of $A$ in $p$ is at least $k_A/2$.
Indeed, a selected block contributes at least half its outside
count, and an outside block contributes at least half its count in
$A$. Since ${\mathcal C}$ is connected, $k_A\ge1$. If $k_A>\delta|A|$
the unweighted charge suffices. Otherwise $l_i\ge |A|$ throughout
$A$, so its weighted charge is at least $|A|/2$. Sum over pieces.
This split matters because blocks assigned outside may previously
have connected several rows of $S$.

Set $a'_{ij}=p_{ij}\max(l_i,l_j)^2\max(D_i,D_j)$.
For nonnegative $y$ supported on at most half of ${\mathcal C}$, integrate
\eqref{eq:cut108} over level sets of $y^2$. Cauchy--Schwarz gives
\[
 c_3\sum_i y_i^2\le\sum_{i<j} h_{ij}|y_i^2-y_j^2|
 \le \left(\sum_{i<j}a'_{ij}(y_i-y_j)^2\right)^{1/2}
      \left(2\sum_i y_i^2\right)^{1/2}.
\]
Here $\sum_{j:p_{ij}>0} h_{ij}^2/a'_{ij}\le1$.
Apply this to the positive and negative parts after subtracting
a median. Their energies sum to at most the original energy,
and the mean minimizes squared deviations. Thus a constant
multiple of $a'$ is feasible.

Each $D_i-1$ is a sum of independent indicators with mean at most
$\sum_b t_b\min(1,u_b)=O(1)$, hence has a uniform exponential
tail. Write $M_i=D_i+l_i$. Jensen's inequality gives
\[
 \sum_i d_i(a')^3
 \le\sum_{i,j}p_{ij}D_i^2\max(M_i,M_j)^9
 \le 2\sum_i M_i^{12}=O_{\mathbb P}(N).
\]
The last step follows from \eqref{eq:tail108} and Markov's
inequality. Section~\ref{sec:load209} strengthens this to a fixed cost bound
outside probability $O_h(N^{-h})$ by concentrating the total load.

\subsection{Matching upper bound and implications}
Except with exponentially small probability, $C\le2N/3$, the usual
counts hold and the number $I$ of reference entries in blocks hitting
at least two rows is at most $AN$ by Section~\ref{sec:moments163}.
These estimates use only $\psi\to\log 2$ and the budget and count
bounds. When $C\le n$,
Section~\ref{sec:edit106} constructs identical laws for opposite signs.
When $C>n$, put all rows outside ${\mathcal C}$ in the second flat direction
and exactly $r$ rows of ${\mathcal C}$ in that direction, leaving $n$ in
the first. At least $C/2$ rows in ${\mathcal C}$ have at most $2I/C$
active entries. Divide those candidates into $r$ comparable pools
and put one exceptional row independently and uniformly in each.
Every pool has size at least a constant times $N/r$ on the event
$C\le2N/3$.

The correction in every multirow block of ${\mathcal C}$ is
along the second direction, and in all other multirow blocks it
is along the first. In single-row blocks use a missing direction.
Section~\ref{sec:pool162} proves that the entire calibration and
response channels, and all single-row references, are common
independent factors. On $I\le A N$, the remaining row shifts
have bounded norms and squared sign differences $O_A(N^{-2})$.
The finite pool bound there yields chi-square divergence
$O_A(r^2/N^3)$. This, Lemma~\ref{lem:match108} and \eqref{eq:load209} prove
\eqref{eq:window108}.

When $z_N\to z$ and $v_N\to v_*$, the exploration limit gives
$r\asymp_{\mathbb P}\sqrt N$ conditional on positive advantage.
The conditioning event has probability bounded away from zero.
Section~\ref{sec:details108} proves the additional distance bound
$H_M\gtrsim\sqrt r/(N\log^{3/2}N)$ with high probability,
so the conditional ratio diverges. This completes the proof.

\section{When several blocks can hide the sign}\label{sec:cap110}
Which masks allow opposite signs to have exactly the same law?
Fix $K,R$ and any fixed number $q$ of specified blocks. All
remaining blocks hit fewer than $K$ distinct rows. Assume known
exact sharing and at least one anchor per row and coordinate.
Write $m_A$ for the number of rows hit by precisely the specified
labels in $A\subseteq[q]$, regardless of multiplicity.

If opposite means agree, the anchors fix the frame and the
response fixes $v$. Calibration forces a nonzero loading
difference on each block. Write $w_j$ for its unit direction.
A row of type $A$ must be perpendicular to
$L_A=\operatorname{span}\{w_j:j\in A\}$. Thus for a nonempty
family $\mathcal F$ of types, only rows outside it can supply
energy on $\bigcap_{A\in\mathcal F}L_A$. Define
\begin{equation}\label{eq:cap110}
 h=\min_{w_1,\ldots,w_q}\max_{\mathcal F\ne\varnothing}
 \left(n\dim\bigcap_{A\in\mathcal F}L_A
       -R^2\sum_{A\notin\mathcal F}m_A\right)_+ .
\end{equation}
The minimum runs over unit vectors in $\mathbb R^K$. Only finitely
many tables of intersection dimensions occur. Each realizable
table gives a set of linear inequalities in the counts.

\begin{theorem}[exact ambiguity]\phantomsection\label{thm:cap110}
For every sufficiently large size, $G_M=0$ if and only if
$h=0$, equivalently $H_M=0$. Under the count conditions in
Section~\ref{sec:gap107}, with at most $AN$ entries in each
specified block for fixed $A$, if $q<K$ or $R>1$, then
\[
                 H_M\lesssim\sqrt h/N,\qquad
                 G_M\lesssim h/N^{3/2}.
\]
\end{theorem}
If $h>0$, every frame admits an invertible within-block tuple. Otherwise
normals to the hit spans would give $h=0$. The tuple may depend on the
frame. Drawing uniformly from all within-block tuples gives $G_M>0$
by compactness (Section~\ref{sec:capNec172}). Conversely, allocation to the
allowed row spaces leaves shortfall $h$. Independent representatives
and radial isotropy \cite{rado1942,barthe1997,artstein2020} yield a tight frame,
taking limits on faces and transforming normals by inverse transpose.
Section~\ref{sec:capProof110} packs the rows and rotates the normals to keep
$|w_1|$ bounded below. At $h=0$ replace $\sqrt K\,w_{k(b)}$ in \eqref{eq:lift105}
by $w/w_1$ for each block normal $w$ to match all means. For $h>0$
the upper bounds mix the locations carrying the shortfall.
Erasing all specified hits of up to $j$ rows leaves minimum
capacity $(h-R^2j)_+$ (Section~\ref{sec:erasure153}).

\paragraph{Three blocks.}
Set $q=3$. Let $E_j$ be the rows missed by block $j$, $U$ the rows missed
by at least one and $D$ those missed by at least two. For any
row set $S$ write $c(S)=R^2|S|/n$. Suppose $K\ge4$ and for fixed
$\eta>0$ and all distinct $i,j$,
\begin{equation}\label{eq:reg110}
 1\le c(E_i)\le2-\eta,\qquad c(E_i\cup E_j)\ge2,\qquad
 c(E_i\cap E_j)\le1-\eta .
\end{equation}
Parallel normals cannot work. Independent normals need
$c(U)\ge3$. Three distinct lines in a plane need $c(D)\ge2$,
since a row hit by two blocks is orthogonal to the plane.
Either alternative suffices under \eqref{eq:reg110}.

\begin{theorem}[two competing constraints]\phantomsection\label{thm:product110}
Impose \eqref{eq:reg110} and the quantitative count assumptions
of Theorem~\ref{thm:cap110}. Set $a=(3-c(U))_+$, $b=(2-c(D))_+$.
Then $h\asymp n\min(a,b)$, with equality to $n\min(a,b)$
when $\min(a,b)\le\eta$, and
\begin{equation}\label{eq:sharp111}
 H_M\asymp\sqrt{ab/N},\qquad
 G_M\asymp\frac{1}{\sqrt N}\min\left\{b,\frac{ab}{\sqrt{b+1/n}}\right\}.
\end{equation}
\end{theorem}
For unit rows, positive $b$ is at least $1/n$ and the second term
in the minimum has order $a\sqrt b$. At $h=3$, fixing $b$ away
from zero gives advantage of order $N^{-3/2}$, while
$a=b=3/n$ gives $N^{-2}$. Section~\ref{sec:prodProof110}
constructs both masks. Even an exact ambiguity criterion
can miss a diverging factor in positive power.

\paragraph{Why a second test is needed.}
Write $B_j$ for the row Gram sum on block $j$ divided by $n$,
$C_*$ for its common-row counterpart, $u_j$ for unit bottom
eigenvectors and $e=\sum_j\lambda_{\min}(B_j)$.
The second eigenvalues from the bottom are at least $\eta/2$
by the single-miss constraint. Tuple votes give advantage
$\gtrsim e/\sqrt N$. When $e$ is small, each pair of bottom
directions makes an angle bounded away from zero as lines, by
the joint misses. Let $t$ be the distance of $u_3$ from the
plane of $u_1,u_2$. Projecting onto this plane outside $D$ and
onto the three directions outside $U$ gives respectively
$b\lesssim e+t^2$ and $e\gtrsim at^2$. Thus $e\gtrsim ab$;
the anchor/calibration separation argument converts this to the
distance lower bound. Votes alone give only $ab/\sqrt N$.

If $e$ is smaller than a sufficiently small multiple of $b$,
then $t\gtrsim\sqrt b$. We exploit this height once instead of
squaring it. Form $Q$ by choosing one column from each
$\operatorname{adj}(B_j)$, and collect all three-row minors
over all choices into $d$. Then $\|d\|\gtrsim t$.
Differentiate each minor along $C_*Q$ and pair the derivative
with the original minor. For a fixed full-rank $Q$ this sum
equals $\det(Q^{\mathsf T}Q)\operatorname{tr}(\Pi_Q C_*)$,
where $\Pi_Q$ projects onto its columns. The trace is at least
$a$. Calibration turns the derivatives into polynomial contrasts
with the same signed factor. Gaussian integration by parts
normalizes their sum by the noisy volume without introducing
an additive error. Lemma~\ref{lem:adj111} yields advantage at least
\[
        \frac{c_1a}{\sqrt N}\frac{\|d\|^2}{\|d\|+n^{-1/2}} .
\]
A positive mean need not survive nonlinear normalization.
An independent pilot supplies the denominator in \eqref{eq:normal184}.

For $e\gtrsim b$, votes give $b/\sqrt N$; otherwise the volume
bound gives $ab/[\sqrt N\sqrt{b+1/n}]$ up to constants.
Both tests have nonnegative advantage everywhere, so a fair mixture
attains the rate in \eqref{eq:sharp111} without knowing the branch. For the converse, tilt a triangle of row
directions by order $\sqrt b$ and hide mass $na$ among common
rows. Below the anchor noise scale, mixing the two reflections
cancels the leading displacement up to the distinguishability of
the tilts. Sections~\ref{sec:lower111} and~\ref{sec:upper111}
give both arguments.

\section{Implications for mask-aware decision learning}
\paragraph{A constructive decision pipeline.}
The two-column family in Theorem~\ref{thm:bridge107} illustrates how
the learner can exploit the observation pattern without estimating the
entire latent matrix. Write $I,J$ for the two hit sets.
For the positive-excess case of that theorem, the attaining rule in
Section~\ref{sec:bounded107} can be organized as follows:
\begin{enumerate}
\item Read the mask and form the union $I\cup J$ and the shared rows
$I\cap J$. Draw a uniform permutation $\pi$ of the union, independently
of the measured values.
\item For each shared row $i$, use the pair $(i,\pi(i))$ and any
column observed by both rows. At a fixed point supply an independent
fair dummy vote.
\item Form the two noisy matrices of Lemma~\ref{lem:weighted107}
from the corresponding anchors, references, calibration and response.
Split reused observations and equalize row variances as in that lemma.
Vote for the positive label if the two determinant signs agree, and
for the negative label otherwise.
\item Aggregate the independent votes by majority conditional on the
schedule, using an additional fair vote for an even number of votes.
Output the resulting sign.
\end{enumerate}
No latent row direction or unknown parameter enters the implementation.
If $t=|I\cap J|$ and $k=n+r-t$, the expected determinant energy is at
least $tk/(n+k)$; the resulting advantage is at least a constant
times $k\sqrt{t}/N^2$, which attains the matching rate in
Theorem~\ref{thm:bridge107}. Under the specified fixed-rank model,
the schedule and determinant evaluations require linear work in $N$
after aggregation of the required measurements, with constant-size
matrices per vote. This is not a runtime claim for reading or
reconstructing a dense matrix. The single-block rule instead draws
disjoint row tuples; the random-mask theorem uses the weighted
matching construction specified in Section~\ref{sec:window108}.
These are decision rules with explicit statistical guarantees, not
generic algorithms for supervised learning.

\paragraph{A computable score for choosing a mask.}
For the two-column family, with sizes $n+r$ and $n$, define the
mask-only score
\[
 S_M=\frac{k\sqrt{t}}{N^2},\qquad t=|I\cap J|,\quad k=n+r-t.
\]
The score uses row identities, not their unknown latent directions
or observed measurement values. Theorem~\ref{thm:bridge107} implies
uniformly that $c_* S_M\le G_M\le C_* S_M$ for positive constants
$c_*,C_*$ under its assumptions. Indeed, $k+t=n+r$ and both $k,t$
are at most $n$, so at least one is at least $n/2$. If $t\ge n/2$,
$S_M$ is comparable to $k/N^{3/2}$; if $k\ge n/2$, it is comparable
to $\sqrt{t}/N$. Also $S_M$ never exceeds either of these two terms
because $k,t\le N$. This gives the asserted comparison with their
minimum.

Suppose a finite set of feasible layouts at a common $N$ satisfies
the same two-column model and count bounds, with common comparison
constants. Selecting a layout $\widehat M$ maximizing $S_M$ before
observing measurement values gives
\[
 G_{\widehat M}\ \ge\ (c_*/C_*)\,\max_M G_M .
\]
The ratio concerns gain above guessing, not total accuracy.
Computing the intersection suffices once the two hit sets are given;
no reconstruction or likelihood optimization is required for this
score. The statement does not apply to arbitrary masks, unknown
sharing, or adaptive acquisition. In particular it does not turn
the nearest-pair distance into a universal design criterion.

\paragraph{Consequences for observation design.}
For a given mask, let $A_M=1-R_M$ be the maximum guaranteed conditional
accuracy. Within the balanced two-column examples at $r=1$,
the excess accuracy $A_M-1/2$ differs by order $\sqrt N$ despite
identical labeled marginal counts, identical ambiguity-erasure cost
and the same order of closest-pair separation. Thus a learner that
uses only these marginal summaries to forecast its excess accuracy
must suffer the multiplicative error described in the introduction.
This is a limitation on statistics of the observation design, not a
claim that every algorithm given the full mask fails. Indeed, the
attaining rule explicitly exploits the shared rows. The conclusion
concerns conditional guarantees for this model; it does not prescribe
an optimal adaptive data-acquisition policy under a cost budget.

\subsection{What can a design comparison establish?}
\paragraph{A reversal with exact distances.}
The two masks in the opening table match distance orders.
One might hope to rank designs by the exact distance $H_M$ once
their resilience to erasures is known. Consider instead $K=4$, $R=1$,
$n=3k^2$ and $d=\lfloor\lambda k\rfloor$ for a small fixed $\lambda>0$.
Proposition~\ref{prop:tilt110} realizes the deficit pairs
$(a_A,b_A)=(k^{-2},k^{-1})$ and $(a_B,b_B)=(d/k^2,k^{-2})$.
Both masks have $h=3$. After optimally erasing the specified hits of
up to $j$ rows, each has residual capacity $(3-j)_+$ by \eqref{eq:residual188}.
Yet \eqref{eq:sharp111} gives
\[
 H_B/H_A\le C_0\sqrt{\lambda},\qquad
 G_B/G_A\asymp d/\sqrt k\asymp N^{1/4}.
\]
The uniform constant $C_0$ lets us fix $\lambda$ so that $H_B<H_A$.
If a positive predictor $f$ at fixed size and erasure profile is
nondecreasing in distance and accurate within a factor $D$, then
$G_B/D\le f(H_B)\le f(H_A)\le DG_A$. Hence $D=\Omega(N^{1/8})$
(Section~\ref{sec:reverse218}). The block counts here can differ.

\paragraph{Scope.}
Both gains vanish. Their ratio compares improvements over guessing
even as the risk ratio tends to one. It implies neither high accuracy
nor a bound on the repetitions needed to achieve it. The rates rely on fixed rank, known sharing, frame balance and the stated
anchor counts. Extending the comparison to unknown groups or random masks
at higher rank remains open.
\label{endbody109}
\section*{Use of generative AI}
OpenAI ChatGPT (including GPT-6.2 in earlier revisions) was used to refine the testing question, develop proof ideas and derivations, search for counterexamples and prior work, draft and revise the text, and write simulation and validation code. OpenAI Codex (GPT-6) assisted with editing the earlier anonymous candidate, checking cross-references and rebuilding its PDF. ChatGPT also assisted with preprint conversion, the threshold comparison, capacity allocation and mixture arguments, finite-experiment duality, linear-space allocation, literature checks, and final source and metadata preparation. ChatGPT also assisted with the machine-learning-oriented exposition, the observation-design score derived from the existing bounds, and the reference implementation and its checks. Numerical checks concern selected identities and finite examples; they are not independent verification of the proofs. The results in this preprint are theoretical and do not rely on an empirical dataset.

\appendix
\section{Fixed masks and the cost of hidden locations}\label{sec:pairs109}
The following arguments complete Theorems~\ref{thm:one107}
and~\ref{thm:bridge107}.

\paragraph{Why convex separation is insufficient.}
Fix any admissible frame $V_0$ and put $u=\pm\Delta$, $v=0$,
$F_j=ce_1/(1+u)$ for every $j$. The two frames $V_0,-V_0$
are admissible for either sign in the original unrestricted class:
frame balance and row lengths are unchanged, and the loading
perturbation is $O(\Delta)=o(\epsilon)$. For either sign, the
midpoint of the two full conditional mean vectors is the same:
zero reference and anchor means, calibration $c$, response $1$.
Consequently the sign-specific convex mean hulls intersect.
For any deterministic affine threshold declaring plus when
$a^{\mathsf T}X>t$, with $a\ne0$, strictly positive uniform
advantage would require $a^{\mathsf T}\mu_+>t$ for every positive
mean and $a^{\mathsf T}\mu_-<t$ for every negative mean, by the
common Gaussian covariance. Taking the displayed midpoints
contradicts these strict inequalities. A constant threshold rule
cannot help either. This is not an impossibility result for all
randomized or nonlinear tests. Nor does the midpoint prove equality
of mixture laws: if a retained reference has $(v_0)_{i1}\ne0$ and
the corresponding first-coordinate anchor is retained, its cross
covariance with that anchor under the uniform frame mixture is
$c^2(v_0)_{i1}^2/[n(1+u)]$, which depends on the sign. Theorems
\ref{thm:one107} and~\ref{thm:bridge107} quantify the attainable
nonlinear advantage on specific masks without convexifying means.

\subsection{How a mixture hides a direction}\label{sec:mix172}

\paragraph{Separation for every pair.}
Let $I$ contain the $d$ hit rows and $D_I=V_I^{\mathsf T}V_I$.
The omitted $N-d$ rows contribute operator norm at most $R^2(N-d)$.
Thus $\lambda_{\min}(D_I)\ge r$. Suppose opposite parameters have
mean distance $a$. Anchor and response differences imply
$\|V^+-V^-\|_{\mathrm F}\le C a$ and $|v^+-v^-|\le a/\sqrt l$.
After ordering the signs, $u^+-u^-\ge 2\Delta-a/\sqrt l$.
If $a$ is at least a small fixed multiple of $\Delta$, the desired
bound follows. Otherwise one calibration difference and $F_1^\pm\to c$
force $|F_1^+-F_1^-|\ge c_3\Delta$ for the shared loading.
Restricting the references to one hit per row gives
\[
 \sqrt n\,a\ge\|V_I^+(F^+-F^-)\|-\|(V_I^+-V_I^-)F^-\|
 \ge c_3\sqrt r\,\Delta-Ca .
\]
Hence $H_M\gtrsim\sqrt r/N$.

\paragraph{A feasible family.}
Use the orthonormal directions of \eqref{eq:lift105}, each with
first coordinate $1/\sqrt K$. Write $m_0=N-d$. If $m_0\ge n$,
use $n$ copies per direction with all last-direction rows outside
$I$. If $m_0<n$ and $r=0$, put $n$ copies of each of the first
$K-1$ directions in $I$, fill the remaining rows there with zeros
and use length $\sqrt{n/m_0}\le R$ in the last direction outside.
Every block misses a direction, giving identical laws by
\eqref{eq:lift105}.

For $r>0$, put $n$ unit copies of each of the first $K-1$
directions in $I$. Outside $I$ put $m_0$ copies of length $R$
in the last direction. Put $q=\lceil r\rceil$ exceptional rows
in $I$ along the last direction with length $\rho=\sqrt{r/q}$
and either orientation. Set unused rows to zero. This fits since
$q\le n-m_0$, and the frame sum is exactly $nI_K$.
For the two hypotheses use $u_\pm=\pm\Delta$, $v=0$ and the
correction of \eqref{eq:lift105} along the last direction in
the distinguished block. In other blocks correct along any
missing direction. Calibration means remain $c$. Reference means
outside the distinguished block, conditional on the rows, equal
$v_i^{\mathsf T}ce_1/\sqrt n$ and do not depend on which missing
direction was used. Inside it, only exceptional rows have different
means, with difference $O(\rho/N)$ per entry.

\paragraph{Random locations.}
At $R=1$, fix the locations of directions two through $K-1$
using the highest multiplicities first. Among the remaining $n+r$
rows at least $n/2+r$ have multiplicity at most $2KC_2$.
Divide these low-multiplicity positions into $q=r$ pools as
equally as possible. Put one exceptional row uniformly in each
pool and otherwise use direction one. Fix the positive orientation
for all exceptional rows in this case.

For $R>1$, reserve the $n-m_0$ positions of lowest multiplicity
in $I$ before placing the $K-1$ ordinary directions. Each reserved
position has bounded multiplicity since at least $(K-1)n$ others
have multiplicity at least as high. There are at least
$(1-R^{-2})n$ reserved positions and at least $q$. Divide them
evenly into $q$ pools up to rounding. Within each, place a single
uniform exceptional row with a fair independent orientation, using
zeros elsewhere. In both constructions each pool has size
$s\gtrsim N/q$. The fixed-location alternatives already show
$H_M\lesssim\sqrt{q\rho^2}/N=\sqrt r/N$.

\paragraph{Full-data likelihood bookkeeping.}
In \eqref{eq:pool107}, for $i\ne j$ at least one centered factor
is independent of the other factors, including $k=i,j$.
The diagonal terms $i=k$ use $E_0(D_i^2/L_{i,-})$;
those $i\ne k$ factor into $E_0D_i^2\,E_0L_{k,-}^{-1}$.
Both are bounded by \eqref{eq:mom107}. The pools are independent
for the full-data mixture: calibration and response means are
constant across the prior; all row-specific reference and anchor
observations enter that row's likelihood. In particular, agreement
of auxiliary means only within each opposing pair would not suffice.
\paragraph{Uniformity of the distance comparison.}
Here $a$ denotes the full Euclidean distance of an opposite
pair, not a shift in the preceding argument. For large $N$,
if $a\le\Delta/4$, then $u^+-u^-\ge 2\Delta-a/\sqrt l
\ge7\Delta/4$. Since $F^-_{j1}\ge c/2$ and $|u^+|\le1/2$,
subtracting the two calibration means implies
$|F^+_{j1}-F^-_{j1}|\ge c\Delta/3$ in every column. Also
$\|V^+-V^-\|_{\mathrm F}\le a/(c\sqrt{c_1})$ by the anchor
counts. For any shared block with hit set $E$, retain one
reference per row in the distance calculation, writing
$\lambda_E=\lambda_{\min}((V_E^+)^{\mathsf T}V_E^+)$. Then
\[
 (c\Delta/3)\sqrt{\lambda_E}
 \le \left(\sqrt n+\frac{c+\epsilon}{c\sqrt{c_1}}\right)a .
\]
For one block use $\lambda_E\ge r$; for the two dense columns
sum the squared inequalities using the Gram energy bound below.
If $a>\Delta/4$, the desired distance bounds follow instead from
$r,\min(t,k)\le n$. All constants are independent of the
positive excess, including noninteger $r$; no limit of the form
$N\to\infty$ at a fixed $r/n>0$ is used.

\subsection{Majority votes and data reuse}\label{sec:forced169}
\paragraph{A finite majority bound by forcing fair votes.}
Let $m$ be odd and let independent votes be correct with
probabilities $1/2+\delta_i$, $0\le\delta_i\le1/2$.
Write $A$ for majority correctness minus $1/2$, and
$\mu=2\sum_i\delta_i$. Then
\[
 \frac1{24}\min\{\mu/\sqrt m,1\}\le A
 \le 2\min\{\mu/\sqrt m,1\}.
\]
This is a finite statement for the independent majority rule,
not a bound on the optimal test for an arbitrary experiment.
To prove it, generate each vote as a forced correct vote with
probability $2\delta_i$, and otherwise as an independent fair
vote. The number $J$ of forced votes has mean $\mu$ and
$EJ^2\le\mu^2+\mu$. Conditional on the forced set of size $j$,
let $X$ be the sum of the remaining $m-j$ fair signs. By symmetry
and odd parity, the conditional gain is exactly
$A_j=\tfrac12 P(|X|<j)$; in particular $A_0=0$.
The central $j$ lattice points (or the entire support if smaller)
are the most probable ones. Chebyshev gives
$P(|X|\le2\sqrt m)\ge3/4$, and this central interval has at most
$2\sqrt m+1$ lattice points of spacing two. By unimodality,
$A_j\ge (3/8)\min\{j/(2\sqrt m+1),1\}$, hence
$A_j\ge(1/8)\min\{j/\sqrt m,1\}$. This also holds if there
are no remaining fair signs. Put $a=\sqrt m$. For $\mu>0$,
Cauchy--Schwarz gives
\[
 E\min\{J/a,1\}\ge E\frac{J}{a+J}
 \ge \frac{(EJ)^2}{a EJ+EJ^2}
 \ge \frac{\mu}{a+1+\mu}\ge \frac13\min\{\mu/a,1\}.
\]
At $\mu=0$ the gain is zero. For the upper bound, if $j\le m/2$,
the largest fair-binomial point mass is at most
$2/\sqrt{m-j+1}$ by the central binomial coefficient bound.
Thus $A_j\le\min\{1/2,\sqrt2j/\sqrt m\}$. If $j>m/2$,
the bound $1/2$ alone gives $A_j\le2\min\{j/\sqrt m,1\}$.
Concavity of $x\mapsto\min\{x/a,1\}$ completes the upper bound.
For an even number of original votes, append an independent fair
vote and use the next odd $m$. This proof avoids the small-bias
likelihood interpolation entirely. Independence cannot simply be
replaced by equal marginal biases: $m$ identical copies of a
single biased vote have majority gain $\delta$, not generally
of order $\min\{\delta\sqrt m,1\}$.

\paragraph{Reuse and variance audit for Lemma~\ref{lem:weighted107}.}
Condition on the mask and any data-independent randomized tuple
schedule. For an anchor count $a_{ik}\ge c_1n$, the scaled anchor
average has variance $n/(c^2a_{ik})$; it is requested at most
$2C$ times, since each tuple requests two matrices. A retained
reference has at most $C$ requests. A calibration divided by
$\sqrt n$ has variance $1/n$ and the response average has
variance $1/l$; either can have at most $T$ requests. For $j$
requests of a scalar with variance $\sigma^2$, the Gaussian
copy construction adds independent-of-data noise with covariance
$j\sigma^2 I_j-\sigma^2\mathbf1\mathbf1^{\mathsf T}$. Adding
back the shared scalar gives covariance exactly $j\sigma^2 I_j$.
Different scalars use independent streams. In particular the
original scalar must not be reused alongside its copies as if
independent. A permissible common entry variance is
\[
 d_*=\max\{1,2C/(c^2c_1),C,T/n,T/l\}.
\]
Pad each copied scalar and each deterministic zero separately to
$d_*$. This is a known bounded variance, since $T=O(N)$ and
$n/l$ stays bounded; no frame or loading is needed. The resulting
matrices across all tuples have independent entries conditional on
the schedule. The response difference used as a random seed is
orthogonal to the full response average and independent of the
other channels, so under Gaussianity the schedule and the remaining
auxiliary draws can be taken independent of every used data scalar.
The argument uses exact randomization, as specified in the model.
With fixed $K,R$, whitened mean matrices have bounded Frobenius norm
$B_*$, so $J_k(M)\ge(2\pi)^{-k/2}\operatorname{vol}(\mathbb B_k)
\exp(-B_*^2/2)$ for $k=K,K+1$ by \eqref{eq:ball107}.
Their mean determinant product is scaled by $d_*^{-(2K+1)/2}$.
As $F_1\ge c-\epsilon$ and $|u-v|\ge\Delta\asymp n^{-1/2}$,
this gives a correctness bias at least a constant times
$\det(V_g)^2/N$, uniformly down to zero determinant. Conversely
bounded rows and $|u-v|\le2\epsilon$ give the stated upper bias.
The finite majority bound therefore applies before averaging over
the schedule, and the resulting parameterwise inequality remains
valid after averaging. No good-schedule probability or additive
approximation error is needed.

\subsection{Attaining the two rates}\label{sec:attain172}
\paragraph{One block.}
Permute the $d$ distinct hit rows uniformly and use
$T=\lfloor d/K\rfloor$ disjoint consecutive tuples. For $r>0$,
$T\asymp N$. Cauchy--Binet gives
\[
 E_{\mathrm{perm}}\sum_g\det(V_g)^2=
       T\det D_I/\binom dK\ \ge\ c_6 r.
\]
Indeed write the eigenvalues of $D_I$ as $n(1-x_j)$.
The omitted rows give $0\le x_j\le1$ and
$\sum_j x_j\le R^2m_0/n=1-r/n$.
Thus $\prod_j(1-x_j)\ge 1-\sum_jx_j\ge r/n$.
Average Lemma~\ref{lem:weighted107} over the permutation.
This expectation suffices because the frame is fixed before
the rule randomizes. The proof does not require that every
ordering captures a rare row in a useful tuple.

\paragraph{Bridges.}
Deleting one entry from each bridge suffices. Conversely each
bridge has a four-entry witness joining the half blocks: its own
two entries and its endpoints' entries in the two half blocks.
The $r$ witnesses are disjoint as entry sets. Fewer than $r$
deletions leave one witness intact. At most $r-1$ rows lose their
half-block entry; all remaining half-block rows belong to a
single joined component, of size at least $2n-(r-1)>n$.
Thus $b_M=r$. The single-block
cost is immediate. Give the two halves orthogonal flat directions.
Apply \eqref{eq:lift105} with a missing direction except on
each bridge, where one direction is chosen. Just $r$ entries
can differ, proving $H_M\lesssim\sqrt r/N$.

Take independent uniform permutations within each half. For each
bridge $(i,j)$ use the bridge pair and pair each endpoint with
its image under its half's permutation using the observations
from that half. Use a dummy vote for a fixed point. This gives
$T=3r$ with at most three uses per row. Write $s(i,k)$ for the
squared determinant on rows $i,k$. It equals one quarter the
squared chord distance at doubled angles. Hence
$s(i,k)\le2s(i,j)+2s(j,k)$. Frame balance gives
$\sum_k s(i,k)=n$. For halves $I_1,I_2$, with $i\in I_1$,
\[
 1\le n^{-1}\sum_{k\in I_1}s(i,k)
       +2s(i,j)+2n^{-1}\sum_{k\in I_2}s(j,k).
\]
The expected determinant sum is at least $r/2$.
Lemma~\ref{lem:weighted107} proves $G_M\gtrsim\sqrt r/N$,
forcing the matching distance lower bound. This finishes the bridge and single-block proofs.

\paragraph{The full degree-matched two-column family.}
Let $I,J$ be the hit sets of the two dense singleton blocks,
with $|I|=n+r$, $|J|=n$, $1\le r\le n$, and write
$t=|I\cap J|$, $k=|I\cup J|-n=n+r-t$. Thus $r\le t,k\le n$.
There is one reference per hit row in each dense column; every
other block hits at most one distinct row (not merely one row
per column). Under the count conditions of Section~\ref{sec:gap107},
with $K=2,R=1$, uniformly in this family,
\begin{equation}\label{eq:interpolation151}
 b_M=\min(t,k),\qquad H_M\asymp\frac{\sqrt{\min(t,k)}}{N},\qquad
 G_M\asymp\min\left\{\frac{k}{N^{3/2}},\frac{\sqrt t}{N}\right\}.
\end{equation}
In particular $t=n$ gives the nested design and $t=r$ the
minimum-intersection design. More generally, swapping $t,k$
keeps $b_M$ and the distance order fixed, but for $t\le k$ the
ratio of the advantages at intersection sizes $t$ and $k$ is of
order $\sqrt{N/t}$. The comparison is conditional on the masks.

For the common degree profile, fix $I$ and let $J$ vary over
these intersections. For $n\ge2$ fill each row to exactly $n$
references with fresh singleton columns. All masks use the same
$Nn-2n-r$ filler columns, assign them the same labels, and leave
the remaining columns empty. With $m=N^4$, $p=n/m$, a common
singleton partition, and the same anchor mask satisfying the
assumed bounds, all labeled marginal counts and mask probabilities
agree. These masks need not be typical of this sampling law.

\emph{Deletion cost.} Fewer than $\min(t,k)$ deletions leave a
shared row with both dense references intact, and at least
$|I\cup J|$ minus the number of deletions rows in the joined
component, which is greater than $n$. Deleting the $t$ entries
of $I$ on $I\cap J$ leaves disjoint blocks of sizes $n$ and
$n+r-t\le n$. Alternatively there are $2n+r-2t=k+n-t\ge k$
rows hit by just one dense column. Delete $k$ of their dense
entries to leave at most $n$ rows in the union. Other single-row blocks cannot join components. This proves the
first identity. The block-level restriction is essential: if
$N$ additional singleton-hit columns share a single loading and
hit distinct rows, that block alone hits all $N$ rows. In the
nested case its deletion cost is $n+r$: at least $n$ deletions
in the new block and $r$ in $I$ are necessary, and retaining
only $J$ in both achieves the bound. For $n\ge3$ these columns
can be included while filling each row to $n$ references.

\emph{Two upper constructions.} Put direction two on all of $J$
and direction one on its complement, using the flat axes in
\eqref{eq:lift105}. Correct along direction two in $I$, direction
one in $J$, and a missing direction in every filler. Exactly $t$
reference entries differ, with unchanged anchors, calibration and
response, so $H_M\lesssim\sqrt t/N$ and $G_M\lesssim\sqrt t/N$.
For the other construction put direction two on every row outside
$I\cup J$ and exactly $k$ rows inside, and direction one on the
remaining $n$ rows. Partition the union into $k$ pools of sizes
at least $\lfloor(n+k)/k\rfloor$; select one exceptional row
uniformly and independently in each. Correct along direction two
in both dense columns and a missing direction in every filler.
All frames have exact balance and the calibration and response
laws are fixed across the entire prior. For a fixed location pair
at most $2k$ entries differ, giving $H_M\lesssim\sqrt k/N$.
For the full-data mixture, reference and anchor observations enter
the appropriate row's likelihood. Relative to an ordinary row the
Gaussian shifts have bounded norm (at most $O(n)$ references and
anchors per coordinate, each mean of order $n^{-1/2}$), and their
sign difference is $O(1/N)$ (at most two dense references change).
The filler means do not depend on the sign or the correction used
in the other rows. Thus \eqref{eq:mom107}--\eqref{eq:pool107}
with $\rho=1$ bound a pool divergence by $O(1/(sN^2))$ for size $s$.
Since $s\gtrsim N/k$, the product divergence is $O(k^2/N^3)$.
The resulting equal-prior bound proves $G_M\lesssim k/N^{3/2}$.

\emph{Attainment.} Draw one uniform permutation of $I\cup J$.
For each $i\in I\cap J$, pair it with its image $j$, using the
first dense column if $j\in I$ and otherwise the second.
A fixed point gives a dummy vote. This gives $t$ tuples, each row
used at most twice, and the selected pair always shares a column.
Write $s(i,j)=\det(v_i,v_j)^2$. By unit norm and exact balance,
$\sum_{j=1}^N s(i,j)=n$, and at most $n-k$ terms are outside
$I\cup J$, each at most one. Hence the expected determinant sum is
\[
 \frac{1}{n+k}\sum_{i\in I\cap J,j\in I\cup J}s(i,j)
 \ge \frac{tk}{n+k}.
\]
This energy bound is sharp for this pairing: put all shared rows
along one flat axis and all $n-k$ outside rows plus $k$ nonshared
union rows along the other. Complete with the first axis; each
axis has $n$ rows. The sum is exactly $tk$. This is a sharp
geometric bound, not an exact finite-sample minimax risk formula.
Lemma~\ref{lem:weighted107} yields $G_M\gtrsim k\sqrt t/N^2$.
Because $t+k=n+r\ge n$, at least one of $t,k$ is at least $n/2$;
thus $k\sqrt t/N^2\asymp\min\{k/N^{3/2},\sqrt t/N\}$.
This proves attainment uniformly, without knowing the row directions.

\emph{Pairwise distance lower bound.} For any admissible frame,
write $D_I,D_J$ for the unnormalized Gram matrices. The same
energy argument, without the permutation denominators, gives
$\sum_{i\in I\cap J,j\in I\cup J}s(i,j)\ge tk$.
By Cauchy--Binet, summing over all ordered pairs in either
hit set gives twice its Gram determinant. Every term in the
intersection-to-union sum occurs at least once in those two sums.
Since $D_E\preceq nI_2$ for $E=I,J$,
\[
 tk\le 2\{\det D_I+\det D_J\}
 \le 2n\{\lambda_{\min}(D_I)+\lambda_{\min}(D_J)\}=2ne.
\]
In particular $e\ge tk/(2n)\gtrsim\min(t,k)$.
For an opposing pair with full mean distance $a$, if
$a\ge c_0\Delta$ for a fixed sufficiently small $c_0>0$, the
claimed lower order follows from $t,k\le n$. Otherwise the
anchor, response and calibration argument of Section~\ref{sec:pairs109}
forces $|F_{j1}^+-F_{j1}^-|\gtrsim\Delta$ in both dense columns.
Restricting reference differences to either column gives
$\sqrt{\lambda_{\min}(D_E^+)}\,\Delta\lesssim\sqrt n\,a+Ca$
for $E=I,J$; the $Ca$ term accounts for the possibly different
frames in the pair via the anchors. Summing the squared bounds,
$e^+\lesssim N^2a^2$. Therefore $H_M\gtrsim\sqrt{\min(t,k)}/N$,
completing \eqref{eq:interpolation151}.

\paragraph{Limits of a summary-based power estimate.}
A further consequence of \eqref{eq:interpolation151} is a sharp
multiplicative approximation limit within this family. Fix the
common labeled marginal counts constructed above, and fix the
positive deletion cost $s=b_M$, where
$r\le s\le\lfloor(n+r)/2\rfloor$. The only possible overlap sizes
are $t=s$ and $t=n+r-s$ (coincident at the midpoint). Thus, writing
$g_{\min}$ and $g_{\max}$ for the infimum and supremum of $G_M$
over these masks with the prescribed counts and cost, uniformly
\[
 g_{\min}\asymp s/N^{3/2},\qquad
 g_{\max}\asymp\sqrt{s}/N.
\]
Indeed, for $t=n+r-s$ the first term in the minimum in
\eqref{eq:interpolation151} is $s/N^{3/2}$ and is no larger than
the second. For $t=s$, the other argument $k=n+r-s$ is at least
$n/2=N/4$, so $k/N^{3/2}\ge (1/4)\sqrt{s}/N$ since $s\le N$.
These bounds are uniform even if the two overlaps coincide.
For any deterministic positive estimate $x$ based only on those
counts and the deletion cost, its worst multiplicative distortion is
\[
 \sup_M\max\{x/G_M,G_M/x\}
 =\max\{x/g_{\min},g_{\max}/x\}.
\]
The infimum over $x>0$ equals $\sqrt{g_{\max}/g_{\min}}$, attained
at the geometric mean. Consequently the optimal distortion has
order $(N/s)^{1/4}$, and the explicit summary-based estimate
$x=s^{3/4}/N^{5/4}$ attains that order. This is a consequence of the
existing matching rates, not a new statistical lower-bound technique.
It only concerns estimating the conditional advantage from the stated
summaries within this two-column family; it neither concerns test
selection from the full mask nor claims indistinguishability given the
exact numerical value of $H_M$. Both masks have the same order of
$H_M$, not necessarily the same value.

\paragraph{Even an exact distance can reverse the ordering.}
The two-column family also rules out a uniformly accurate monotone
calibration of the exact nearest-pair distance, even given the labeled
row and column counts. Fix $r=1$ and choose a sufficiently large fixed
integer $A$. Compare masks with overlap $t=1$ and $t=n+1-A$,
respectively. Use the common labeled marginals above, with identical
anchor counts. For $n\ge 2A$ the corresponding $k$ values are $n$ and
$A$. Uniform distance constants in \eqref{eq:interpolation151} give
$H_{\mathrm{over}}\le C/N$ and $H_{\mathrm{near}}\ge c\sqrt A/N$.
Choosing $A>(C/c)^2$ forces $H_{\mathrm{near}}>H_{\mathrm{over}}$
for all sufficiently large $N$, although
\[
 G_{\mathrm{over}}\asymp N^{-1},\qquad
 G_{\mathrm{near}}\asymp A N^{-3/2}.
\]
Let $f_N$ be any positive nondecreasing function of the exact
$H_M$ (it may depend arbitrarily on $N$ and the common marginals).
If $D_N$ bounds its symmetric multiplicative error on both masks,
then $G_{\mathrm{over}}/D_N\le f_N(H_{\mathrm{over}})
\le f_N(H_{\mathrm{near}})\le D_N G_{\mathrm{near}}$.
Consequently $D_N\gtrsim N^{1/4}$, with a constant depending on the
fixed $A$. The exponent is attainable on this two-mask comparison
by a constant geometric-mean prediction. This is stronger than a
comparison of distance orders: it reverses the ordering of the actual
distances. The deletion costs here differ ($1$ and $A$); this does
not rule out arbitrary nonmonotone functions or functions using the
deletion cost or full mask. It uses the established uniform rates,
not numerical estimates of the unknown distance constants.

The degree-matched comparison is not a general novelty claim about
observation geometry. For example, Chatterjee's graphon criterion
\cite[Thm.~2]{chatterjee2019completion} characterizes asymptotic stable
recovery of bounded low-rank matrices, and the network-flow results of
\cite{chenxi2025} quantify entrywise estimation through the observation
graph. Equation~\eqref{eq:interpolation151} instead concerns maximum
binary decision error in the calibrated Gaussian experiment with noisy
anchors, conditional on its particular sparse mask.
For noisy matrix completion, Xia and Yuan \cite{xiayuan2021} derive
normal approximation for linear-form estimators using an entrywise
accurate initialization and spectral assumptions under random entry
sampling. Neither that target nor its regular inference regime is
our conditional maximum-error problem with a latent frame and
auxiliary channels near ambiguity.

\section{Half coverage in the row graph}\label{sec:proof106}
This appendix proves the graph statements used by
Theorem~\ref{thm:window108}. Section~\ref{sec:edit106} is deterministic.
Throughout, $K=2$, $R=1$, $\xi=0$ and the partition is known.
For the random arguments assume $Lw=O(1)$ and $\psi\to\log 2$.
Define
\begin{equation}\label{eq:profile106}
 f(x)=\sum_b t_b(1-e^{-xu_b}),\qquad
 B_0=\sum_b t_b\min(1,u_b),\qquad f(1/2)=\psi .
\end{equation}
The assumption $Lw=O(1)$ implies $p=O(N^{-2})$ since
$w\ge\min(1,Np)$ and $L\asymp N$. Thus $t_b=h_bp(1+O(p))$
uniformly in the block size. The factor $\min(1,u_b)$ differs from
$\min(1,Nh_bp)$ by at most the same relative order. Summing gives
$B_0=(1+O(p))Lw=O(1)$. Each row hits block $b$ with probability
$1-e^{-t_b}$, independently across row--block pairs.

\subsection{A deterministic criterion and an edit bound}\label{sec:edit106}
When the anchors cover both coordinates of every row, equal laws
force equal frames and equal scalar response parameter $v$.
The two values of $u$ must then differ. Since each first loading
coordinate is nonzero, equal calibration means force different
first coordinates within each exactly shared block. All rows hit
in that block must annihilate the same nonzero loading difference.
Hence each component is collinear. Its size cannot exceed $n$ by
\eqref{eq:cap105}.

Conversely suppose $C\le n$. Merge components as long as their
combined sizes are at most $n$. At termination there are two or
three parts, since four parts would yield two disjoint pairs each
larger than $n$. For sizes $q_j$ choose directions at angles
$\theta_j$ with $\sum_j q_j e^{2\mathrm i\theta_j}=0$. Two equal
lengths or the sides of a possibly degenerate triangle give this
identity, a special case of frame balancing \cite{casazza2006physical}.
Each row in a part gets its part's unit direction, so
$V^{\mathsf T}V=nI_2$. Rotate the directions together until
$|\sin\theta_j|\ge1/2$ for every part, by placing the horizontal
axis at the center of the largest gap modulo $\pi$.
Assign each block its part, arbitrarily if empty. With $u_\pm=\pm
\Delta$, $v=0$, take the shared loading
\[
 ce_1+c\{(1\pm\Delta)^{-1}-1\}(1,-\cot\theta_j)^{\mathsf T}.
\]
All means then agree and the perturbations are $O(\Delta)=o(\epsilon)$.
For $C>n$, choose a simple edge of that component uniformly,
independently of the observations, and a witnessing block for it.
If every such pair had zero determinant, unit row lengths and
connectedness would force the whole component to be collinear,
contradicting $V^{\mathsf T}V=nI_2$. The sum of squared pair
determinants is therefore strictly positive at every feasible frame;
its minimum is positive on the compact frame set at this fixed size.
Use the two determinant signs in the proof of
Lemma~\ref{lem:weighted107} on the chosen pair. Only one pair is
used, so one anchor per coordinate suffices: pad with known finite
Gaussian variances as in that proof, without requiring the variance
bounds to be uniform in $N$. Identity~\eqref{eq:ball107} gives
strictly positive signed expectation whenever the determinant is
nonzero, and zero otherwise. Compactness and the fixed positive
margin give a strictly positive minimum advantage over parameters.
This is a fixed-size positivity claim, not a quantitative rate.
The two sets of means are also disjoint and compact, so $H_M>0$.
Anchor coverage fails with exponentially small
probability.

Apply the same construction on a graph attaining $b_M$ and
use its loadings on the original graph. Calibration and anchor means
still agree. Each deleted entry has mean difference $O(\Delta/\sqrt n)$,
and all other means agree. The Gaussian two-point bound proves
$G_M\le C_0\sqrt{b_M}/N$ since $N\asymp L$.
\subsection{Exploring heterogeneous blocks}\label{sec:queue106}
Explore one row at a time, restarting from a fresh undiscovered row
whenever the active queue is empty. Fix a deterministic queue and root
selection rule using only the discovered row labels. An untouched block
is activated on first contact with an explored row. At that time expose
only whether each still undiscovered row hits at least one of the newly
activated blocks. Individual hits can be filled in conditionally later;
they are not needed by the queue rule.

Here is the transition kernel. Given the exploration history, let $U$
be the untouched blocks and let $d$ be the number of discovered rows
after adding a root if necessary, but before exploring the next row.
For $J\subseteq U$, the probability that exactly $J$ activates is
\[
 \prod_{b\in J}(1-e^{-t_b})\prod_{b\in U\setminus J}e^{-t_b}.
\]
Conditional on $J$, each of the $N-d$ undiscovered rows is newly
discovered independently with probability $1-e^{-\sum_{b\in J}t_b}$.
Indeed, the queue history depends only on queried incidences and
previously activated blocks; the entries of untouched blocks on
unexplored rows remain fresh. This holds also at a restart.

Consequently one can preassign independent geometric first-contact
steps $Y_b$ with $\Pr(Y_b>k)=e^{-kt_b}$, independently of standard
exponential row thresholds $E_i$. Put
\[
 H_k=\sum_b t_b\mathbf1_{\{Y_b\le k\}},\quad
 D_k=\sum_{i=1}^N\mathbf1_{\{E_i\le H_k\}},\qquad
 g(r)=1-e^{-f(r)}.
\]
For a row still undiscovered just before activation, the only threshold
information is $E_i>H_{k-1}$; its residual threshold is independent
exponential, even after choosing a root by the stated rule. Therefore
this construction has exactly the displayed transition kernel, by
induction from the empty queue. Keep thresholds for manually started
roots as unused auxiliary variables; they may cross later without
adding another row. If $\mathcal R_k$ is the set of roots started
through step $k$, the discovered set after that step is exactly
$\mathcal R_k\cup\{i:E_i\le H_k\}$. In particular its size is between
$D_k$ and $D_k+A_k$, where $A_k=|\mathcal R_k|$. Thus $D_k>k$
precludes a restart at the next step. If the queue first empties
at step $s$ after starting from a prescribed row, $D_s\le s$;
if it is still active after $s$ steps, $D_s+1>s$. These are
one-sided implications, not an identity between component size and
$D_s$. Conditional on the full preassigned activation times, $D_k$
is binomial with parameter $1-e^{-H_k}$, since the unused thresholds
remain part of the original independent sample.

For any fixed $a>0$, $k/N=r\ge a$ and $0<y\le1$, there are positive
constants $c_1,C_1$ giving
\begin{equation}\label{eq:tail106}
 \Pr(|H_k-f(r)|>y)+\Pr(|D_k/N-g(r)|>2y)
 \le C_1 e^{-c_1 N y^2}.
\end{equation}
Indeed for the centered variable $NH_k$ the second derivative of
its log moment generating function at $|\lambda|\le a/4$ is the
sum of tilted Bernoulli variances multiplied by $u_b^2$.
For $u_b\le1$ bound these summands by $u_b^2$. For $u_b>1$ the
tilted failure probability is at most $C_a e^{-a u_b/2}$.
For $u_b\le1$ the sum of $u_b^2$ is at most $NB_0$; for
$u_b>1$, use $u_b^2e^{-a u_b/2}\le C_a u_b$ and
$\sum_{u_b>1}u_b\le NB_0$. Thus the second derivative is
$O_a(N B_0)$, uniformly for arrays with a common budget bound.
For $0<y\le1$, choose the Chernoff parameter $\lambda=c_a y$
with $c_a$ small enough that $\lambda\le a/4$ and the quadratic
term is at most $N\lambda y/2$; apply both signs. On
$|H_k-f(r)|\le y$, the conditional binomial parameter differs
from $g(r)$ by at most $y$ (the exponential is 1-Lipschitz on
nonnegative inputs). Hoeffding's inequality for the remaining
binomial deviation proves the second bound in \eqref{eq:tail106}.
The constants need not depend on the number of blocks or their
largest expected occupancy.
On $[a,1]$ the first two derivatives of $f$ and $g$ are bounded by
the same small and large $u_b$ estimates.
\subsection{Fluctuations at half coverage}\label{sec:window106}
Assume $\sqrt N(\psi-\log 2)\to z$ and $v_N\to v_*$.
The variance of $\sqrt N H_n$ is $v_N$. For every fixed $b>0$ the
total variance contribution with $u_j>b\sqrt N$ is bounded by
$B_0\sup_{u>b\sqrt N}u e^{-u/2}=o(1)$. All remaining centered
summands in $\sqrt N H_n$ have magnitude at most $b$.
Lindeberg's theorem, or Chebyshev if $v_*=0$, gives a Gaussian
limit for $\sqrt N(H_n-\psi)$. Conditional on $H_n$, the count
$D_n$ is binomial with success probability $1-e^{-H_n}\to1/2$
in probability. Its centered characteristic function at scale
$2/\sqrt N$ converges in probability to that of a standard normal,
by the binomial expansion. Boundedness allows multiplication by the
characteristic factor for $H_n$ and averaging. The delta method gives
\begin{equation}\label{eq:atn106}
 2(D_n-n)/\sqrt N\ \Longrightarrow\ \mathcal N(z,1+v_*).
\end{equation}

\paragraph{Ruling out early restarts.}
The next estimates hold whenever $z_N=\sqrt N(\psi-\log 2)$ is
bounded, including sequences without a limit for $z_N$ or $v_N$.
We relate the threshold count to the largest component. For $r=k/N$ near zero use a one-sided Laplace estimate.
For $u>0$ define
\[
 F(r,u)=-\log[e^{-ru}+(1-e^{-ru})e^{-u/2}],\qquad
 \partial_r F(r,u)=\frac{u(1-e^{-u/2})}
 {1+(e^{ru}-1)e^{-u/2}}.
\]
For $0\le r\le1/4$ the denominator is bounded by $1+C r$
because $u e^{-u/4}$ is bounded. Integration and independence yield
\[
 -\log E\exp(-NH_k/2)=\sum_j F(r,u_j)\ge k\psi/(1+C r).
\]
Fix $1<b<2\log 2$ and sufficiently small $a>0$. For $k\le aN$
this gives $\Pr(H_k\le b k/N)\le e^{-c k}$. Outside that event
the conditional mean of $D_k$ exceeds $(1+c')k$ for small $a$.
Consequently, with high probability $D_k>k$ for all
$C_6\log N\le k\le aN$.

Write $\chi_N=g'(1/2)=e^{-\psi}\sum_b t_b u_b e^{-u_b/2}$.
Concavity of $f$ gives $\chi_N\le 2\psi e^{-\psi}$.
Hence $\limsup\chi_N\le\log 2<1$.
Set $m_0=\lceil N^{2/3}\rceil$.
For $a\le r\le 1/2-m_0/N$, concavity gives
$g(r)\ge1-e^{-2r\psi}$. The function
$1-e^{-2r\log 2}-r$ is positive on $(0,1/2)$ and has strictly
negative derivative at $1/2$. Hence $g(r)-r$ on this interval
is at least a constant times $N^{-1/3}$ for all large $N$.
For $r\ge1/2+m_0/N$ the tangent line at $1/2$ bounds
$g(r)-r$ above by a negative constant times $N^{-1/3}$.
A union bound in \eqref{eq:tail106} therefore gives no restarts
through $n-m_0$ after $C_6\log N$ steps, and the component
in progress must end by $n+m_0$ since only $O(\log N)$ roots
have been started before its end. Let $k_*$ be this end time.
This component is largest with high probability. A later component
of size at least $n-2m_0$ would start by $n+2m_0+1$ and still be
active at $\lfloor3N/4\rfloor$. There would be $O(m_0)$ roots so
far, contradicting the fixed negative gap in $g(r)-r$ there and
\eqref{eq:tail106}. Earlier completed components have total size
$O(\log N)$.

\paragraph{Local increment bound.}
Uniformly for $|k-n|\le m_0$,
\begin{equation}\label{eq:inc106}
 D_k-D_n=\chi_N(k-n)+o_{\mathbb P}(\sqrt N).
\end{equation}
To verify this, write $r=k/N$. In $N|H_k-H_n|$ the activation
indicators are independent Bernoulli variables with probabilities
at most $|r-1/2|u_b e^{-u_b/3}$. For $|\lambda|\le1/12$ the second
derivative of the centered log moment generating function is
bounded by
\[
 C |r-1/2|\sum_b u_b^3 e^{-u_b/4}
 \le C'|k-n| B_0.
\]
Indeed the probabilities are uniformly $o(1)$ on this window
and tilting multiplies each by at most $2e^{u_b/12}$.
Chernoff bounds and a union bound give uniform centered deviations
$O_{\mathbb P}(\sqrt{m_0\log N}+\log N)=o_{\mathbb P}(\sqrt N)$.
In particular $|H_k-H_n|=O_{\mathbb P}(m_0/N)$ uniformly.
Conditional on the activation times, $|D_k-D_n|$ is binomial
with parameter $|e^{-H_k}-e^{-H_n}|$. Its conditional mean is
uniformly $O_{\mathbb P}(m_0)$. Bernstein's bound and a union bound
give the same order of centered deviations. Taylor expansion using
$H_n-\psi=O_{\mathbb P}(N^{-1/2})$ and $m_0^2/N=o(\sqrt N)$
proves \eqref{eq:inc106}.

At $k_*$ the queue is empty, so exactly $k_*$ rows are discovered.
The set-union identity in Section~\ref{sec:queue106} yields
$0\le k_*-D_{k_*}\le A_{k_*}=O(\log N)$ on the preceding
event. If $k_0$ is the total number explored before this component
starts, $k_0=O(\log N)$ and $C=k_*-k_0$. Thus both root errors
are $o(\sqrt N)$; neither is discarded by treating a root as
an ordinary threshold crossing. The uniformity in
\eqref{eq:inc106} permits substitution of the random $k_*$ without
conditioning the binomial law on this stopping step.
Therefore
\[
 2(1-\chi_N)(C-n)/\sqrt N
   = 2(D_n-n)/\sqrt N+o_{\mathbb P}(1).
\]
Under the convergence assumptions of \eqref{eq:atn106}, continuity
gives $\Pr(C\le n)\to\Phi(-z/\sqrt{1+v_*})$. By Section~\ref{sec:edit106}, this is
also the limit for $\Pr(G_M=0)$. No convergence of $\chi_N$ is needed.

\subsection{A uniform bound for the crossing probability}
Normal limits for giant components in random intersection graphs
\cite{dong2022clt}, central and local limits for uniform random
hypergraphs \cite{behrisch2010}, and convergence-rate estimates for
sparse random graphs \cite{barraez2000} are prior work.
The claim below concerns the half-coverage event in our independent,
unequal-block experiment and its exact identification criterion;
it is not a claim of priority for giant-component normal approximation
or first-passage methods.
For a precise comparison, Theorem 1 of \cite{dong2022clt} assumes
$M=\lfloor\beta N^\alpha\rfloor$ equal-probability objects and
$NMp_{\mathrm{inc}}^2=\lambda>1$, with fixed parameters and $\alpha>1/2$.
In its $\alpha=1$ case let $u=\sqrt{\lambda/\beta}$ and
$r=\exp(-u/2)$. At half coverage $\beta u(1-r)=\log 2$.
Our exploration quantities for this graph have limits
$\chi=\lambda r/2$ and $v_*=\lambda r(1-r)$.
Thus the size variance $(1+v_*)/[4(1-\chi)^2]$ agrees exactly
with their Theorem 1 evaluated at their missing fraction $1/2$.
This compares the graph laws, not the entire four-channel experiment:
its raw column budget may additionally require filler columns.
Their fixed-parameter theorem does not directly give a uniform
error bound for heterogeneous triangular arrays or a conditional
minimax rate. Theorems 1 and 2 of the preprint of
\cite{behrisch2010} concern independent fixed-size hyperedges;
our block neighborhoods instead have random sizes. The joint local
limits in \cite{behrisch2014local} also concern fixed-uniformity
hypergraphs. Anastos et al.~\cite[Theorem~1.1 of the preprint]{anastos2026giant}
use local approximation and Efron--Stein to prove a giant-size CLT
for $G(N,c/N)$ with fixed $c>1$. These graph comparisons do not
establish priority for the quantitative bound.
Barbour and R\"ollin \cite{barbour2019configuration} give a quantitative
Wasserstein approximation for local statistics of a configuration
model and derive a giant-size CLT under degree assumptions. The
incidence law here has independent row--attribute bits rather than
prescribed degrees, and \eqref{eq:size160} controls a Kolmogorov
error using the finite-profile centering and variance. A separate
transfer argument would be needed; neither metric nor graph model
can simply be interchanged. We treat the quantitative approximation
as supporting analysis for the conditional testing result, not a
claim of priority over general normal approximation theory.
The incidence projection itself is exactly the established independent
attribute model, not a new graph law: each row--block bit is Bernoulli
with parameter $q_b=1-e^{-t_b}$, independently across rows and blocks.
In particular, independence of incidences is not independence of
projected edges. For three distinct rows $i,j,k$, let $A_{ij}$
indicate absence of the projected edge. Then
\[
 \operatorname{Cov}(A_{ij},A_{ik})=
 \prod_b(1-2q_b^2+q_b^3)-\prod_b(1-q_b^2)^2>0
\]
if at least one $q_b$ lies strictly between zero and one and all
$q_b<1$. The inequality follows blockwise from $q_b^3(1-q_b)>0$
for such a block. Conditioning on all block cardinalities instead
gives independent uniform subsets of their respective sizes,
with possible repeated subsets. Neither observation supplies an
exact reduction to an independent-edge graph or a simple uniform
hypergraph, nor does it exclude an asymptotic transfer under
additional assumptions.
Bradonji\'c et al.~\cite[Thms.~1.1--1.3]{bradonjic2013} study the
emergence of a largest component under restrictions on the maximum
attribute probability and $N\sum_b(1-e^{-t_b})^2$.
The independent-hyperedge framework of Bollob\'as, Janson and Riordan
\cite[Thm.~1.5]{bollobas2011clustering} gives a branching-process
characterization of giant size, whereas our individual block
neighborhoods have random cardinality. Wang \cite[Thms.~2.1--2.3]{wang2025critical}
and Haig and Wang \cite[Thms.~1.1--1.3]{haigwang2025} study scaling
limits at the graph's emergence threshold. Our half-coverage crossing
is instead at a macroscopic component size. None of these cited
results by itself supplies the sign-ambiguity criterion for the
four-channel experiment or the two matching conditional testing bounds.
Even knowing $C$ exactly cannot give the latter uniformly on fixed
masks: the all-row single block and the two halves joined by a single
bridge in Theorems~\ref{thm:one107} and~\ref{thm:bridge107} both have
$C=N$, yet their advantages have orders $N^{-1/2}$ and $N^{-1}$.
This comparison uses the same row/anchor count conditions, not the
claim that either design is typical at the half-coverage crossing.
\paragraph{Uniform approximation.} For arrays in the setting of Theorem~\ref{thm:window108} with
$B_0$ and $|z_N|=|\sqrt N(\psi-\log 2)|$ bounded, put
\[
 X_N=2(1-\chi_N)(C-n)/\sqrt N,\qquad
 F_N^*(x)=\Phi((x-z_N)/\sqrt{1+v_N}).
\]
Uniformly under common bounds on these quantities and the model's
anchor-count scale, for all sufficiently large $N$,
\begin{align}
 \left|\Pr(G_M=0)-F_N^*(0)\right|&\le A/\sqrt N,\label{eq:quant147}\\
 \sup_x|\Pr(X_N\le x)-F_N^*(x)|&\le A/\sqrt N.\label{eq:size160}
\end{align}
The second estimate implies the first by the deterministic criterion
and exponentially rare anchor failure. Neither $\chi_N$ nor $v_N$
needs to converge. The rate in \eqref{eq:size160} is optimal among
continuous cdf approximations, as shown below.

\paragraph{Localization and a coupling for moments.}
Write $T_N=2(D_n-n)/\sqrt N$.
Fix $D>1$ and take $m=\lceil L_D\sqrt{N\log N}\rceil$.
The early Laplace bound gives $D_k>k$ for all
$A_D\log N\le k\le aN$ except with probability $O(N^{-D})$.
On $[a,1/2-m/N]$ the lower concave-curve bound used above gives
$g(r)-r\ge c m/N$, and at $1/2+m/N$ the tangent bound gives
$g(r)-r\le-c m/N$ (rounding changes neither bound for large $N$).
Here the $O(N^{-1/2})$ deterministic displacement of $\psi$
is absorbed by $m/N$. By \eqref{eq:tail106}, a union bound costs at
most $O(N\exp(-c' m^2/N))$; choose $L_D$ sufficiently large.
The same queue argument then locates the component's start after
$k_0=O_D(\log N)$ explored rows and its end at $|k_*-n|\le m$.
It is the largest: if a later component were at least as large, its
start would be at most $n+2m+O_D(\log N)$ and it would still be
active at $\lfloor3N/4\rfloor$, where the negative discovery gap
is fixed and the number of roots is at most $3m+O_D(\log N)$.
The tail bound at this step rules this out. Earlier components
have total size at most $k_0$. All these assertions hold with
failure probability $O(N^{-D})$.

For $j=|k-n|\le m$, the centered log-mgf of the signed exposure
increment $N(H_k-H_n)$ has second derivative bounded by $A j$
on $|\lambda|\le1/12$, as in \eqref{eq:inc106}. Chernoff bounds
with $\lambda$ of order $\min(1,\sqrt{\log N/j})$ and a union bound
therefore give, simultaneously for all such $k$,
\[
 |N(H_k-H_n)-N(f(k/N)-\psi)|
 \le A_D(\sqrt{m\log N}+\log N).
\]
The zero increment is handled separately. Also
$|H_n-\psi|\le A_D\sqrt{\log N/N}$ by \eqref{eq:tail106}.
On this event $|H_k-H_n|\le A m/N$ uniformly. Conditional on the
full activation times, the unsigned count increment is binomial
with mean $N|e^{-H_n}-e^{-H_k}|\le A m$. Bernstein's inequality
and a union bound give a centered count error of at most
$A_D(\sqrt{m\log N}+\log N)$ on this activation event with
conditional failure probability $O(N^{-D})$. No conditioning on
$k_*$ has been used. The mean for the signed increment is
$N(e^{-H_n}-e^{-H_k})$. Taylor expansion of the exponential and
$f$ on this window shows that its difference from $\chi_N(k-n)$
is bounded by
\[
 A_D\bigl(\sqrt{m\log N}+\log N+m^2/N
                 +m\sqrt{\log N/N}\bigr)
 =O_D(N^{1/4}(\log N)^{3/4}).
\]
Substitute $k_*$ only after obtaining these simultaneous bounds.
Since $0\le k_*-D_{k_*}\le A_{k_*}=O_D(\log N)$ and
$C=k_*-k_0$, we obtain
$|X_N-T_N|\le A_D N^{-1/4}(\log N)^{3/4}$ off an event of
probability $O(N^{-D})$. A direct cdf shift gives only the coarser
rate $N^{-1/4}(\log N)^{3/4}$.

\paragraph{Comparing events at a fixed threshold.}
Fix $D>2$ above. Uniformly for deterministic integers
$s\in\mathcal J=[n-2m,n+2m]\cap\mathbb Z$ we claim
\begin{equation}\label{eq:strip185}
 \Pr\big(\{C\le s\}\mathbin{\triangle}\{D_s\le s\}\big)
       \le A/\sqrt N .
\end{equation}
The key is to charge each possible start or end time separately.
Use localization only for set inclusions. All probability calculations
below concern deterministic indices under the original law.

\emph{The component ends at or after $s$.}
On the localization event write $j=k_0\le A_D\log N$. Then $D_j\le j$
(the queue was empty, with $D_0=0$). Localization ensures $j<s$.
If $C>s$, then $k_*=j+C>s$ and at least $s+1$ rows are discovered
at step $s$. At most $j+1$ roots have started, so the set-union
identity gives $D_s\ge s-j$. If $C\le s$ and $k_*\ge s$,
monotonicity and the empty queue at $k_*$ give
$D_s\le D_{k_*}\le k_*\le s+j$.
Thus a disagreement in this case requires
\[
 D_j\le j,\qquad |D_s-s|\le j.
\]
The early Laplace and binomial estimates above give
$\Pr(D_j\le j)\le A e^{-cj}$, including $j=0$.
Write $Y$ for all activation times. Given $Y$ and $D_j=d$,
$D_s-d$ has law $\mathrm{Bin}(N-d,1-e^{-(H_s-H_j)})$.
On $H_j\le1/4$ and $|H_s-\log 2|\le1/10$ its parameter stays
in a compact subinterval of $(0,1)$. For $d\le j$ each atom is
at most $A/\sqrt N$ by Stirling's bounds. Hence the joint probability
of $D_j\le j$, $|D_s-s|\le j$ and the good exposure event is at
most $A(2j+1)\Pr(D_j\le j)/\sqrt N$: condition first on the
activation times and the count $D_j$, then integrate. For the bad
exposure $H_j>1/4$, the conditional success probability of $D_j$ is
at least $1-e^{-1/4}$, while $j=O(\log N)$, so the joint event
$D_j\le j$ has probability $O(e^{-cN})$ there. The exceptional $H_s$
tail is also exponentially small by \eqref{eq:tail106}. Summing costs at most
$A\sum_{j\ge0}(2j+1)e^{-cj}/\sqrt N+O(e^{-c'N})$.

\emph{The component ends before $s$.}
For each possible $k=k_*<s$ in $\mathcal J$ put
$\ell=s-k$ and $W=D_s-D_k$. Disagreement requires
\[
 W>\ell,\qquad s+1-W\le D_k\le k.
\]
We first show $\Pr(W\ge\ell+h)\le A e^{-c(\ell+h)}$ for integers
$1\le h\le N$. Put $Z=N(H_s-H_k)$. Its mean is
$(f'(1/2)+o(1))\ell$ uniformly, by bounded $f''$ near $1/2$.
The independent indicators have probabilities at most
$\ell u_b e^{-u_b/3}/N$. As in \eqref{eq:inc106}, the second
derivative of the log-mgf is at most $A\ell$ for $|\lambda|\le1/12$.
For fixed small $\epsilon>0$, Chernoff's inequality therefore gives
\[
 \Pr\{Z>(f'(1/2)+\epsilon)\ell+\epsilon h\}
       \le A e^{-c_\epsilon(\ell+h)} .
\]
Also $H_k\ge\psi-\epsilon$ except with exponentially small probability.
On these good activation events the conditional binomial mean of $W$
is bounded by
\[
 e^{-H_k} Z\le e^{-\psi+\epsilon}
 ((f'(1/2)+\epsilon)\ell+\epsilon h)\le(1-\eta)(\ell+h)
\]
for some $\eta>0$, since $\limsup\chi_N\le\log 2<1$.
A conditional Chernoff bound proves the tail claim.

Given $Y,W=w$, the multinomial law of the three threshold regions gives
\[
 D_k\ \sim\ \mathrm{Bin}\left(N-w,
       \frac{1-e^{-H_k}}{1-e^{-H_k}+e^{-H_s}}\right).
\]
For $w\le N/2$ and both exposures within $1/10$ of $\log 2$,
the largest atom is at most $A/\sqrt N$. The excluded cases cost
$O(e^{-cN})$ per pair by the tail claim and \eqref{eq:tail106}.
The required integer interval contains $(w-\ell)_+$ points.
Consequently the contribution at this $k$ is bounded by
\[
 A E(W-\ell)_+/\sqrt N+O(e^{-cN})
 \le A' e^{-c'\ell}/\sqrt N+O(e^{-cN}).
\]
Sum over $\ell\ge1$ and add the localization failure to obtain
\eqref{eq:strip185}. No bound on restarts after $k_*$ is needed.

\paragraph{Smoothing and the lattice scale.}
Put $r=s/N$, $q_0=g(r)$, $q=1-e^{-H_s}$,
$S_r=\sqrt N(H_s-f(r))$ and
$v(r)=N^{-1}\sum_b u_b^2 e^{-ru_b}(1-e^{-ru_b})$.
Then $\mathrm{Var}(S_r)=v(r)$, and $v, v', f', f''$ are uniformly
bounded near $1/2$ by the budget: for $u_b\le1$ bound the numerators
by $A u_b^2$, and for $u_b>1$ use $u_b^3e^{-u_b/3}\le A u_b$.
The same estimates bound the sum of third absolute moments of the
independent centered summands of $S_r$ by
$A N^{-3/2}\sum_b u_b^3\min(1-e^{-ru_b},e^{-ru_b})=O(N^{-1/2})$.

Given $Y$, apply binomial Berry--Esseen to $2(D_s-s)/\sqrt N$
on $|H_s-\log2|\le1/10$, with uniform error $O(N^{-1/2})$.
The complement is exponentially rare. Replace the conditional
standard deviation $2\sqrt{q(1-q)}$ by $2\sqrt{q_0(1-q_0)}$ at
expected cdf cost $O(E|H_s-f(r)|)=O(N^{-1/2})$ since both scales
are bounded away from zero there. Taylor expansion replaces the mean
by $\mu_s+2e^{-f(r)}S_r$, where $\mu_s=2\sqrt N(g(r)-r)$, at cost
$O(\sqrt N E(H_s-f(r))^2)=O(N^{-1/2})$.
In the resulting smoothed cdf replace the centered summands one at a
time by independent centered normals of matching variances. The first
two moments cancel, the third derivative is uniformly bounded, and
the Gaussian third absolute moments are bounded by constant multiples
of the original ones by monotonicity of moment norms. Convolution gives
\[
 \Pr(D_s\le s)=\Phi(-\mu_s/\sigma_s)+O(N^{-1/2}),\qquad
 \sigma_s^2=4q_0(1-q_0)+4e^{-2f(r)}v(r).
\]
This argument allows $v(r)=0$.

Write $x_s=2(1-\chi_N)(s-n)/\sqrt N$. Taylor expansion gives
\[
 \mu_s=z_N-x_s+O((1+x_s^2)/\sqrt N),\qquad
 \sigma_s^2=1+v_N+O((1+|x_s|)/\sqrt N).
\]
Thus the two normal arguments $-\mu_s/\sigma_s$ and
$(x_s-z_N)/\sqrt{1+v_N}$ differ by at most $A(1+x_s^2)/\sqrt N$.
Since $|x_s|=O(\sqrt{\log N})$, this is uniformly $o(1)$.
The normal density between them is at most $A e^{-c x_s^2}$ by
bounded $z_N,v_N$. The mean value theorem now costs only
$O(N^{-1/2})$ even at the edges of $\mathcal J$.
Together with \eqref{eq:strip185} this proves the asserted rate
at the grid points. Outside the window the two tails are $O(N^{-1})$
by localization and the normal tail bound, increasing $L_D$ if needed.
Rounding down to the grid costs $O(N^{-1/2})$ by bounded normal density.

Finally, a fixed bounded interval carries at least half the mass of
$X_N$ for large $N$ by \eqref{eq:size160} and bounded $z_N,v_N$.
It contains only $O(\sqrt N)$ grid points since $1-\chi_N$ stays
bounded below. Some jump is at least $c/\sqrt N$, and every continuous
cdf incurs at least half that jump in uniform error. This lower bound
does not apply to the single threshold in \eqref{eq:quant147}.

For $x\ge0$ the conditional cdf of $X_N$ given $G_M>0$ differs
from $(F_N^*(x)-F_N^*(0))/(1-F_N^*(0))$ by at most the right side
of \eqref{eq:size160}, up to a constant. Indeed $1-F_N^*(0)$ is
bounded away from zero in a bounded window, $1-\chi_N>0$ eventually,
and the events $G_M>0$ and $X_N>0$ agree except for anchor failure.
This gives a finite-size approximation to the positive component
excess, not to $N G_M$: the matching rate in
Theorem~\ref{thm:window108} has unspecified constants and does not
identify a limiting distribution for the advantage. Neither this
conditional statement nor the zero-event estimate identifies the
risk of a single rule chosen before the mask is drawn.

\section{From the row graph to testing bounds}\label{sec:details108}

\subsection{Root probabilities and the size of the largest component}
Throughout this section $K=2$, $R=1$, $Lw=O(1)$ and $\psi\to\log 2$.
By \eqref{eq:profile106} and the budget comparison following it,
$B_0=\sum_b t_b\min(1,u_b)=O(1)$ and $\max_b t_b$ is bounded.
When an incidence is independently deleted with probability $\beta$,
the remaining indicators are independent with exponents
$t'_b=-\log(1-(1-\beta)(1-e^{-t_b}))$. This operation is on
distinct row--block hits, irrespective of multiplicity.
For a common bound $T$ on $t_b$, the identity
$t'_b=t_b-\log(1+\beta(e^{t_b}-1))$ implies
$t'_b\ge (1-\beta e^T)t_b$ and $t'_b\le t_b$, also when $t_b=0$.
Choose $\beta_0$ so that $c=1-\beta_0 e^T>0$ and
$c^2\log 2>0.65$. Concavity gives
$1-e^{-c u_b/2}\ge c(1-e^{-u_b/2})$, hence
$\psi'\ge c^2\psi\ge0.65$ eventually, uniformly for all
$\beta\in[0,\beta_0]$. The thinned budget is at most $B_0$.
The uniformity is needed when choosing the deletion probability
in the cut proof: the root exponent must not vanish as $\beta$ tends
to zero.

Explore the thinned component of a prescribed row first, continuing
with restarts when necessary. Use the coupling of
Section~\ref{sec:queue106}, marking thinned variables with primes.
If its size is $s$, then $D'_s\le s$. For $x=s/N$ small the
Laplace estimate from Section~\ref{sec:window106} gives
\[
 -\log E e^{-NH'_s/2}\ge s\psi'/(1+A x).
\]
For clarity, one block contributes
$-\log[e^{-xu'}+(1-e^{-xu'})e^{-u'/2}]$, $u'=Nt'_b$.
Its derivative in $x$ is
$u'(1-e^{-u'/2})/[1+(e^{xu'}-1)e^{-u'/2}]$.
The denominator is at most $1+Ax$ for $x\le1/4$.
Choose $1<b<1.3$ and then $a>0$ small. For $x\le a$,
$\Pr(H'_s\le bx)\le e^{-c_1s}$. Otherwise the conditional mean
of $D'_s$ is at least $N(1-e^{-bx})\ge(1+c_2)s$.
A binomial lower tail bound gives $\Pr(D'_s\le s,H'_s> bx)
\le e^{-c_3s}$ with constants independent of $\beta$. For
$a\le x\le1/3$, concavity of the exposure gives a discovery
curve at least $1-e^{-1.3x}$. The function $1-e^{-1.3x}-x$
is concave, vanishes at zero and is positive at $1/3$
(since $1.3/3>\log(3/2)$), so it has a positive minimum on
$[a,1/3]$. Apply \eqref{eq:tail106} with a fixed fraction of
that minimum to bound $\Pr(D'_s\le s)$ by $A e^{-c_4N}$.
Combining the two ranges proves $\Pr(|\mathcal C'(i)|=s)\le
A e^{-b_0s}$ for $1\le s\le N/3$, with an exponent independent
of $\beta\in[0,\beta_0]$. No conditional independence between
components or roots is asserted.

For the original array, on any compact subinterval of $(0,1/2)$
the curve $g(x)\ge1-e^{-2x\psi}$ exceeds $x$ by a fixed gap
eventually. By \eqref{eq:tail106} there is no restart from
$\lceil aN\rceil$ through $\lfloor(1/2-a)N\rfloor$ with high
probability for each small fixed $a>0$. This gives
$C\ge(1/2-2a)N-O(1)$. At $x=1/2+a$, the tangent at $1/2$
gives a fixed negative gap since the slope is at most
$2\psi e^{-\psi}\to\log 2$. Starting separately at each possible
root, a component larger than $\lfloor xN\rfloor$ requires
$D_{\lfloor xN\rfloor}+1>\lfloor xN\rfloor$.
A union bound proves $C/N\to1/2$ in probability. In the narrower
window, \eqref{eq:atn106} and \eqref{eq:inc106} yield
\[
 2(1-\chi_N)(C-n)/\sqrt N\Longrightarrow
 \mathcal N(z,1+v_*),\qquad \limsup_N\chi_N\le\log 2 .
\]
The deterministic criterion, anchor concentration and continuity
at zero justify the conditioning in Theorem~\ref{thm:window108}.

\subsection{Bookkeeping for the weighted and mixture bounds}
For the cut proof of Theorem~\ref{thm:window108}, the set $A$
chosen after splitting $S$ is internally connected by its selected
blocks and has $|A|\le C/2\le N/3$. Given a witness in the original
mask, the internal spanning-tree incidences and the crossing
incidences are disjoint. Deleting the latter leaves no row outside
$A$ accessible through selected blocks, and no unselected block
accessible from $A$. Retaining the former connects all its rows.
Thus the event used in the thinning argument gives a component of
\emph{exactly} that size, even when unselected blocks used to connect
several rows of $A$. Witnesses can be chosen lexicographically from
the finite mask before thinning; no union bound over all witnesses
is required. The root estimate bounds each witness-size event after
division by its conditional detection probability. Summing over sizes
then gives \eqref{eq:tail108}.

For the final moment bound, $\sum_j p_{ij}\le D_i$ because each
block containing $i$ contributes $(d_b-1)/d_b$. Put
$M_i=D_i+l_i$. Weighted Jensen (adding a zero term to reach total
weight $D_i$ if necessary) gives
\[
 d_i(a')^3\le D_i^2\sum_j p_{ij}\max(M_i,M_j)^9.
\]
Charge an unordered edge to an endpoint of maximal $M$ (breaking ties
by label). For its two ordered terms, $D_i^2+D_j^2\le
2\max(M_i,M_j)^2$. Summing the charge at vertex $i$ costs at most
$2M_i^{11}\sum_j p_{ij}\le2M_i^{12}$. The root tail and the
independent Bernoulli bound on $D_i-1$ give a uniformly bounded
expectation of $M_i^{12}$, without independence across vertices.
Markov's inequality gives the claimed $O_{\mathbb P}(N)$ sum.

For the upper bound, the low-multiplicity candidate and pool
counts in Section~\ref{sec:window108} give a feasible location prior.
Section~\ref{sec:pool162} records every channel, its exact shifts,
and a finite weighted divergence bound for that prior.

\subsection{The full four-channel prior and a weighted pool bound}\label{sec:pool162}
Fix the mask, $n<C\le 2N/3$, and $r=C-n$. Choose the flat
rows $w_1=(1,1)/\sqrt2$, $w_2=(1,-1)/\sqrt2$. Let $d_i$ count
all retained reference entries of row $i$ in blocks hitting at
least two distinct rows, and let $A_{i2}$ count the retained
second-coordinate anchors. Partition any set of at least $r$
candidate rows in ${\cal C}$ into $r$ nonempty pools. In each pool
choose one exceptional row with any fixed probability vector
$(p_i)$, independently across pools. Assign it and the rows outside
${\cal C}$ to $w_2$, and all remaining rows to $w_1$. Every draw
has exactly $n$ rows of each direction, so $V^{\mathsf T}V=nI_2$
without conditioning the locations. Use $u_\sigma=\sigma\Delta$,
$v=0$, $\sigma\in\{-1,1\}$, and \eqref{eq:lift105}. In each
multirow block correct along $w_2$ in ${\cal C}$ and along $w_1$
elsewhere. In a single-row block correct along the missing direction;
empty blocks can use either. No multirow block crosses components.
All loadings satisfy exact sharing and the neighborhood for large $N$.

\paragraph{An exact channel audit.}
Both calibration and response means are fixed at $c$ and one,
respectively, for every location and sign. In a single-row block
all reference means are exactly $1/\sqrt n$, even when the
location changes its correction label: $w_k^{\mathsf T}ce_1=1$
and the correction is orthogonal to $w_k$. Outside the candidate
set all observed means are also fixed. Thus in this particular
known-partition flat construction the single-row references may
be discarded as a common independent factor, not just as a
factor common within each opposite pair. The only
nonconstant coordinates are the row anchors and active references;
they are independent across rows conditional on the choices.
The ordinary-row product law is a reference probability law,
not necessarily a feasible frame. Relative to this law, the
exceptional Gaussian shift $a_{i,\sigma}$ has squared norm
and squared sign difference
\begin{align}
 \|a_{i,\sigma}\|^2&=4A_{i2}/n+
       \frac{4\Delta^2 d_i}{n(1+\sigma\Delta)^2},\nonumber\\
 \|a_{i,+}-a_{i,-}\|^2&=\beta d_i,\qquad
 \beta=\frac{16\Delta^2}{n(1-\Delta^2)^2}.
 \label{eq:shifts162}
\end{align}
In particular the total number of single-row reference entries
is irrelevant to this upper-bound calculation. The lower bound
continues to use its original count hypotheses.

\paragraph{Finite weighted mixtures.}
For independent row backgrounds let $L_{i,\pm}$ be the Gaussian
shift likelihoods and $D_i=L_{i,+}-L_{i,-}$. Put
$M_i=E_0D_i^2$, $J_i=E_0(D_i^2/L_{i,-})$ and
$U_i=E_0L_{i,-}^{-1}$. The pool densities are
$Q_\pm=\sum_i p_i L_{i,\pm}$ relative to the product law.
Reciprocal convexity and independence give
\begin{equation}\label{eq:weighted162}
 \chi^2(Q_+\Vert Q_-)\le
 \sum_i p_i^2\left[p_i J_i+M_i\sum_{j\ne i}p_j U_j\right].
\end{equation}
Indeed multiply $(\sum_i p_iD_i)^2$ by
$\sum_j p_j/L_{j,-}$. Every cross term vanishes by centering
of a row not in its denominator, including when $j$ is one
of the two cross-term indices. The diagonal terms give the
right side. Here $U_i=e^{\|a_{i,-}\|^2}$ and
$J_i=e^{\beta d_i}-1$. For $\|a_{i,\pm}\|\le B$ on the chosen
set, $M_i\le e^{B^2}(1+B^2)\beta d_i$: along the segment
between shifts the squared $L^2$ norm of the directional
derivative in direction $h$ equals
$e^{\|a\|^2}(\|h\|^2+(a^{\mathsf T}h)^2)$, by the Gaussian
moment identity. Also $J_i\le e^{4B^2}\beta d_i$ since the
sign difference has norm at most $2B$. With
$C_B=\max\{e^{2B^2}(1+B^2),e^{4B^2}\}$, the right side
of \eqref{eq:weighted162} is at most $C_B\beta\sum_i p_i^2d_i$.
The bound is minimized within a pool with positive $d_i$ by
$p_i=d_i^{-1}/\sum_j d_j^{-1}$, by Cauchy--Schwarz. A zero
$d_i$ permits a point mass there instead. For the selected pools
$S_g$ the resulting finite-mask bound is
\begin{equation}\label{eq:harmonic162}
 G_M\le\frac14\sqrt{\exp\left(C_B\beta
       \sum_{g=1}^r\frac{1}{\sum_{i\in S_g}d_i^{-1}}\right)-1},
\end{equation}
with reciprocal sum interpreted as zero in a pool containing
a zero. Let $P_\pm$ denote the full product mixtures. Use the
product identity for chi-square divergence, $1+x\le e^x$, and
the equal-prior Bayes bound
\[ G_M\le\tfrac12\operatorname{TV}(P_+,P_-)
   \le\tfrac14\sqrt{\chi^2(P_+\Vert P_-)}. \]
It is an upper bound from a specific feasible prior, not an
optimal prior characterization. Taking the low-multiplicity
candidates above gives $d_i\le2I/C=O_A(1)$ and $B=O_A(1)$
under the anchor upper counts. Their comparable-size pools yield
$\sum_g(\sum_{i\in S_g}d_i^{-1})^{-1}=O_A(r^2/N)$.
Since $\beta=O(N^{-2})$, this recovers the upper rate of
Theorem~\ref{thm:window108}, also for singleton pools or $r=1$.
\subsection{Scheduling weighted pairs}\label{sec:schedule161}
For fixed nonnegative weights on a graph with $C$ vertices, write
$d_i=d_i(a)$ and put
\[
 \Lambda(a)=\int_0^\infty\sqrt{\#\{i:d_i\ge s\}}\,ds.
\]
Process positive edges in any fixed order. Allocate edge $ij$ a
measurable union of free intervals of total length $a_{ij}$ inside
$[0,2\max(d_i,d_j)]$, with no simultaneous incident edges.
Previously allocated edges at its endpoints exclude at most
$d_i+d_j-2a_{ij}$ units of time, so the available measure is at
least $2a_{ij}$. Finitely many interval endpoints suffice by
induction. Let $T(t)$ be the number of scheduled edges at time $t$.
Charge each scheduled edge to its endpoint with larger $d_i$,
using a fixed tie rule. These endpoints are distinct at each time,
and their loads are at least $t/2$. Consequently
\begin{equation}\label{eq:schedule161}
 \begin{split}
 Z=\int\sqrt{T(t)}\,dt&\le 2\Lambda(a)\\
 &\le \frac{2q}{q-2}\sqrt C
       \left(C^{-1}\sum_i d_i^q\right)^{1/q},\qquad q>2.
 \end{split}
\end{equation}
For the second inequality put
\[
 m_q=(C^{-1}\sum_i d_i^q)^{1/q}.
\]
Integrate the pointwise bound $\sqrt C\min(1,(m_q/s)^{q/2})$,
splitting at $m_q$. In particular $q=3$ gives the required bound.
The schedule depends only on the mask and weights.
\subsection{Concentration of the total load}\label{sec:load209}
The estimate $E\sum_i M_i^{12}=O(N)$ controls the cost in probability.
To bound the exceptional probability for fixed comparison constants,
we need a tail estimate for the sum itself.
For each fixed $h>0$ we can choose the cut constant $\delta>0$ and
$K_h<\infty$ so that
\begin{equation}\label{eq:load209}
 \Pr\left\{\sum_{i=1}^N(D_i+l_i)^{12}>K_h N\right\}=O_h(N^{-h}).
\end{equation}
Here $D_i$ denotes the block count plus one in the cut construction.
The assumptions of Theorem~\ref{thm:window108} suffice.
The argument uses a single thinned graph to control a conditional
expectation. It does not require the loads at different rows to be
independent.

\paragraph{A bounded statistic of the thinned graph.}
Let $b_0$ be the uniform root exponent above. Take $R_N=\lceil k_h\log N\rceil$
with $k_h b_0/2>h+2$. Increase $k_h$ if necessary so that
$\Pr(\max_i D_i>R_N)=O(N^{-h})$ by the independent block bound.
Take $0<a<b_0/2$ with $a k_h<1/8$. Choose $0<\beta\le\beta_0$ and
then $\delta>0$ so that $-2\log(1-\beta)-\delta\log\beta\le a$.
By the deletion argument, $\Pr(l_i\ge s)\le A e^{-b_0s/2}$.
Outside probability $O(N^{-h})$ every $D_i,l_i$ is at most $R_N$.
For a thinning write $s_i$ for the size of the component of row $i$
and put
\[
 F(s)=s^{12}e^{as}\mathbf1_{\{s\le R_N\}},\qquad
 Y=\sum_i\big\{(D_i\wedge R_N)^{12}+F(s_i)\big\}.
\]
Here $\wedge$ denotes minimum and $D_i$ uses the original mask. For large $N$, $R_N<N/3$.
The uniform thinned-root estimate gives $EY\le A N$ since
$\sum_{s\ge1}s^{12}e^{-(b_0-a)s}<\infty$.
On the stated good masks, $l_i^{12}\le 1+E[F(s_i)\mid M]$:
for $l_i>1$ one fixed maximal witness survives as an exact component
with probability at least $e^{-a l_i}$. Thus a bound on $E[Y\mid M]$
controls the sum in \eqref{eq:load209}.

\paragraph{Independent inputs and the effective budget.}
Encode each incidence by one of three states: absent, hit and deleted,
or hit and retained. These states are independent across row--block
pairs. Changing one state affects at most two original $D_i$'s
(the second can change at the singleton threshold). In the thinned
graph inserting one incidence joins its row to at most one other
component, since all the other retained rows of that block already
form a clique. Removing it reverses such a merge. Thus the change in
$Y$ is at most
\[
 H=6R_N^{13}e^{aR_N}\le N^{1/4}
\]
eventually: each affected component contributes at most
$R_N^{13}e^{aR_N}$, even when a merge crosses the cutoff.

Expose independent inputs in a fixed order. For $u_b>1$ one input
is a single incidence state, with budget weight $w=t_b$. For
$u_b\le1$ expose the whole block as one input, with $w=u_b^2$.
In either case let $V$ be the change in the conditional expectation
of $Y$ relative to setting this input to all absent, averaging over
the same future inputs in both cases. In the first case $|V|/H$ is
bounded by the hit indicator, of mean at most $t_b$. In the second
it is bounded by $d_b\mathbf1_{\{d_b\ge2\}}$, since singleton
blocks change neither statistic. Here $d_b$ is binomial with mean
at most $u_b$. In particular
\[
 E[d_b^2 e^{d_b}\mathbf1_{\{d_b\ge2\}}]
 \le 2E[d_b(d_b-1)e^{d_b}]
 \le 2e^2u_b^2\exp((e-1)u_b).
\]
The last inequality follows by differentiating the generating
function twice. Hence, conditionally on the past,
$E[(V/H)^2 e^{|V|/H}]\le A w$. For the Doob increment
$\Delta=V-E[V\mid\mathrm{past}]$, Taylor's inequality and
$\log x\le x-1$ give
\[
 \log E[e^{\lambda\Delta}\mid\mathrm{past}]
 \le E[e^{\lambda V}-1-\lambda V\mid\mathrm{past}]
 \le A\lambda^2 H^2 w,\qquad |\lambda|H\le1 .
\]
The sum of input weights is exactly
$\sum_{u_b>1}Nt_b+\sum_{u_b\le1}u_b^2=NB_0$.
Exposing every tiny incidence separately would lose this budget.
Iteration gives $\log E\exp(\lambda(Y-EY))\le A'N\lambda^2 H^2$.
For the original mask $M$, conditional Jensen gives
$E\exp\{\lambda(E[Y\mid M]-EY)\}\le E\exp\{\lambda(Y-EY)\}$.
The same bound holds for the average of any deterministic number
of identically distributed copies of $Y$ on the same mask, by
pointwise convexity of the exponential; independence between copies
is not needed. On masks with all $D_i,l_i\le R_N$,
$\sum_i(D_i+l_i)^{12}\le 2^{11}(N+E[Y\mid M])$.
Thus the concentration transfers to the original load, not just
to an auxiliary thinned graph. Taking $\lambda=c/H^2$
with $c$ small bounds a deviation above the mean by $N$ with
probability at most $\exp(-c'N/H^2)\le\exp(-c'\sqrt N)$.
Combining with the cutoff failures and
$(x+y)^{12}\le2^{11}(x^{12}+y^{12})$ proves \eqref{eq:load209}.

Consequently, on $n<C\le2N/3$, the scaled cut weights have cost at
most a fixed $A_h$ except on a set of probability $O_h(N^{-h})$,
by the degree calculation above and $C>N/2$. This is an unconditional
exceptional probability. It gives no relative bound after conditioning
on an arbitrarily rare component size.

\subsection{Why even the closest pair is too optimistic}
The exponential tails of $l_i,D_i$ imply
$\max_i(l_i+D_i)=O(\log N)$ with high probability. On the
same event as the cut construction, $a'_{ij}\le A(\log N)^3p_{ij}$.
Thus \eqref{eq:energy108} implies, for every feasible frame,
\[
 \sum_{i<j,\ i,j\in{\mathcal C}}p_{ij}\det(V_{ij})^2\ge c_4r/(\log N)^3 .
\]
Consider any opposite pair at mean distance $s$. If $s\ge c_5\Delta$
for a small fixed $c_5$, the desired lower bound follows immediately.
Otherwise the anchor and response channels imply
$\|V^+-V^-\|_{\mathrm F}\le A s$ and $|v^+-v^-|\le s/\sqrt l$.
The calibration argument in the proof of Theorem~\ref{thm:one107} gives
$\|F_b^+-F_b^-\|\ge c_6\Delta$ in every block. Normalize this
difference to a unit vector $q_b$. Taking one reference
difference $e_{ib}$ for each active incidence gives
\[
 c_6\Delta\, |(v_i^+)^{\mathsf T}q_b|
 \le \sqrt n\, |e_{ib}|+A\|v_i^+-v_i^-\|.
\]
In a basis with first vector $q_b$, each squared determinant
of unit rows is at most twice the sum of their squared projections.
Summing with coefficients $1/d_b$ inside each block and then
over blocks bounds the preceding weighted sum for $V^+$ by
$A(n+\max_i D_i)s^2/\Delta^2$. This proves
$H_M\ge c_7\sqrt r/(N\log^{3/2}N)$ with high probability.
On the other hand the construction with fixed exceptional locations
gives $H_M=O_{\mathbb P}(\sqrt r/N)$ when $C>n$ in the stated
window. We do not claim removal of the logarithm for distance.
\subsection{Moment and small-advantage control in the random window}\label{sec:moments163}
The in-probability rate alone does not bound moments: a rare mask can
have substantially more power. We verify the additional tail control
needed to average the \emph{conditional} minimax advantage. Assume the
hypotheses of Theorem~\ref{thm:window108}, with $B_0$ and
$|z_N|=|\sqrt N(\psi-\log 2)|$ bounded. No convergence of $v_N$ or
$\chi_N$ is needed. For each fixed $q>0$, there are positive constants
$c_q,C_q$ such that, for all sufficiently large $N$,
\begin{equation}\label{eq:moment163}
 c_q\le E_M[(NG_M)^q]\le C_q,\qquad
 c_q\le E_M[(NG_M)^q\mid G_M>0]\le C_q',
\end{equation}
where the conditional upper constant $C_q'$ can be larger.
There are positive constants $c,A,K_*$ such that
\begin{equation}\label{eq:small163}
 \begin{aligned}
 \Pr(0<NG_M\le t)&\le A t+A e^{-cN} &&(0<t\le1),\\
 \Pr(0<NG_M\le t)&\ge c t &&(K_*/\sqrt N\le t\le1).
 \end{aligned}
\end{equation}
The bounds hold also conditionally on $G_M>0$, with adjusted
constants. The interval above the lattice scale therefore has
linear small-ball order. We do not assert a density or a limit law
for the advantage.

\paragraph{Active reference entries have exponential concentration.}
Let $X_b$ be the total number of retained entries of block $b$ and
$I_b$ that number if at least two distinct rows are hit, zero otherwise.
Write $\mu_b=Nh_bp\le u_b$, so $X_b$ is binomial of mean $\mu_b$ and
$I=\sum_b I_b$ is a sum of independent variables. We use the raw
entry counts here, not the distinct row incidences of the cut proof.
For $\mu_b\le1$,
\[
 E2^{I_b}-1\le E[(2^{X_b}-1)\mathbf1_{\{X_b\ge2\}}]
 \le \tfrac12 E[X_b(X_b-1)2^{X_b}]
 \le 2\mu_b^2e^{\mu_b}\le6\mu_b^2.
\]
The third inequality follows by twice differentiating the binomial
probability generating function (and is trivial for fewer than two
trials). For $\mu_b>1$, $E2^{I_b}\le E2^{X_b}\le e^{\mu_b}$.
Thus $\log E2^I\le6\sum_b\mu_b\min(1,\mu_b)\le6NB_0$.
In particular, for a fixed $A$ large enough depending on the common
budget bound,
\begin{equation}\label{eq:active163}
 \Pr(I>AN)\le \exp(6NB_0-AN\log 2)\le e^{-N}.
\end{equation}
This remains valid with arbitrarily many tiny blocks or repeated hits
on a single row; the total number of raw reference entries can be much
larger. A bound based on that total would not suffice.

\paragraph{Common mask event and the upper moment.}
Let $\mathcal E$ require the counts of Section~\ref{sec:gap107},
$I\le AN$ and $C\le2N/3$. The count failures are exponentially small
by binomial concentration and a union bound over $O(N)$ rows and
coordinates. For $C>2N/3$, the first-root exploration implication
of Section~\ref{sec:queue106}, the fixed negative discovery gap at
$2/3$ (by the tangent bound at $1/2$), and \eqref{eq:tail106} give
an exponentially small probability after a union bound over $N$ roots.
Together with \eqref{eq:active163}, $\Pr(\mathcal E^c)\le A'e^{-cN}$.
On $\mathcal E$, the deterministic zero criterion and the uniform
constant in the pool upper bound \eqref{eq:harmonic162} imply
\[
 0\le NG_M\le C_0 (C-n)_+/\sqrt N.
\]
In particular the bound includes $C=n$, with no division by a zero
excess. For the remaining probability calculation use the coupling
in the proof of \eqref{eq:size160}, not a normal approximation to
$G_M$. For every fixed $D>0$ it gives
$|X_N-T_N|\le A_D N^{-1/4}(\log N)^{3/4}$ outside probability
$O(N^{-D})$, where $X_N=2(1-\chi_N)(C-n)/\sqrt N$ and
$T_N=2(D_n-n)/\sqrt N$. The concentration bound \eqref{eq:tail106}
at $n$ and the bounded drift imply $E|T_N|^q=O_q(1)$: integrate
its Gaussian-type tail up to its deterministic bound $\sqrt N$.
Since $1-\chi_N$ is bounded away from zero and $|X_N|\le\sqrt N$,
choose $D>q/2$ to conclude $E| (C-n)/\sqrt N|^q=O_q(1)$.
On $\mathcal E^c$ use $G_M\le1/2$ and the exponential failure
probability. This proves the upper bound in \eqref{eq:moment163}.

\paragraph{The lower moment and positive small-ball bound.}
Extend $B(\mathcal C)$ by zero off $n<C\le2N/3$. The feasible
weights of Section~\ref{sec:window108} satisfy
$B(\mathcal C)^3\le A''N^{-1}\sum_i M_i^{12}$ on that event.
The exponential tails of $D_i$ and $l_i$ imply
$\Pr(M_i>x)\le A_0 e^{-b_0x}$ for $x\ge0$, uniformly in $i,N$.
No independence across rows is needed. Integrating this tail gives
$E M_i^{4k}\le A_0(4k)!/b_0^{4k}$ for integer $k\ge3$.
Jensen applied to the average of $M_i^{12}$ with exponent $k/3$
therefore gives
\[
 \|B(\mathcal C)\|_k\le K_0 k^4,\qquad k=3,4,\ldots,
\]
where $K_0$ is fixed (use $(4k)!\le(4k)^{4k}$).
For $U\ge eK_0\,3^4$, take
$k=\lfloor(U/(eK_0))^{1/4}\rfloor$ in Markov's inequality to obtain
$\Pr(B(\mathcal C)>U)\le e^{-k}$. Increasing a prefactor for
smaller $U$ yields the uniform bound
\begin{equation}\label{eq:costtail186}
 \Pr(B(\mathcal C)>U)\le A_1\exp(-b_1 U^{1/4}),\qquad U\ge0.
\end{equation}
The moment-to-tail conversion is standard sub-Weibull calculus
\cite{vladimirova2020weibull}; the model-specific input is the feasible
weight bound by the average of $M_i^{12}$, with uniform row tails.
This is a stretched-exponential bound on the optimal cost, obtained
from a feasible set of weights, not an assertion that the cost is
independent of $C$.

The cost tail alone can incur a logarithmic loss when compared
with the excess. For example, if $W$ has the unit exponential law,
$X=e^{-W}$ is uniform and $B=(1+W)^4$ has the tail form in
\eqref{eq:costtail186}, yet $\Pr(X/B\le t)\sim t\log^4(1/t)$:
solve $w+4\log(1+w)=\log(1/t)$ and use $e^{-w}=t(1+w)^4$.
We instead exploit the independent inputs of the actual mask.

On $\mathcal E$ the deterministic criterion and the matching test give
\[
 G_M>0\ \Longleftrightarrow\ C>n,\qquad
 NG_M\ge c_0(C-n)/(\sqrt N B(\mathcal C))\quad(C>n).
\]
For any connected component of size $C>n$, put weight $C^2$ on
each edge of a spanning tree. For any vector, each squared pair
difference is at most $C$ times the sum of squared differences on
the tree. Summing over unordered pairs and dividing by $C$ proves
feasibility, with maximum load at most $C^3$. Hence on $\mathcal E$
positive $NG_M$ is at least $c_0N^{-7/2}$.

Apply \eqref{eq:load209} with $h=4$. Except on an event of
probability $O(N^{-4})$, the cost on $\mathcal E\cap\{C>n\}$
is bounded by a constant, so $0<NG_M\le t$ there requires
$0<X_N\le A_2 t$. For every $y>0$, bounded normal density and
\eqref{eq:size160} give $\Pr(0<X_N\le y)\le A_3 y+2A_3/\sqrt N$.
For $y<2(1-\chi_N)/\sqrt N$ the probability vanishes by integrality.
Otherwise $1/\sqrt N=O(y)$, so the bound is $O(y)$ throughout.
For $t\ge c_0N^{-7/2}$ the exceptional $O(N^{-4})$ is absorbed by
$O(t)$. Below this threshold only $\mathcal E^c$ can contribute.
This proves the first line of \eqref{eq:small163}.

Conversely on $\mathcal E$, the pool bound implies
$NG_M\le A_4(X_N)_+$ for fixed $A_4\ge1$. Thus the desired probability
is at least
\[
 F_N^*(t/A_4)-F_N^*(0)-2A/\sqrt N-\Pr(\mathcal E^c).
\]
The comparison density has a uniform positive minimum on $[0,1]$
by bounded $z_N,v_N$. Increasing $K_*$ gives the second line of
\eqref{eq:small163}. Both arguments are unconditional on the cost.

The sign-event bound \eqref{eq:quant147} shows that $\Pr(G_M>0)$
is bounded away from zero uniformly over the stated bounded windows.
Choose a fixed $t>0$ small enough in \eqref{eq:small163}; then
$\Pr(NG_M>t)$ is bounded below by a positive constant for all large
$N$. This proves the lower moment in \eqref{eq:moment163}. Conditional
moments follow by dividing by $\Pr(G_M>0)$ because the zero masks
contribute nothing. In particular $E_M G_M\asymp N^{-1}$, but this
is not a two-sided rate for $1/2-R_{\mathrm{pre}}$: the general
inequality $R_{\mathrm{pre}}\le E_M R_M$ gives only a lower bound
on that pre-design advantage. The least favorable parameter in the
conditional bound is allowed to depend on the realized mask.

\section{From incidence counts to Gaussian testing}\label{sec:capProof110}
\subsection{Proof of Theorem~\ref{thm:cap110}}

Only the zero-event statement uses no bounds on multiplicities.
Throughout this proof $q,K,R$ are fixed. If there are no specified
blocks, each block hits fewer than $K$ rows, and the finite list of
row directions in the construction \eqref{eq:lift105} gives $G_M=H_M=0$;
\eqref{eq:cap110} also gives $h=0$. Hence assume $q\ge1$, so $d\ge1$
in the allocation below. The minimum in
\eqref{eq:cap110} is attained because each dimension table has
finitely many entries in $\{0,\ldots,K\}$. Realizability means
realizability over the reals, with the same normals throughout
the table. This finite description need not be efficient in $q$.
For instance, it can be encoded by rank tests on linear systems
for membership in the spans and their intersections.

\paragraph{Why intersection dimensions are recorded.}
Even all ranks of subsets of normals need not give the
intersection dimensions. In dimension three take six normals
proportional to $(1,t,t^2)$ with $t=1,-1,2,-2,3,-3$, and
compare with the list replacing $-3$ by $-4$. Any triple is
independent by Vandermonde in both lists. The three planes
spanned by consecutive disjoint pairs share the second axis in
the first list. In the second the intersection is zero since the
last plane no longer contains this axis. With $n$ unit rows
of each of the three pair hit types, the first table has
shortfall $n$ and the second zero. Indeed each pair of planes
intersects in a line, leaving $n$ outside rows, and each plane
has $2n$ outside rows. These are costs of specified tables,
not different optimized costs for the same mask.

\paragraph{Scope of the geometric reduction.}
The allocation in \eqref{eq:box110} is a classical polymatroid
intersection with a box, and the generic-representative step is
Rado's theorem. The basis-polytope criterion for radial isotropy
is Barthe's theorem (see \cite[Proposition~2.7 and Lemma~2.6]{artstein2020}).
Indeed, for rank-one maps $B_i x=x_i^{\mathsf T}x$ the
Brascamp--Lieb dimension inequalities are equivalent to the
basis-polytope inequalities: apply the dimension condition to
the orthogonal complement of the span of a subset, and conversely
take the subset of $x_i$ perpendicular to a given subspace.
See \cite[Theorem~1.1]{garg2018bl}. We do not claim a new scaling
or matroid feasibility theorem. The statistical reduction also
requires choosing the normals, packing bounded rows, preserving
all four observation channels, and relating exact ambiguity to
positive minimax advantage. The fixed-data scaling algorithms
do not by themselves supply these steps.

Even strict rank inequalities do not guarantee a tight frame
with \emph{fixed} normals. For $K=2$, $R=1$, and $3\mid n$, take
$2n/3$ rows of each of three singleton hit types. Prescribe their
allowed unit lines by $(1,0)$, $(4/5,3/5)$ and $(4/5,-3/5)$.
Each proper nonempty subset of these three directions has weight
$2|I|/3$ strictly below its rank. Nevertheless the forced frame
operator is $n\operatorname{diag}(38/25,12/25)$, not $nI_2$.
Replacing the three lines by directions at angles $0,\pi/3,2\pi/3$
gives $nI_2$ with the same counts and dimension table.
Thus ordinary Schur--Horn majorization
\cite[Theorem~4.6]{antezana2005}, which does not constrain the
lines, cannot certify the prescribed-incidence construction.
The freedom to move normals in our sufficiency proof is essential;
this example is not a counterexample to Theorem~\ref{thm:cap110}.
The generalized Schur--Horn completion theorem
\cite[Theorem~1]{fickus2016completion} characterizes attainable
spectra after adding vectors with given lengths to an initial frame.
It does not impose the different allowed subspaces of our hit types.
Our use of the classical box allocation and tight-set unions in
\eqref{eq:pack187} is a sufficient row budget for the incidence
construction, not a new general polymatroid or frame completion theorem.
Likewise, the nested erasure formula \eqref{eq:residual188} follows
from the exceptional-energy realization and the single-row Lipschitz
bound; it is not a claim of a new abstract erasure principle.

\paragraph{Necessity and positive advantage.}\label{sec:capNec172}
If opposite means agree, at least one anchor per coordinate
forces the same frame and the response forces the same $v$.
The two separation constraints then give $u_+-u_-\ge2\Delta$.
For every specified block equality of calibration means gives
$(1+u_+)F_{1,+}=(1+u_-)F_{1,-}$, so the loading difference is
nonzero (both first coordinates are near $c>0$). Equality of
the reference means makes this difference perpendicular to every
hit row. Its unit direction supplies the corresponding $w_j$.
For each nonempty family of types in \eqref{eq:cap110}, project
the frame identity onto the intersection of their spans. Only
rows outside the family can supply its trace, at most $R^2$
per row. Hence $h=0$.

If $h>0$, the two compact Gaussian mean sets are therefore
disjoint. Gaussian convolution is injective on mixing measures;
the finite-experiment argument in Section~\ref{sec:risk145}
gives $G_M>0$ and $H_M>0$. This implication uses no multiplicity
bound and does not invoke the quantitative count assumptions of
Lemma~\ref{lem:weighted107}. For a direct test, every frame has
an invertible hit-row tuple in some specified block, since otherwise
normals to the hit spans give $h=0$. Choose a tuple uniformly
from the finite list of within-block $K$-subsets. Use just one
anchor per coordinate if needed. The single-tuple Gaussian sign
identity \eqref{eq:ball107} remains valid with finite padding
variances depending on the size and mask. Its signed expectation
is positive on invertible tuples and nonnegative on all others.
The average is continuous and positive on the compact parameter
set, so its minimum is positive. No uniform rate follows from
this argument.

\paragraph{Allocation.}
Fix minimizing normals with span $L$ of dimension $d$.
Inside $L$ put $W_A=L\cap L_A^\perp$. For families $F$ of
types let
\[
 f(F)=n\dim\sum_{A\in F} W_A,\qquad f(\varnothing)=0,\qquad
 b_A=R^2 m_A .
\]
For nonempty $F$, $f(F)=nd-n\dim\bigcap_{A\in F}L_A$.
Choose weights $0\le y_A\le b_A$, with
$y(F)=\sum_{A\in F}y_A\le f(F)$, of maximum total mass.
The following special case of the polymatroid box formula
\cite{edmonds2003} is proved here to specify the allocation used:
\begin{equation}\label{eq:box110}
 \sum_A y_A=\min_F\left(f(F)+\sum_{A\notin F}b_A\right)=nd-h .
\end{equation}
Indeed, for every feasible $y$ and family $F$, the total mass is at
most $f(F)+\sum_{A\notin F}b_A$. Starting at zero, raise each
coordinate once as far as allowed. Every unsaturated coordinate
then belongs to a tight set that stays tight during later updates.
For two tight families $F_1,F_2$, modularity of $y$ and submodularity
of $f$ force equality in
$y(F_1\cup F_2)+y(F_1\cap F_2)\le f(F_1\cup F_2)+f(F_1\cap F_2)
\le f(F_1)+f(F_2)$. Thus their union is tight. Take their union as $F$, or the empty set
if all coordinates saturate. This attains the upper bound
for that $F$. The empty set cannot lower the minimum below
$nd$ since $R^2N\ge nd$. At $R=1$ all right-hand sides are integers, so the
one-pass construction yields integer weights and $h$ is an
integer. Add one unrestricted type with weight $h$ and space
$L$. For any family containing this type the sum of weights
is at most $nd$, its dimension bound. No rounding of $h$
or of the other type masses has been used.

\paragraph{A bounded number of row directions.}
Here is the geometric step, with the boundary case made explicit.
Split each nonzero weight into pieces of size $n$ and at most
one smaller piece, each carrying its parent's space. Divide
the sizes by $n$ to obtain $0<p_i\le1$ with $\sum_i p_i=d$.
For chunks of size $n$ there are at most $d+2^q+1$ pieces. Their spaces $W_i$ obey
\[
       \sum_{i\in I}p_i\le\dim\sum_{i\in I}W_i
\]
for every set $I$, by taking all parents represented in $I$.

Choose one generic vector $x_i\in W_i$ per piece. The rank of
each subfamily $I$ equals
\[
 \min_{J\subseteq I}\left(|I\setminus J|+\dim\sum_{j\in J}W_j\right).
\]
For completeness, the upper bound is immediate. For the reverse
bound let $k$ be the maximum of $|J|-\dim\sum_{j\in J}W_j$ over
$J\subseteq I$. Enlarge each space by the same new $k$-space
in direct sum with $L$. The enlarged spaces have independent
representatives: for every nonempty subfamily $J$ their sum has
dimension at least $|J|$. This is the linear-space case of Rado's
theorem \cite{rado1942}. For clarity, the dimension condition alone
suffices by induction on the number of spaces. If a nonempty proper
subfamily is tight, first choose its independent representatives,
which span its sum. Quotient by this sum; each remaining subfamily
still satisfies the dimension condition by applying the original
condition to its union with the tight subfamily. Lift independent
representatives from the quotient. If no proper nonempty subfamily
is tight, choose any nonzero vector from one space and quotient by
its line: each nonempty remaining subfamily loses at most one
dimension and originally had at least one unit of slack. The
one-space case follows from positive dimension. Projection from
the enlarged spaces back to $L$ loses at most $k$ dimensions.
Each attainable rank holds generically since a witnessing minor
is a nonzero polynomial. There are only finitely many families.
Consequently $\sum_{i\in I}p_i\le\operatorname{rank}(x_i:i\in I)$.
In particular the vectors span $L$.

The vector $p$ is in the convex hull of basis indicators. To
see this, sort any linear objective in decreasing order and
greedily keep independent columns. The greedy basis saturates
the rank bound at each prefix. Summation by parts and the
equal total $d$ show its objective is at least that of $p$.
Separation proves the assertion.

\paragraph{Radial isotropy on a face.}
We include the limiting argument because exact isotropic
position by one invertible map can fail on a proper face
\cite{barthe1997,artstein2020}. In orthonormal coordinates on $L$
write
\[
 B(s)=\sum_i e^{s_i}x_ix_i^{\mathsf T},\qquad
 g(s)=\log\det B(s)-p^{\mathsf T}s .
\]
Cauchy--Binet expresses the determinant as a sum over bases
with strictly positive coefficients. Since $p$ is a convex
combination of their indicators, $g$ is bounded below.
The Hessian is a covariance of basis indicators and has norm
at most $d$. The smooth descent inequality at
$s-\nabla g(s)/d$ gives $\|\nabla g(s)\|^2\le
2d(g(s)-\inf g)$. Along a minimizing sequence,
$e^{s_i}x_i^{\mathsf T}B(s)^{-1}x_i\to p_i$ for every $i$.

Write $T_s=B(s)^{-1/2}$ and
$z_i(s)=T_s x_i/\|T_s x_i\|$. The exact identity at each
finite $s$ is
\[
 \sum_i \ell_i(s)z_i(s)z_i(s)^{\mathsf T}=I_L,\qquad
 \ell_i(s)=e^{s_i}x_i^{\mathsf T}B(s)^{-1}x_i.
\]
Apply $T_s^{-\mathsf T}$ to all specified normals, normalizing
each image separately.
Orthogonality to hit normals is preserved. Extract simultaneous
limits on the unit spheres, denoting the limiting vectors by
$z_i$ and the limiting normals by $\widetilde w_j$.
Taking limits in the finite identity gives
$\sum_i p_i z_i z_i^{\mathsf T}=I_L$. Thus the contribution
$n p_i$ can be placed on parallel rows without violating any
required incidence. The normals may lose rank in the limit.
We require only the stated orthogonalities, which are closed.
For instance, $x_1=e_1,x_2=e_2,x_3=e_1+e_2$ with weights
$(1,1/2,1/2)$ lie on a face. No invertible map makes these
weights isotropic: the first unit direction exhausts its own
energy, so the other two images must be perpendicular to it,
contrary to their independence. The normalized images under
$\operatorname{diag}(t,1)$ have the desired limit as $t\downarrow0$.
Thus no uniform condition number of the maps is needed.

\paragraph{Placing the rows.}
At $R=1$ use $np_i$ unit rows per piece, an integer by the
allocation. Choose distinct positions of the parent's type
for every ordinary piece. Exactly $(K-d)n+h$ positions remain
free. Fill them with $h$ unrestricted rows and $n$ copies of
each axis of $L^\perp$.

For $R>1$ put $c_R=R^2$ and assume $n\ge c_R$. In the
splitting step use chunks of size $b=c_R\lfloor n/c_R\rfloor$
with one remainder per parent. These chunks are at most $n$
and at least $n/2$, so the preceding argument has at most
$2d+2^q+1$ pieces. For a parent's mass $y=jb+t$,
$0\le t<b$, the full chunks each take $b/c_R$ rows of
squared length $c_R$; the remainder takes $\lceil t/c_R\rceil$
rows, all at the cap except possibly the last. The number
used is exactly $\lceil y/c_R\rceil$, not a sum of separately
rounded arbitrary pieces. For each ordinary type this is at
most $m_A$. The unrestricted parent uses $k=\lceil h/c_R\rceil$
rows, including $k=0$ when $h=0$. Each of the $K-d$ complement
axes uses $\lceil n/c_R\rceil$ rows. The exact remaining-slot condition is
\[
 \sum_A\lceil y_A/c_R\rceil+k+(K-d)\lceil n/c_R\rceil\le N.
\]
A rank bound, rather than the number of hit types, controls
rounding in this condition. Use the one-pass allocation above,
and let $r$ be the number of coordinates with $0<y_A<b_A$.
At the update of each such coordinate some family containing it
becomes tight; otherwise the coordinate could still increase.
That family stays tight throughout the remaining updates since
all increments are nonnegative. Take the union of the tight
families selected at these partial updates, in chronological
order. Each successive union is tight, by submodularity and
modularity of the allocated mass. The next partially filled
coordinate cannot belong to the previous union: it was zero
when that union became tight and could not then increase.
At the new update the mass of the enlarged union therefore
strictly exceeds the mass of the old union (the new coordinate
has positive mass, and no old mass decreases). Both unions are
tight at this step. Since each tight mass is $n$ times an integer
subspace dimension, the rank increases by at least one, including
for the first positive partial update from the empty union. The final union has mass at
most $nd-h$. Consequently
\[
 r\le d-\lceil h/n\rceil.
\]
This holds also if no partial update occurs (then $h\le nd$).
Saturated coordinates have $y_A/c_R=m_A$ integral, and zero
coordinates have no rounding cost. Thus among ordinary types,
the exceptional parent and complement axes combined, at most
$r+\mathbf 1_{\{h>0\}}+K-d\le K$ masses divided by $c_R$
can be nonintegral. Their unrounded sum is exactly $N/c_R$.
For $j\ge1$ nonintegral summands, the sum of ceilings is at
most the ceiling of the sum plus $j-1$; with no nonintegral
summands it equals the sum. In particular the number of used
positions is at most
\begin{equation}\label{eq:pack187}
                 \lceil N/c_R\rceil+K-1.
\end{equation}
Hence $n\ge c_R$ and $N(1-1/c_R)\ge K-1$ suffice for placement,
independently of the number of hit types and of the size of the
positive shortfall. The earlier chunk construction is unchanged.
This improves the sufficient rounding budget, not the statistical
locality threshold or the dependence on $q$ of the number of
row directions. The number of zero positions is at least
$N-\lceil N/c_R\rceil-K+1$, and thus linear for fixed $R>1$
as $n\to\infty$. All these counts hold before any choice
of exceptional locations. Each piece contributes its exact
outer-product mass, so every realization has frame sum $nI_K$.

\paragraph{Mixture and distance.}
Choose a normal to each possible span of fewer than $K$ row
directions. There are boundedly many such spans even with
repetitions and zero rows. A single rotation keeps the absolute first coordinate of all
these normals and all specified normals above a fixed positive
constant. Here uniformity is important: the directions may depend on
$n$ and on the mask. If there are $D$ possible row directions, the
list has at most $J_0=q+\sum_{j=0}^{K-1}\binom{D}{j}$ normals,
where $D$ is bounded in terms of $K,q$ by the piece count above
(including complement axes). For a uniform unit vector $a$ and any
fixed unit normal $w$, the density of $a^{\mathsf T}w$ is bounded
on $[-1/2,1/2]$ by a constant $C_K$ (also for $K=2$).
Choose $\delta_0=\min\{1/4,1/(4C_KJ_0)\}$. A union bound
shows that with probability at least $1/2$ all the absolute inner
products are at least $\delta_0$. Complete such an $a$ to the first
row of an orthogonal matrix. This argument requires neither a lower
bound on angles between normals nor a condition number bound on the
radial-isotropy maps. Use $u=\pm\Delta$, $v=0$ and loading
$ce_1+c((1+u)^{-1}-1)w/w_1$ for the appropriate rotated
normal $w$. The first coordinate of this loading is exactly $c/(1+u)$,
so the calibration mean is $c$ for either sign. Its distance from
$ce_1$ is at most $c\Delta/((1-\Delta)\delta_0)$, uniformly
in the mask. Since $\Delta=O(L^{-1/2})$ and
$\sqrt L\,\epsilon\to\infty$, both signs belong to the stated
parameter class for sufficiently large sizes.
Only exceptional rows in specified blocks can have a reference
mean that depends on the sign. Thus $h=0$ gives identical laws,
regardless of entry counts.

For the quantitative assertion, first place the ordinary
pieces in their assigned types. At $R=1$ with $q<K$ reserve
$k+n$ of the remaining positions for the $k=h$ exceptional
rows and one complement axis. At $R>1$ reserve $k+Z$ remaining
positions for the exceptions and zeros, where $Z$ is the
number of unused positions computed above. In both cases
$Z_0=n$ or $Z_0=Z$ satisfies $Z_0\ge c_0N$ eventually.
Choose the reserve before placing the other complement rows;
those rows can use any nonreserved positions because every
complement axis is perpendicular to every specified normal.
The sum of specified-block multiplicities is at most $qAN$.
With a fixed threshold greater than $2qA/c_0$, fewer than
$c_0N/2$ positions in the reserve can exceed it. Thus at least
$k+c_0N/2$ low-count positions are available. Partition them
into $k$ pools with sizes differing by at most one. Their sizes
are bounded below by a constant times $N/k$. Assign one
prescribed exceptional row uniformly in each pool; use the
background (the chosen complement axis or zero) elsewhere.
This does not change any type assignment of an ordinary row.

The rotations and the list of possible row directions are
fixed before drawing these independent locations. For each
filler block select an orthogonal normal from the prechosen
finite list for its actual row span. Its reference means are
exactly $v_i^{\mathsf T}ce_1/\sqrt n$, not merely equal between
the two signs at fixed locations. Every calibration mean is
$c$ and every response mean is one. Thus after removing
common independent calibration and response factors, the
conditional likelihood factors by rows, and averaging the
independent locations factors it by pools. No information
about which normal was selected is observed. The ordinary
and exceptional row shifts relative to the background are
bounded in norm by the count assumptions. The opposite
exceptional shifts differ by $O(1/N)$ since each pool position
has bounded specified multiplicity. This verifies the
hypotheses of the pool calculation even if filler normals
depend on several locations. For $h\ge1$, $k=O(h)$. Fixing locations proves
$H_M\lesssim\sqrt h/N$, while
\eqref{eq:mom107}--\eqref{eq:pool107} give total chi-square
divergence $O(k^2/N^3)$. For $0<h<1$ only $R>1$ is possible.
Use a fair orientation of the single row of length $\sqrt h$
against a zero background. The same symmetrized calculation
gives $O(h^2/N^3)$ and fixed location and orientation give
$H_M\lesssim\sqrt h/N$. This proves the theorem.

\subsection{Optimal row erasures and the residual capacity}\label{sec:erasure153}
The capacity shortfall also measures an exact combinatorial distance
from ambiguity. An erasure here removes all specified-block reference
hits of a selected row, not its anchors, and does not remove the row
from the frame. The partition, filler blocks, and parameter class stay
fixed. Let $d_{\mathrm{row}}$ be the least number of such rows whose erasure
makes the conditional advantage zero. Under the zero-event hypotheses
and sufficient size conditions of Theorem~\ref{thm:cap110},
\begin{equation}\label{eq:erasure153}
                    d_{\mathrm{row}}=\lceil h/R^2\rceil .
\end{equation}
Indeed, for fixed normals every family inequality in
\eqref{eq:cap110} can improve by at most $R^2$ per erased row:
only the type of that row changes, to the empty type. Apply this to
normals attaining zero shortfall after the erasures. In the original
mask their maximum deficit is at most $R^2d_{\mathrm{row}}$, so
$h\le R^2d_{\mathrm{row}}$. Conversely the allocation and placement proof
above constructs exactly $\lceil h/R^2\rceil$ exceptional rows
($h$ at $R=1$); all other rows respect every specified incidence.
Erase their specified hits and keep the constructed frame. The
normal-based loading correction gives identical laws, proving equality.
This uses no quantitative anchor or multiplicity bounds. The same
argument for any change of at most $s$ row types gives
$|h(M)-h(M')|\le R^2s$ when the specified labels are fixed.
An individual-entry erasure cost $d_{\mathrm{ent}}$ (specified hits only)
therefore satisfies $d_{\mathrm{row}}\le d_{\mathrm{ent}}\le d_{\max}d_{\mathrm{row}}$,
where $d_{\max}$ is the maximum number of specified entries in a row,
counting multiplicities. In general it is not $d_{\mathrm{row}}$.
Related deletion-resilience questions already occur in bipartite
structural identifiability \cite{fritzilas2013}. Their criterion is a
matching condition on non-neighborhoods of a known factor zero
pattern, and their editing cost counts edges of that graph. Our
criterion instead concerns ambiguity of two target signs under a
balanced frame, noisy anchors and a reference mask; erasure of a
row's reference hits leaves that frame row in the experiment.
The two criteria and costs are not interchangeable. We make no
claim that measuring identifiability by erasure is itself new.

\paragraph{Exact exceptional energy and nested erasures.}
For any admissible frame $V$ and any unit normals $w_j$, let
$E(V,w)$ be the rows with $v_i^{\mathsf T}w_j\ne0$ for at least
one specified hit $j$ of that row. Under the packing conditions
above (or $R=1$), the same capacity has the energy representation
\begin{equation}\label{eq:energy188}
 h=\min_{V,w}\sum_{i\in E(V,w)}\|v_i\|^2.
\end{equation}
For necessity, project the frame identity onto the intersection
of the spans for any nonempty family of types. Inside that family
only exceptional rows can contribute, and outside it the total
contribution is at most $R^2\sum_{A\notin\mathcal F}m_A$.
The remaining trace is bounded by the displayed exceptional energy,
which therefore bounds $h$ from above. For sufficiency, use the
allocation and radial limit above. All ordinary rows obey the
incidences; complement rows do too. The unrestricted parent has
exact total squared length $h$ and is packed into $k=\lceil h/R^2\rceil$
rows, all at the cap except possibly the last. Thus the energy is at
most $h$ even if some limiting normals coalesce. Necessity forces
all these positive-mass rows to be exceptional and equality holds.
The minimum is attained by this construction; no continuity of the
indicator of nonorthogonality is assumed.

For a nonnegative integer budget $s$, let $h_s$ be the smallest
capacity after erasing the specified hits of at most $s$ rows.
The row-type Lipschitz bound and \eqref{eq:energy188} give the
stronger exact identity
\begin{equation}\label{eq:residual188}
                   h_s=(h-R^2s)_+.
\end{equation}
Indeed, erase the packed exceptional rows in decreasing squared
length, keeping the same frame and normals. All erased rows become
compliant and each of the first $k-1$ has energy $R^2$.
The remaining exceptional energy is $(h-R^2s)_+$ and bounds the
new capacity by the projection argument. The reverse bound follows
from the Lipschitz inequality; after $k$ erasures the capacity is zero.
In particular one nested erasure sequence is optimal for every budget,
not just at the first zero. The same frame and normal directions
suffice throughout. At zero, the common rotation and calibration
correction in the proof above supply two opposite admissible parameters
with identical full laws (at sufficiently large size, as in the theorem).
Conversely, any such pair forces zero by the anchor, response and
calibration argument. These statements concern capacity and the exact
zero event, not a linear decrease in $G_M$ or $H_M$; the matched
positive rates in Theorem~\ref{thm:product110} can depend on more
than $h_s$. The energy formula optimizes over the normals; it makes
no assertion for normals fixed in advance.

\section{Three-block rates and reversed rankings}\label{sec:prodProof110}
\subsection{An explicit evaluation at three labels}

For $K\ge3$ there are just six dimension tables to check at
$q=3$. Write $\mathcal Q$ for a partition of the three labels,
and $T_B=\bigcap_{i\in B}E_i$ for each part $B$.
For each of the five partitions the lines coincide within
parts and are independent across parts. The corresponding
normalized shortfall is
\begin{equation}\label{eq:part110}
 d_{\mathcal Q}=\max_{J\subseteq\mathcal Q}
 \left(|J|-c\left(\bigcup_{B\in J}T_B\right)\right).
\end{equation}
Indeed intersection dimensions count common represented parts,
and enlarging the family to all types hitting every required
part minimizes outside capacity. In the sixth case the three
lines are distinct in a plane. Here the normalized shortfall is
\begin{equation}\label{eq:plane110}
 d_{\mathrm{pl}}=\max\left\{0,\ 2-c(D),\
               \max_i (1-c(D\cap E_i))\right\}.
\end{equation}
The intersection is the plane if every type hits at least two
labels. For the line of label $i$, one may add the singleton
hit type $\{i\}$. The outside set then becomes $D\cap E_i$.
All other nonzero intersections are covered. Consequently
$h/n$ is the minimum of these six numbers, for any mask,
including those outside \eqref{eq:reg110}.

Under \eqref{eq:reg110} the independent table costs $a$ and
the planar table costs $b$, since
$D\setminus E_i\subseteq E_j\cap E_k$ for the other two labels.
Every collision of two lines costs at least $\eta$.
Thus $\min(a,b,\eta)\le h/n\le\min(a,b)$ with equality to
$\min(a,b)$ whenever this minimum is at most $\eta$.
Dropping the qualification would be false. For unit rows take
$n$ divisible by 20, $K=4$ and exact miss counts in units of $n$
\[
 \begin{array}{c|rrrrrrrr}
 \text{missed labels}&\varnothing&1&2&3&12&13&23&123\\ \hline
 \text{count}/n&1.20&0.25&0.25&0.50&0.90&0.45&0.45&0
 \end{array}
\]
Here $\eta=0.10$ works and $a=b=0.20$, yet merging labels
1 and 2 gives $h/n=0.10$.

\paragraph{When the plane is essential.} Take unit rows with $3\mid n$ and exactly $2n/3$ rows missing
each pair, with all other rows hit by all three blocks. Three
planar row directions spaced by $120$ degrees, one for each
pair, supply $nI_2$. The remaining rows fill the complement.
No assignment of independent or repeated coordinate normals
can reproduce this ambiguity.

\subsection{Energy bounds for Theorem~\ref{thm:product110}}\label{sec:energy172}
The preceding calculation gives preliminary upper bounds by
Theorem~\ref{thm:cap110}. Assume $a,b>0$. Both are bounded.
Use the notation of Section~\ref{sec:cap110}. The matrices
$B_j$ are contractions and $\operatorname{tr}(I-B_j)\le
2-\eta$, giving the claimed second eigenvalue bound.
Here is a quantitative proof that does not require compactness
as either deficit tends to zero. Since $1\le c(E_i)\le2-\eta$,
we have $0<\eta\le1$. Also $a\le3$ and $b\le2$.
For distinct $i,j$ choose $\sigma\in\{-1,1\}$ minimizing
$\|u_i-\sigma u_j\|$. The normalized energy of $u_i$ outside
$E_i\cap E_j$ is at least $\eta$. Split those rows into hits of
$i$ and the remaining hits of $j$. The frame identity gives
\[
 \eta\le 2e+2\|u_i-\sigma u_j\|^2.
\]
For $e<\eta/4$ this implies that every two-column matrix
$(u_i,u_j)$ has least squared singular value
$1-|u_i^{\mathsf T}u_j|\ge \eta/8$. Put $s=\sqrt{\eta/8}$,
let $P$ project onto the plane of $u_1,u_2$, and put
$t=\|(I-P)u_3\|$. If $t\le s/2$, projecting any pair onto
this plane perturbs its matrix by operator norm at most $t$.
The projected pair therefore has least singular value at least
$s/2$. For each row $x$ outside $D$, choose a pair $i,j$ of
labels hitting it. Inverting on the plane and using
$(v+w)^2\le2v^2+2w^2$ gives
\[
 \|Px\|^2\le \frac{8}{s^2}\left(
 |u_i^{\mathsf T}x|^2+|u_j^{\mathsf T}x|^2+
 |((I-P)u_3)^{\mathsf T}x|^2\right).
\]
Summation and division by $n$ give $b\le(64/\eta)(e+t^2)$:
the normalized energy of the last direction over all rows is
exactly $t^2$, by tightness, while the left side is at least
$2-c(D)=b$. If $t>s/2$, the same inequality follows from
$b\le2$ and $64t^2/\eta>2$.

For $t>0$ set $Q=(u_1,u_2,u_3)$ and let $P_Q$ project onto its
span. The squared volume is
$(1-|u_1^{\mathsf T}u_2|^2)t^2\ge (\eta/8)t^2$.
The product of the two largest squared singular values of $Q$
is at most $9$, since $\|Q\|_{\mathrm{F}}^2=3$. Consequently
$QQ^{\mathsf T}\succeq (\eta t^2/72)P_Q$.
For the common-hit Gram sum $B_*$,
$\operatorname{tr}(P_Q B_*)\ge3-c(U)=a$ by the row norm bound.
Thus $e\ge\operatorname{tr}(Q^{\mathsf T}B_*Q)
\ge(\eta/72)at^2$; the last inequality also holds for $t=0$.
Combining the inequalities gives the explicit, uniform bound
\begin{equation}\label{eq:energy155}
 e\ge \frac{\eta^2}{64(3\eta+72)}ab.
\end{equation}
For $e\ge\eta/4$ it follows directly from $ab\le6$.
This bound is deliberately nonoptimal in its constant.
The determinant sum is at least
$(\eta/2)^{K-1}e$. A single-block randomization suffices for
its use in a test. Choose one of the three labels uniformly,
then uniformly permute its $m_j$ distinct hit rows and use
$T_j=\lfloor m_j/K\rfloor$ disjoint tuples. For all sufficiently
large $n$, $m_j\ge Kn-(2-\eta)n/R^2\ge 2n$, so
$T_j\asymp N$. By Cauchy--Binet,
\[
 E\sum_g\det(V_g)^2=\frac{T_j n^K}{\binom{m_j}{K}}\det B_j.
\]
The prefactor is bounded below by a positive constant times $n$.
Lemma~\ref{lem:weighted107} gives nonnegative advantage for every
parameter and, after the two randomizations, advantage
$\gtrsim e/\sqrt N$. No simultaneous reuse of rows across blocks
is necessary, and the label choice does not depend on the parameter.
Taking infima gives $G_M\gtrsim ab/\sqrt N$.
For clarity the distance lower bound is a separate calculation, not
an inversion of the two-point testing inequality. Let $d_0$ be the
full mean distance of any opposite pair. If $d_0\ge c_0\Delta$ for
a sufficiently small fixed constant $c_0$, then
$d_0\gtrsim\sqrt{ab/N}$ since $a,b$ are bounded. Otherwise let $c_a n$ be the lower anchor count bound per
coordinate. The anchor and response contributions to the squared
mean distance imply
$\|V^+-V^-\|_{\mathrm{F}}\le d_0/(c\sqrt{c_a})$ and
$|v^+-v^-|\le d_0/\sqrt l$. The two sign margins therefore give
$u^+-u^-\ge2\Delta-d_0/\sqrt l\ge\Delta$ if $c_0\le1$.
For one calibration in each specified block write
$y_j^\pm=(1+u^\pm)F_{j1}^\pm$. Then
\[
 (1+u^+)(F_{j1}^+-F_{j1}^-)
   =y_j^+-y_j^--(u^+-u^-)F_{j1}^- .
\]
Eventually $F_{j1}^-\ge c/2$ and $1+u^+\le2$.
If also $c_0\le c/4$, the absolute right side is at least
$c\Delta/2-d_0\ge c\Delta/4$. Thus
$\|F_j^+-F_j^-\|\ge c\Delta/8$ for every specified block.
Only one calibration per block is used, with no assertion that
calibrations across columns are noiseless or identical in value.
Writing $V_j^+$ for the hit rows and retaining one reference per
row gives
\[
 \sqrt{n\lambda_{\min}(B_j^+)}\,c\Delta/8
 \le \|V_j^+(F_j^+-F_j^-)\|
 \le \sqrt n\,d_0+C d_0 .
\]
Thus $e^+\le C' d_0^2/\Delta^2$. The energy bound
$e^+\gtrsim ab$ applies to this frame alone, yielding
$d_0\gtrsim\Delta\sqrt{ab}$. Infimize over all opposite pairs
and divide by two to obtain $H_M\gtrsim\sqrt{ab/N}$.
This reasoning does not require the two frames to coincide or the
positive capacity deficits to be bounded away from zero.

\subsection{A bounded rule for nearly dependent directions}\label{sec:lower111}

We prove the sharper lower bound in Theorem~\ref{thm:product110}.
We need a bounded statistic whose expectation has exactly the
sign of a polynomial contrast. Uniformity in the row count matters.

\paragraph{Observed and population quantities.}
Scale each coordinate's anchor average by $\sqrt n/c$ and pad
with independent Gaussian noise to a common known variance
$\sigma^2=O(1)$. Write $X_i$ for the resulting vector of mean
$v_i$. Retain one raw reference $Z_{ij}$ from each specified
block $j$ hitting row $i$, of mean $v_i^{\mathsf T}F_j/\sqrt n$.
Use one calibration per specified block and the response average,
of means $y_j=(1+u)F_{j1}$ and $r_0=1+v$. These variables,
including the coordinates of $X_i$, are mutually independent.
For a fixed finite list of row sets use
\[
 B_{S,kl}=\frac1n\sum_{i\in S}v_{ik}v_{il},\qquad
 M_{S,j,k}=\frac1{\sqrt n}\sum_{i\in S}v_{ik} E Z_{ij}
                   =(B_S F_j)_k ,
\]
where $M$ here denotes mixed moments, used only when $j$ hits
all of $S$. The mask is fixed throughout. Their empirical versions are
\[
 \widehat B_{S,kl}=\frac1n\sum_{i\in S}
 (X_{ik}X_{il}-\sigma^2\mathbf1_{\{k=l\}}),\qquad
 \widehat M_{S,j,k}=\frac1{\sqrt n}\sum_{i\in S}X_{ik}Z_{ij}.
\]
Gram errors have second moments $O(1/n)$, whereas the mixed
statistics have bounded second moments by independence across rows.

\begin{lemma}[common normalization]\phantomsection\label{lem:adj111}
Let $d=(d_\lambda)$ be a fixed polynomial vector in the $B$
entries. Let $p=(p_\lambda)$ be a fixed polynomial vector in
$B,M,y,r_0$ with the same index set. There is a statistic $T$
in $[-1,1]$ such that
\begin{equation}\label{eq:response111}
 E T=\gamma_\theta\,\sum_\lambda d_\lambda p_\lambda,
 \qquad
 \gamma_\theta\asymp(\|d\|+n^{-1/2})^{-1}.
\end{equation}
The factor is positive and common to all terms. The statistic
uses only the observations, known variances and fixed bounds.
\end{lemma}
\begin{proof}
We avoid high-order differentiation on a growing-dimensional
observation vector by splitting it into a fixed number of independent
copies.
The number depends only on the two polynomials. The copies have the
same means and variances inflated by this fixed number, using the
Gaussian construction of Lemma~\ref{lem:weighted107}. In the proof
below all variance and moment bounds refer to these inflated variances.
Let $D$ and $P$ be the maximum total degrees of the two polynomial
vectors, each increased to one if necessary. Use one pilot and $D+P$
fresh copies. The pilot and all $D$ first copies will use only anchors.
In particular, one may split each padded anchor into $1+D+P$
copies and each retained reference and scalar into $P$ copies.
The variance of each is its original variance times its own
copy count. Splitting each original coordinate with independent
auxiliary normals makes the resulting collections independent,
even when two slots use the same row or overlapping sets.

\paragraph{One-slot correction.}
For a copy with raw coordinates $x_i$, known variances $s_i^2$ and
means $\mu_i$, put $\mathcal L_i=x_i-s_i^2\partial_i$. For a
population moment $q$ of degree at most two in the means, let
$q^\circ$ denote substitution of these operators into its defining
polynomial. For a smooth compactly supported weight $w$,
\[
 E(q^\circ w)=q(\mu)Ew.
\]
This follows by one or two Gaussian integrations by parts, including
repeated indices \cite{stein1981,mamis2025}. No inverse moment or
ratio estimator is used. A diagonal Gram coordinate includes the
variance subtraction. In particular,
\begin{align*}
 (B_{S,kl}^\circ-\widehat B_{S,kl})w
 &=-\frac{\sigma^2}{n}\sum_{i\in S}
       (X_{ik}\partial_{il}w+X_{il}\partial_{ik}w)
   +\frac{\sigma^4}{n}\sum_{i\in S}\partial_{ik}\partial_{il}w .
\end{align*}
For a mixed entry the corresponding first-derivative coefficient
vectors have entries $-s_Z^2 X_{ik}/\sqrt n$ and
$-\sigma^2 Z_{ij}/\sqrt n$; the mixed second-derivative coefficients
are $\sigma^2s_Z^2/\sqrt n$. The multiplication term is
$\widehat M_{S,j,k}$. For a scalar the correction is simply
$-s_i^2\partial_i w$. All coordinates refer to the current copy.

\paragraph{Uniform bounds using only two derivatives.}
Put $\delta=n^{-1/2}$ and take a smooth cutoff $\chi$ with values in
$[0,1]$, equal to one on $[0,1]$ and zero on $[2,\infty)$.
On $\|x\|^2\le 2An$, the Euclidean gradient and Frobenius Hessian
of every empirical Gram entry are $O(\delta)$: the first has norm
at most $2\|x\|/n$, and the second has at most $O(n)$ nonzero entries
of size $O(1/n)$. For mixed entries these bounds are $O(1)$
by replacing $1/n$ by $1/\sqrt n$. The first- and second-order
coefficient arrays of the displayed correction have the same
orders. Hence, for any weight with bounded gradient and Hessian
in those norms, Cauchy--Schwarz gives a Gram correction of
$O(\delta)$ and a mixed correction of $O(1)$, independently of the
number of observations. This also covers overlapping row sets:
the list of moment coordinates is fixed, and each contraction is
bounded separately. For clarity, the dimension-independent Hessian estimate for the
local cutoff follows from the chain rule. Write $g=\widehat B-H$,
$h=A\delta$, and $f=\|g\|^2/h^2$. On the support of the cutoff
or its derivatives, $\|g\|\le\sqrt2 h$. With the fixed number
of Gram coordinates, $\|Dg\|_{\mathrm F}=O(\delta)$ and
$\sum_j\|D^2g_j\|_{\mathrm F}^2=O(\delta^2)$. Hence
\[
 \|Df\|\le 2h^{-2}\|Dg\|_{\mathrm F}\|g\|=O(1).
\]
\[
 \|D^2f\|_{\mathrm F}\le 2h^{-2}
 (\|Dg\|_{\mathrm F}^2+\|g\|(\textstyle\sum_j
 \|D^2g_j\|_{\mathrm F}^2)^{1/2})=O(1).
\]
The Hessian of $\chi(f)$ is $\chi''(f)Df\,Df^{\mathsf T}$
plus $\chi'(f)D^2f$ (viewing the gradient as a column).
The Frobenius norm of the first outer product is $\|Df\|^2$.
The same argument applies to the global moment cutoff with
$h=\sqrt A$ and derivative bounds $O(1)$. For the raw-energy
cutoff the gradient is $2x/(An)$ and the Hessian is $2I/(An)$;
its Frobenius norm is $O(n^{-1/2})$ since the raw dimension is
$O(n)$. The product rule therefore preserves bounded gradient
and Frobenius Hessian for both weights. These estimates are
needed only where the corresponding factors or derivatives
are nonzero; elsewhere the product and its derivatives vanish. The variance bounds and the number of moment
coordinates are fixed throughout.

\paragraph{Local slots for the small polynomial.}
From the independent pilot form a vector $H$ of empirical Gram
entries, clipped coordinatewise to $[-1,1]$. The population entries
are in this box because $0\preceq B_S\preceq I_K$.
Projection is nonexpansive in Euclidean norm. By the Gram second
moment bound, $E\|H-B\|^2=O(\delta^2)$. For each of the $D$ fresh
anchor copies use the same weight function
\[
 w_d=\chi(\|x\|^2/(An))
      \chi(\|\widehat B-H\|^2/(A^2\delta^2)).
\]
The second cutoff has bounded gradient and Hessian on the joint
support: $\|\widehat B-H\|=O(A\delta)$ there and its first two
derivatives have norm $O(\delta)$ as above. All bounds hold also
at the boundary, where a smooth cutoff and its derivatives vanish.
Thus every corrected Gram coordinate satisfies
\[
 B_i^\circ w_d=H_i w_d+O(\delta)
\]
uniformly over the fresh data and every pilot, because the pilot is
bounded. Take $A$ sufficiently large and fixed. With pilot
probability at least $1/2$, $\|H-B\|\le A\delta/4$. On this event,
by the Gram second moment and $E\|x\|^2=O(n)$, each fresh copy has
conditional probability at least $1/2$ that both cutoffs equal one.
So the conditional expected weight $\alpha(H)$ is bounded below
on the good pilot event and nonnegative everywhere.

\paragraph{Global slots for the other polynomial.}
On each of the $P$ full fresh copies use
\[
 w_p=\chi(\|x\|^2/(An))
      \chi((\|\widehat M\|^2+\|\widehat y\|^2+\widehat r_0^2)/A).
\]
The multiplication terms are uniformly bounded on the joint
support, and the gradient and Hessian of the cutoffs are bounded
by the same norm estimates. Each $q^\circ w_p$ for any of the
permitted moments is therefore uniformly bounded. The expectation
$\beta=Ew_p$ is bounded below by a positive constant for sufficiently
large fixed $A$, by their second moment bounds. In particular this
holds without imposing a lower bound on a minor or a singular value.

\paragraph{Assembly with an independent denominator.}
For a monomial of $d_\lambda$, put its factors in distinct local
slots, using $B_i^\circ w_d$ for each factor and $w_d$ in every
unused slot. Use the same slots for all monomials, with a fixed
ordering of factors. Sum with the original polynomial coefficients
to obtain $\widetilde d_\lambda$. Similarly form $\widetilde p_\lambda$
from the global slots, with corrected moments and unused weights.
Conditional on the pilot, the copies are independent; every monomial,
including constants and repeated powers, uses each slot exactly once.
Consequently
\[
 E(\widetilde d\mid H)=\alpha(H)^D d(B),\qquad
 E(\widetilde p\mid H)=\beta^P p(B,M,y,r_0).
\]
Moreover $\widetilde d=(\prod_{j=1}^D w_{d,j})d(H)+O(\delta)$
in Euclidean norm. Indeed replace each corrected local factor by
$H_i w_d$ in its product, telescoping the error: all factors are
uniformly bounded and the number of factors and terms is fixed.
Thus known constants $C_d,C_p\ge1$ give
$\|\widetilde d\|\le\|d(H)\|+C_d\delta$ and
$\|\widetilde p\|\le C_p$ on every data realization. Set
\[
 T=\frac{\langle\widetilde d,\widetilde p\rangle}
          {C_p(\|d(H)\|+C_d\delta)} .
\]
This lies in $[-1,1]$ deterministically. Conditional independence
of the two fresh collections gives \eqref{eq:response111} with
\[
 \gamma_\theta=E\left[\frac{\alpha(H)^D\beta^P}
                   {C_p(\|d(H)\|+C_d\delta)}\right].
\]
The factor is common to every term. This identity is conditional
on the pilot before taking its expectation; replacing the pilot
denominator by its expectation would not in general preserve the
identity. Here is a quantitative bound that also allows dependence
between the pilot denominator and the expected weights. Write $r=\|d(B)\|$, $J=r+C_d\delta$,
$Z=\|d(H)\|+C_d\delta$, $W=\alpha(H)^D\beta^P$ and $q_*=EW$.
Let $L_d$ be a Lipschitz constant of $d$ on the Gram box and
choose a known $v_H$ with $E\|H-B\|^2\le v_H^2\delta^2$.
Then $|Z-J|\le L_d\|H-B\|$, $Z\ge C_d\delta$, and
\[
 E[W|Z-J|]\le L_d v_H\delta\sqrt{q_*}=:m_*.
\]
The last step uses $W^2\le W$. Weighted Cauchy--Schwarz
$(EW)^2\le E(WZ)E(W/Z)$ gives the lower bound; the pointwise
inequality $J/Z\le 1+|Z-J|/(C_d\delta)$ gives the upper bound:
\begin{equation}\label{eq:normal184}
 \frac{q_*^2}{C_p(q_*J+m_*)}\le\gamma_\theta
 \le\frac{q_*+m_*/(C_d\delta)}{C_p J}.
\end{equation}
In particular there is no exceptional branch at $r=0$ or
$r\ll\delta$, and no division by a population minor.

One can bound $q_*$ without conditioning a probability estimate
on the good pilot event. By iterated expectation and independence
conditional on the pilot, $q_*$ equals the expected product of
all $D+P$ fresh weights. Suppose $E\|x\|^2/n\le E_d,E_p$ in
local and global slots, respectively, $E\|\widehat B-B\|^2\le
V_d\delta^2$ in a local slot, and the expected squared norm of the
global mixed and scalar vector is at most $M_p$.
All are known bounds from the count conditions and the fixed
copy counts. The independent fresh Gram estimate is unbiased;
therefore $E\|\widehat B-H\|^2\le(V_d+v_H^2)\delta^2$,
with the cross term exactly zero. If every cutoff argument is
at most one, the product of weights equals one. A union bound
and Markov's inequality thus give, for the common cutoff $A$,
\[
 q_*\ge1-\frac{D E_d+P(E_p+M_p)}A
          -\frac{D(V_d+v_H^2)}{A^2}.
\]
No unconditional independence of the local weights is assumed.
For example take
\[
 A\ge\max\{1,\ 4[D E_d+P(E_p+M_p)],\ 2\sqrt{D(V_d+v_H^2)}\}
\]
to ensure $q_*\ge1/2$.
These choices do not affect the preceding deterministic derivative
and telescoping estimates, which hold for fixed $A$.
Substitution into \eqref{eq:normal184} proves the two-sided order
uniformly, with constants depending only on the fixed degrees,
rank, variance and moment bounds and polynomial coefficients.
It controls the multiplier of this particular statistic, not
an upper bound on the minimax advantage.

The unused weights are essential for inhomogeneous polynomials.
For instance, with $X\sim N(1,1)$, weight $w=e^{-X^2/2}$
and corrected scalar $2Xw$, the expected weight is
$\beta=2^{-1/2}e^{-1/4}$. For the polynomial $\mu^2-1/2$ at
$\mu=1$, two independent slots give a positive expectation
$\beta^2/2$ if the constant term carries both weights, but
$\beta^2-1/2<0$ if the constant is left unweighted.
This is a sign reversal even without a random denominator.
This proof uses no derivative
of order greater than two, no independence assumption between
estimated moments within a slot, and no data-dependent factor inside
an expectation requiring an unweighted polynomial identity.
\end{proof}
\paragraph{A polynomial whose sign survives unknown loadings.}
Put $C_*=B_{U^c}$ and $B_j=B_{E_j^c}$, and write $e_k$ for
a coordinate vector. For each $\ell=(\ell_1,\ell_2,\ell_3)\in[K]^3$
let $Q=Q_\ell$ have columns $q_j=\operatorname{adj}(B_j)e_{\ell_j}$.
For each three-element row subset $I$ in increasing order put
$d_{\ell I}=\det Q_I$. We now build the other polynomial vector.

Replace row $\ell_j$ of $B_j$ by $e_k^{\mathsf T}C_*$ to form
$A_{jk}$. Its determinant is $e_k^{\mathsf T}C_*q_j$.
The column $A_{jk}F_j$ is available in population coordinates
as mixed moments $M$ with the corresponding row replacement.
Define a $K$ by three matrix $P$ by
\begin{equation}\label{eq:calib111}
 P_{kj}=\left(\prod_{i\ne j}y_i\right)
 \det\begin{pmatrix}A_{jk}&A_{jk}F_j\\
                  r_0 e_1^{\mathsf T}&y_j\end{pmatrix}
 = (u-v)(1+u)^2\left(\prod_{i=1}^3 F_{i1}\right)
                         e_k^{\mathsf T}C_*q_j .
\end{equation}
The equality follows by column subtraction even for singular
$A_{jk}$. Multiplying by the other calibrations makes the scalar
$s_\theta=(u-v)(1+u)^2\prod_i F_{i1}$ identical across all
three columns. Define
$p_{\ell I}=\left.\partial_s\det(Q_I+sP_I)\right|_{s=0}$.
These are polynomials in the permitted coordinates.

Write $J=Q^{\mathsf T}Q$. Differentiating Cauchy--Binet for
$Q+zP$ and using the determinant derivative in adjugate form
(which is polynomial even at singular matrices) gives the
all-rank identity
\[
 \sum_I d_{\ell I}p_{\ell I}
 =s_\theta\operatorname{tr}\big(\operatorname{adj}(J)
                     Q^{\mathsf T}C_*Q\big).
\]
For a full rank $Q$ this is
$s_\theta\det(J)\operatorname{tr}(\Pi_Q C_*)$, where $\Pi_Q$
projects onto its columns. For a smaller rank, every $d_{\ell I}$
vanishes; the right side also vanishes since
$Q\operatorname{adj}(J)=0$ when $J$ is singular. No inverse or
projector at a rank-deficient matrix is required in the statistic. If $a>0$, then for any
rank-three orthogonal projector $\Pi$,
$\operatorname{tr}(\Pi C_*)=3-\operatorname{tr}(\Pi(I-C_*))
\ge3-\operatorname{tr}(I-C_*)\ge a$, using $0\preceq C_*\preceq I$.
In the shrinking neighborhood, eventually $|u|\le1/2$ and
$F_{j1}\ge c/2$ for all three blocks. Consequently
\[
 \operatorname{sgn}(s_\theta)=\operatorname{sgn}(u-v),\qquad
 |s_\theta|\ge c^3\Delta/32\asymp N^{-1/2}.
\]
The same signed factor multiplies the entire polynomial sum,
including all choices of minors, not just its nonzero terms.
Choosing plus with probability $(1+T)/2$ therefore
gives nonnegative advantage everywhere and at least
\begin{equation}\label{eq:volume111}
     \frac{c_1 a}{\sqrt N}\,
     \frac{\|d\|^2}{\|d\|+n^{-1/2}},
 \qquad \|d\|^2=\sum_\ell\det(Q_\ell^{\mathsf T}Q_\ell).
\end{equation}
This bound holds at the actual parameter before taking an infimum.

\paragraph{Combining two tests.}
Use this decision and the earlier tuple test with equal probability.
Assume $a,b>0$. If $e\ge c_2 b$ for a sufficiently small fixed
$c_2$, the tuple test gives advantage $\gtrsim b/\sqrt N$.
Otherwise the angle estimate above gives $t^2\gtrsim b$, and
the pair of first directions has area bounded below.
For an independent verification of the volume bound, write
$A_j'=\operatorname{adj}(B_j)$ and $S_j=(A_j')^2$. For symmetric
positive semidefinite matrices define the mixed volume
$\mathcal D(S_1,S_2,S_3)$ as the sum of squared volumes of triples
of columns of factors $W_j$ with $W_jW_j^{\mathsf T}=S_j$
(one column from each factor).
For any vectors $x_1,x_2,x_3$ the squared volume is the determinant
of their Gram matrix. Expansion of this determinant shows that
$\mathcal D$ is linear in each $S_j$, with the explicit contraction
\begin{align*}
 \mathcal D(S_1,S_2,S_3)
 &=\operatorname{tr}(S_1)\operatorname{tr}(S_2)\operatorname{tr}(S_3)\\
 &\quad-\sum_{i<j}\operatorname{tr}(S_iS_j)\operatorname{tr}(S_k)
      +2\operatorname{tr}(S_1S_2S_3),
\end{align*}
where $k$ is the remaining index in each summand. In particular
this definition is independent of the chosen square roots and
$\|d\|^2=\mathcal D(S_1,S_2,S_3)$. It is nonnegative on positive
semidefinite triples and is monotone in each argument in the
Loewner order: the increment is the same nonnegative mixed
volume with the positive semidefinite difference in that slot.
This proof uses the sum of squares, not subtraction of nearly
equal trace terms, to establish positivity.

The spectral identity for the adjugate holds even at zero bottom
eigenvalue (by diagonalization and polynomial continuity).
The other eigenvalues of $B_j$ are at least $\eta/2$, so
\[ S_j\succeq (\eta/2)^{2(K-1)}u_ju_j^{\mathsf T}. \]
Replacing the three arguments successively by these rank-one
lower bounds gives
\begin{align*}
 \|d\|^2 &\ge (\eta/2)^{6(K-1)}
       \det\big((u_i^{\mathsf T}u_j)_{i,j\le3}\big)\\
 &=(\eta/2)^{6(K-1)}(1-|u_1^{\mathsf T}u_2|^2)t^2
 \ge (\eta/2)^{6(K-1)}(\eta/8)t^2.
\end{align*}
There is no division by $t$ or by any eigenvalue. In the small
$e$ branch this gives $\|d\|\gtrsim\sqrt b$ uniformly, even for
$b<1/n$. The trace contraction is a mathematical cross-check;
the statistic still uses the polynomial minors, not a numerically
canceling trace difference or an estimated spectral projector.
Thus \eqref{eq:volume111} gives advantage at least
a constant times $ab/(\sqrt N\sqrt{b+1/n})$.
Both rules are nonnegative in the other case. This proves the
claimed uniform lower bound without having to infer which
case holds from the data.

\subsection{An asymmetric construction and a reflection mixture}\label{sec:upper111}
Here we complete the upper bounds of Theorem~\ref{thm:product110}.
The case $ab=0$ follows from the capacity criterion.
If $\max(a,b)$ is bounded below by a fixed positive constant,
the two upper bounds of Theorem~\ref{thm:cap110} already
give the claimed orders. It suffices to consider positive
$a,b$ below a sufficiently small fixed threshold.

\paragraph{Balancing unequal counts.}
Use units of squared mass $n$ and put length $R$ on every
row of $U$. For $i=1,2,3$ let $\alpha_i$ be the mass of rows
missing only $i$, and $\beta_i$ the mass of rows hitting only
$i$ among the specified blocks. Assign rows missed by all three
to the first $\beta$ group as well. We have
\[
 \sum_i\alpha_i=1-a+b,\qquad \sum_i\beta_i=2-b,\qquad
 \eta-b\le\beta_i\le1-\eta,\qquad
 \alpha_i\le\beta_i+b-\eta .
\]
Indeed each $\beta_i$ is bounded by the joint misses of the
other two blocks. Also $c(E_i)\ge\alpha_i+2-b-\beta_i$.
These bounds imply that at any limit $a,b\to0$ at least two
$\alpha_i$ are positive.

Work in a plane with an orthogonal unit vector $z$. We claim
that there are bounded planar points $r_1,r_2,r_3$ forming a
triangle with area bounded below such that the following unit
directions, used with their respective masses, contribute
$I_2$ on the plane, $1-a$ on $z$ and zero cross terms:
\[
 f_i^{\pm}=\frac{z\pm\sqrt b\,r_i}{\sqrt{1+b\|r_i\|^2}}
 \quad(\alpha_i),\qquad
 g_i=\frac{r_j-r_k}{\|r_j-r_k\|}
 \quad(\beta_i),\quad \{i,j,k\}=\{1,2,3\}.
\]
Either common choice of tilt sign works. With
$\operatorname{tf}(A)=A-\operatorname{tr}(A)I_2/2$ the five
scalar equations for the points are
\begin{align}
 \sum_i\frac{\alpha_i r_i}{1+b\|r_i\|^2}&=0,\qquad
 \sum_i\frac{\alpha_i\|r_i\|^2}{1+b\|r_i\|^2}=1,\label{eq:center111}\\
 \operatorname{tf}\left(\sum_i\beta_i g_i g_i^{\mathsf T}
     +b\sum_i\frac{\alpha_i r_i r_i^{\mathsf T}}{1+b\|r_i\|^2}
             \right)&=0 .\label{eq:shape111}
\end{align}
The scalar equation fixes the plane mass contributed by the
first group at $b$, so both traces are correct.

At any limiting weights with $a=b=0$, there is a direct
construction of the edge lines. Put $q_i=\sqrt{1-\beta_i}$,
so $\|q\|=1$ in $\mathbb R^3$. Take a $2$ by $3$ matrix $W$
whose rows are an orthonormal basis of $q^\perp$, and set
$g_i=W e_i/\sqrt{\beta_i}$. Indeed $W^{\mathsf T}W=I-qq^{\mathsf T}$,
so the $g_i$ are unit and $\sum_i\beta_i g_i g_i^{\mathsf T}=I_2$.
The directed edges $\ell_i g_i$, where
$\ell_i=\sqrt{\beta_i(1-\beta_i)}$, close since $Wq=0$.
Label their opposite vertices $r_i$. They form a nondegenerate
triangle: for distinct $i,j,k$,
\[
 \det(g_i,g_j)^2=\frac{1-\beta_k}{\beta_i\beta_j},\qquad
 \det(\ell_i g_i,\ell_j g_j)^2=\prod_t(1-\beta_t).
\]
In particular the squared area is at least $\eta^3/4$ before
centering and scaling, and all squared edge lengths are between
$\eta^2$ and $1/4$. Translate to the $\alpha$-weighted center and
scale to unit weighted second moment. Before rescaling that
moment equals $M=\sum_{i<j}\alpha_i\alpha_j\ell_k^2$.
At the limit $\alpha_i\le1-2\eta$, $\sum_i\alpha_i=1$, so
$\sum_{i<j}\alpha_i\alpha_j\ge\eta$. Consequently
$\eta^3\le M\le1/12$. The rescaling and the edge lengths are
uniformly controlled, including when an individual weight is zero.

To verify local solvability, vary the vertices by
$r_i\mapsto d+(1+s)(I_2+H)r_i$ with $H$ symmetric trace free.
At the limiting solution the derivative of \eqref{eq:shape111}
in $d,s$ vanishes. Its derivative in $H$, paired with $H$
in the Frobenius inner product, is
\[
 2\sum_i\beta_i\left(\|H g_i\|^2-(g_i^{\mathsf T}H g_i)^2\right).
\]
There is an explicit conditioning bound. In coordinates
$H_{11}=-H_{22}=x$, $H_{12}=H_{21}=y$, let $\theta_i$ be
the angle of $g_i$. The derivative matrix is
$J=\sum_i\beta_i z_i z_i^{\mathsf T}$ with
$z_i=(-\sin 2\theta_i,\cos 2\theta_i)^{\mathsf T}$, by
differentiating the normalized lines. Cauchy--Binet gives
\[
 \det J=\sum_{i<j}\beta_i\beta_j\sin^2(2\theta_i-2\theta_j)
       =4\prod_t(1-\beta_t)\sum_{i<j}(\beta_i\beta_j)^{-1}
       =\frac{8\prod_i(1-\beta_i)}{\prod_i\beta_i}.
\]
The middle equality also follows directly from the projection:
$(g_i^{\mathsf T}g_j)^2=(1-\beta_i)(1-\beta_j)/(\beta_i\beta_j)$
and the determinant identity above, using $\sin^2(2x)=4\sin^2x\cos^2x$.
Hence $\lambda_{\min}(J)\ge4\eta^3$
since $\operatorname{tr}J=2$. At the boundary
$\beta=(1,3/5,2/5)$ the determinant vanishes. This locates
a loss of invertibility in this construction, without deciding
the minimax rate there.
The derivatives of the center and scale equations in $d,s$
form a diagonal block with entries $1,1,2$: the limiting weights
sum to one, the weighted center is zero and the weighted squared
radius is one. The upper-right block may be nonzero, but the
shape equations have zero derivatives in $d,s$, so the full
five-dimensional Jacobian is block triangular.

\paragraph{Uniform construction at the actual weights.}
The preceding limiting calculation can be turned into a uniform
local solve without choosing a convergent subsequence of masks.
For sufficiently small $a+b$ define reference weights
\[
 \widehat\alpha_i=\frac{\alpha_i}{1-a+b},\qquad
 \widehat\beta_i=\frac{2\beta_i}{2-b}.
\]
They sum to one and two, respectively. With $\eta_0=\eta/2$,
the displayed weight inequalities give
$\eta_0\le\widehat\beta_i\le1-\eta_0$ and
$0\le\widehat\alpha_i\le1-2\eta_0$ after decreasing the
threshold for $a+b$ in terms of $\eta$ alone. They differ
from the actual weights by $O(a+b)$. Apply the preceding
triangle construction to the reference weights, obtaining
vertices $r_i^0$. It requires only these bounds and the two
weight sums, not the existence of a mask with the reference
weights. The vertices have bounded norm, edge lengths bounded
above and away from zero, and area bounded away from zero,
all uniformly in $\eta$. In particular no division by a single
$\widehat\alpha_i$ is used.

Let $X=(d_1,d_2,s,H_{11},H_{12})$ and evaluate the five
residuals in \eqref{eq:center111}--\eqref{eq:shape111} at
$r_i=d+(1+s)(I_2+H)r_i^0$, subtracting one in the scalar
radius residual and taking entries $(11,12)$ of the trace-free
residual. Denote this vector by $F(X)$, and use $F_0$ for the
reference weights and $b=0$. Then $F_0(0)=0$ and
$D_0=DF_0(0)$ has uniformly bounded inverse. Indeed its diagonal
blocks are $\operatorname{diag}(1,1,2)$ and the matrix $J$
above with $\eta$ replaced by $\eta_0$; its other block is
uniformly bounded by the vertex norms. On a fixed small ball
$\|X\|\le r_0$, all edge denominators are bounded away from
zero. The rational and normalized-line expressions have
uniformly bounded derivatives up to order two there. Hence
for a constant $C_\eta$ independent of the weights,
\[
 \|D_0^{-1}F(0)\|\le C_\eta(a+b),\qquad
 \|I-D_0^{-1}DF(X)\|\le C_\eta(a+b+\|X\|).
\]
Choose the threshold so that on the ball of radius
$2C_\eta(a+b)$ the second bound is at most $1/2$ and the
ball is contained in $\|X\|\le r_0$. The map
$X\mapsto X-D_0^{-1}F(X)$ maps this ball into itself and is
a contraction. Its fixed point solves the five equations exactly,
with $\max_i\|r_i-r_i^0\|=O_\eta(a+b)$. The triangle remains
nondegenerate. The proof covers an individual zero $\alpha_i$
and arbitrary relative sizes of the positive deficits; neither
$1/a$ nor $1/b$ enters the inverse bound. At $a=b=0$ use
$X=0$ directly. This supplies the uniform existence needed for
the upper bound, not an assertion about a globally unique triangle.

\paragraph{The only informative rows.}
Choose planar unit $p_i$ perpendicular to $g_i$, and put
$h_i=p_i^{\mathsf T}r_j=p_i^{\mathsf T}r_k$ for the other two
indices. With a common tilt sign $\tau\in\{-1,1\}$ the normal
\[
                       w_i^\tau=p_i-\tau\sqrt b\,h_i z
\]
annihilates all hit rows of block $i$ in $U$. The common rows
must supply $n$ copies of each of the $K-3$ remaining axes
and mass $na$ on $z$. Put $k=\lceil na\rceil$ and
$\rho^2=na/k$. Use $k$ rows of length $\rho$ on $z$.
For unit cap this fills the common rows exactly, since
$na=3n-|U|$ is an integer. For fixed $R>1$ the exact number
of zero rows after the fixed axes and exceptions have been
allocated is
\[
 Z=3n-|U|-\lceil na\rceil
   =(3-a)n(1-R^{-2})-(\lceil na\rceil-na).
\]
It is a nonnegative integer for all sufficiently large $n$,
uniformly for small $a$, since the last parenthesis lies in
$[0,1)$. Every row in $U$ has norm $R$, fixed-axis rows have
norm one, exceptional rows have norm $\rho\le1$, and zeros
have norm zero. The five solved equations give a Gram sum of
$n\operatorname{diag}(1,1,1-a)$ in the first three coordinates
for either tilt: the cross term is zero, the planar trace is
$(2-b)+b=2$, and the axial mass is $(1-a+b)-b=1-a$.
The $k$ exceptions add exactly $k\rho^2=na$ on $z$ and the
fixed axes add $n$ on every complementary direction. Thus
$V^{\mathsf T}V=nI_K$ holds for every draw, not just in expectation.

The background for the $k$ exceptional rows is one remaining
axis at $R=1$ and zero at $R>1$. Before placing any common-row
axes, set the reserve size to $k+Z_0$, where $Z_0=n$ at $R=1$
and $Z_0=Z$ at $R>1$. There are enough common rows by the
exact count above. For all sufficiently large $n$ there is a
constant $c_0>0$ depending only on $K,R$ with $Z_0\ge c_0N$.
For instance for $a\le1$ one can take $c_0=1/K$ at $R=1$
and $c_0=(1-R^{-2})/K$ at $R>1$.
The sum of specified multiplicities on all common rows is at
most $3AN$. With an integer threshold $T>6A/c_0$, fewer than
$c_0N/2$ common rows can exceed $T$. Choose the reserve among
common rows by increasing specified multiplicity. At least
$k+c_0N/2$ of its positions have count at most $T$. Partition
all these low-count positions into $k$ pools as equally as
possible, so each size is at least $c_0N/(2k)$ (using the
integer floor and the extra $k$ positions). In each pool choose
one exceptional position uniformly and independently. The
remaining reserve positions, including any high-count ones,
carry the background. All nonreserved positions carry the
other fixed axes. The reserve has exactly $Z_0$ background
positions in every realization. At $R>1$ randomize
the orientation of each exception by an independent fair sign.
Choose one rotation for both tilts, all $p_i,w_i^\tau$ and
all required filler normals as in Section~\ref{sec:capProof110}.
There are at most $K+7$ possible row lines (the $K-3$ fixed
axes, the exceptional line $z$, three $g_i$ and the six
$f_i^\tau$).
For each subset of fewer than $K$ lines choose a unit normal to
its span; add the nine specified planar or tilted normals, normalized.
There are at most $J_0=2^{K+7}+9$ vectors in this list, regardless of
locations and signs. If $\omega$ is uniform on the unit sphere,
$\Pr(|\omega^{\mathsf T}w|<t)\le 2c_Kt$ for a fixed unit $w$,
where $c_K$ is the maximum density of its first coordinate
($K\ge4$). With $t=(4c_KJ_0)^{-1}$ the union bound is at most $1/2$.
Choose the rotation with first row such an $\omega$.
It keeps every normalized normal's absolute first coordinate at least $t$;
for $w_i^\tau$ the unnormalized bound follows from $\|w_i^\tau\|\ge1$.
Use the same corrected loadings there with $u=\sigma\Delta$,
$v=0$, where $\sigma\in\{-1,1\}$ is the target sign.
All calibrated means agree. A filler reference has its own
baseline mean for both tilts and either sign. More explicitly,
for each block use the loading
\[
 F_j=c e_1+c\big((1+\sigma\Delta)^{-1}-1\big)w/w_1
\]
with its selected normal $w$, shared within that block. The
first coordinate is $c/(1+\sigma\Delta)$, the perturbation
is $O_{K,\eta}(\Delta)=o(\epsilon)$, and $v=0$ and
$u=\sigma\Delta$ satisfy the parameter restrictions. A fixed
selection of normals from the finite list for each possible
span is made before observing data. Since every filler block
hits fewer than $K$ distinct rows, such a normal exists even
when all those rows are zero. Changing a filler normal when
another pool changes its exception therefore changes no
observable mean on the current row.

Fixing the tilt, locations and orientations gives
$H_M\lesssim\sqrt{ab/N}$ since a sign change alters each
exceptional row's means by $O(\rho\sqrt b/N)$.
For the stronger advantage bound we use both tilts.

\paragraph{Cancellation below the anchor noise scale.}
Write $P_\tau$ for the law outside the pools.
It is independent of $\sigma$. The two tilts differ only on
the first group of directions in $U$. Each changes by
$O(\sqrt b)$, and each row has $O(n)$ reference observations
and anchors per coordinate, with changes $O(\sqrt{b/n})$.
The Gaussian distance bound implies
\begin{equation}\label{eq:tiltTV111}
 \|P_+-P_-\|_{\mathrm{TV}}\lesssim \min(1,\sqrt{nb}).
\end{equation}
Let $Q(d)$ be the product of the mixed pool laws when each
exceptional reference in specified block $i$ receives extra
mean $\rho d_i$, multiplied by the row's orientation.
Everything else in the pools, including the location-dependent
baseline means and anchors, is fixed by the locations and
orientations independently of the tilt. With first coordinates
taken after rotation, the actual displacement is
\[
 d_{\sigma,\tau,i}=\frac c{\sqrt n}\left(\frac1{1+\sigma\Delta}-1\right)
              \frac{-\tau\sqrt b\,h_i}{(w_i^\tau)_1}.
\]
In particular $\|d_{\sigma,\tau}\|\lesssim\sqrt b/N$ and
$\|d_{\sigma,+}+d_{\sigma,-}\|\lesssim b/N$, by subtracting
the reciprocals of the two denominators. Conditional on each
tilt the full law is the product $P_\tau\otimes Q(d_{\sigma,\tau})$.
This factorization uses equality of the filler baseline means
even if their normal depends on rows across several pools.
Indeed, a filler reference on row $i$ has mean
$c v_{i1}/\sqrt n$ and its calibration has mean $c$. Thus its
reference law depends only on its own row, and the calibration
law is constant. Conditioning only on the sign would generally
leave the two factors dependent through the common tilt.
For clarity, let $\mathcal B_i$ be the linear map taking a row vector to
its concatenated baseline anchor and reference means (including
all filler entries). The count bounds imply $\|\mathcal B_i\|_{\mathrm{op}}
\le C$ uniformly: there are at most $KC_1 n$ anchor entries
and $C_1 n$ reference entries, each with a coefficient vector
of norm $c/\sqrt n$. The row-specific additional specified-block
mean map on a pool position has operator norm at most
$\sqrt{T}$ in the displacement coordinates, where $T$ is the
fixed bound on its specified multiplicity. After subtraction of
the background mean, at $R>1$ an exceptional row thus has mean
$\pm(\rho \mathcal B_i z+\rho T_i' d)$ with $\|T_i'\|\le\sqrt T$;
at $R=1$ its mean is $\mathcal B_i(z-z_0)+T_i'd$, where $z_0$ is the
rotated background axis. All vectors in this description are
in the full retained row experiment after the common rotation.
Calibration and response means are constant across the entire
prior and their independent factors can be removed. This gives
both the bounded base shifts and the $O(\rho\|d\|)$ displacement
used in the pool estimates below, including when a filler block
spans several pools. In particular for $R>1$ the base shift is
$O(\rho)$ rather than merely $O(1)$; the zero background is
what gives the even-kernel estimate in this construction.

We give a fixed-reference proof of the product mixture bound,
so no differentiation of a growing product under a moving
probability measure is needed. Write $m_j$ for the pool sizes and
$S=\sum_j\rho^4/m_j\lesssim k^2\rho^4/N$.
For each pool, relative to its product background, set
$A(d)=m^{-1}\sum_i L_i(d)$ and $A_0=A(0)$. For $\|d\|\le1$,
write $L_i^{(r)}(sd)$ for the derivative of order $r$ along $d$
at $sd$, $0\le s\le1$. The derivatives are centered under the
background. By $1/A_0\le m^{-1}\sum_i1/L_i(0)$ and row independence,
\[
 E_0\frac{(A^{(r)}(sd))^2}{A_0}
 \le m^{-3}\sum_{i,j,k} E_0
      \frac{L_i^{(r)}(sd)L_j^{(r)}(sd)}{L_k(0)}.
\]
All off-diagonal terms vanish, including $k=i$ or $k=j$.
We verify the diagonal bounds at this \emph{fixed} denominator.
For an ordinary Gaussian shift $L_x$, let $x=x_0+st$,
where $t$ is the row's mean displacement along $d$.
For any nonnegative integrable function $f$, Gaussian tilting gives
\[
 E_0\frac{L_x^2}{L_{x_0}}f(X-x)
   =e^{\|x-x_0\|^2} E f(Z+x-x_0),\qquad Z\sim N(0,I).
\]
The derivative factors are $t^{\mathsf T}(X-x)$ and its square
minus $C=\|t\|^2$. Thus their inverse-weighted squared moments
are bounded by constants times $\|d\|^2$ and $\|d\|^4$,
respectively, since at $R=1$ we have $\rho=1$, $\|x_0\|=O(1)$
and $\|t\|=O(\|d\|)$. The unweighted moments satisfy the same
bounds by replacing $x_0$ by zero in the tilting identity;
$E_0[1/L_{x_0}]=e^{\|x_0\|^2}$.
At $R>1$ use $J_x=e^{-\|x\|^2/2}\cosh(x^{\mathsf T}X)$,
with $\|x\|=O(\rho)$ and $\|t\|=O(\rho\|d\|)$.
For $B=x^{\mathsf T}t$ and $A_x=\|x\|^2$, differentiating
$E_0J_xJ_y=\cosh(x^{\mathsf T}y)$ gives
\begin{align*}
 E_0(J_x')^2 &= C\sinh A_x+B^2\cosh A_x,\\
 E_0(J_x'')^2 &= (2C^2+B^4)\cosh A_x+4B^2C\sinh A_x.
\end{align*}
Both are $O(\rho^4\|d\|^{2r})$ for $r=1,2$;
$1/J_{x_0}\le e^{\|x_0\|^2/2}$ also controls the fixed-denominator
moments. The fair orientation is needed for the first derivative
at arbitrarily small positive $\rho$; without it, the squared
score at zero is $C$, only of order $\rho^2\|d\|^2$.
Only the displaced reference entries need bounded multiplicity;
all other data on the row are included in the bounded base shift.
Consequently, for $r=1,2$,
\[
 E_0\frac{(A^{(r)}(sd))^2}{A_0}
       \lesssim \frac{\rho^4}{m}\|d\|^{2r}.
\]

Under the baseline pool law let $u_j=A_j(d)/A_j(0)-1$ and
$\ell_j=A_j'(0)[d]/A_j(0)$. Both are centered. Integration
along the displacement segment in $L^2$ gives
\[
 E u_j^2\lesssim\frac{\rho^4}{m_j}\|d\|^2,
 \qquad E(u_j-\ell_j)^2\lesssim\frac{\rho^4}{m_j}\|d\|^4.
\]
Expectations in what follows are under the fixed baseline $Q(0)$.
Since the pools are independent, the subset products
$\prod_{j\in I}u_j$ for distinct nonempty subsets $I$ are
orthogonal: some index occurs only once and has mean zero.
Let $v=\sum_j E u_j^2$. Then the exact squared norm of the
nonlinear product remainder is
\[
 E\left(\prod_j(1+u_j)-1-\sum_j u_j\right)^2
 =\prod_j(1+E u_j^2)-1-v\le e^v-1-v.
\]
The local remainders $u_j-\ell_j$ are also centered and
orthogonal to every product involving at least two distinct
pools. Hence the squared norm of the full linearization
remainder is at most $C S\|d\|^4+e^v-1-v$.
For the actual displacements $v\lesssim S\|d\|^2
=O(a^2 b/N)$, so $v\le1$ eventually. In particular the squared norm of the linear term is bounded by
$CS\|d\|^2$, since the centered terms from different pools are
orthogonal. For the remainder use $e^v-1-v\le C v^2$ for $v\le1$;
its squared norm is at most $C(S+S^2)\|d\|^4$.
Taking square roots by Cauchy--Schwarz gives
\begin{align}
 \|Q'(0)[d]\|_1&\lesssim\sqrt S\|d\|,\label{eq:poolDer111}\\
 \|Q(d)-Q(0)-Q'(0)[d]\|_1
   &\lesssim (\sqrt S+S)\|d\|^2.\label{eq:rem111}
\end{align}
The first line follows by summing the variances of the
$\ell_j$. The second retains the location uncertainty even when
$0<na<1$: then $k=1$, $\rho^2=na$, and all local estimates
still hold. This proof uses only single-row Gaussian moments,
independence of pools and finite product expansion; the stated
remainder is needed only on the actual small-displacement scale.

Finally mix $\tau$ equally under either target sign. Put
$D_\tau=d_{+,\tau}-d_{-,\tau}$. In the difference of the
two mixed laws, the linear contribution is
\[
 \tfrac12(P_+-P_-)\otimes Q'(0)[D_+]
 +\tfrac12P_-\otimes Q'(0)[D_++D_-].
\]
By \eqref{eq:tiltTV111}--\eqref{eq:rem111} and $k\rho^2=na$,
the advantage is at most a constant times
\[
 \frac{a}{\sqrt N}\big(\sqrt b\min(1,\sqrt{nb})+b\big)
      +\frac{ab}{N^{3/2}}+\frac{a^2b}{N}
 \ \lesssim\ \frac{ab}{\sqrt N\sqrt{b+1/n}} .
\]
For the last comparison, when $nb\le1$ the leading term is
$a\sqrt{n/N}\,b$ and the other terms are $O(ab/\sqrt N)$;
when $nb\ge1$ all terms are $O(a\sqrt{b/N})$ since $a,b$ are
bounded. In both cases the constants remain uniform as $a,b\downarrow0$.
The capacity bound also gives $G_M\lesssim b/\sqrt N$.
This completes the proof of Theorem~\ref{thm:product110}.

\paragraph{Assembly of the bounds and their uniformity.}
All the estimates above refer to the same conditional experiment:
fixed $K\ge4$, $R$, exact sharing, three specified blocks with
at most $AN$ entries each, fewer than $K$ hit rows in every
remaining block, and the two-sided anchor and total row count
bounds of Section~\ref{sec:gap107}. The asymptotic calibration
neighborhood and separation in Section~\ref{sec:group105} are
unchanged. Constants may depend on these fixed bounds, $\eta$,
and the asymptotic experiment constants, not on the realized
mask, the relative sizes of the deficits or the parameter in
its neighborhood. The sufficient size threshold also depends
on when those neighborhood and count bounds hold. The arguments
do not assert uniformity over a sequence of caps tending to one from above.

For $ab=0$, the independent or planar table has zero deficit,
and Theorem~\ref{thm:cap110} yields $H_M=G_M=0$. For $ab>0$,
write $z_n=\sqrt{b+1/n}$ and $f=b\min(1,a/z_n)$.
The six-table computation gives
$\min(a,b,\eta)\le h/n\le\min(a,b)$, hence the stated comparison
with $\min(a,b)$ since $a\le3,b\le2$ and $\eta$ is fixed.
For the positive-advantage lower bound use the equal mixture of
the single-block rule and the volume rule. Set $c_2=\eta/256$.
If $e\ge c_2 b$, the first rule has advantage at least a constant
times $b/\sqrt N$. Otherwise $e<\eta/4$ and
$b\le64(e+t^2)/\eta$ implies $t^2\ge\eta b/128$.
The volume rule has advantage at least a constant times
$ab/(\sqrt N z_n)$: the function $x^2/(x+n^{-1/2})$ is increasing
for $x\ge0$, and $\|d\|\gtrsim\sqrt b$. Both component rules
are nonnegative at every parameter; this case split is used only
in the proof, not to select a rule from the unknown frame.
Thus the single randomized rule achieves $\gtrsim f/\sqrt N$
uniformly, including both subunit deficits. The opposite-pair
argument in this section independently gives $H_M\gtrsim\sqrt{ab/N}$.

Take the fixed threshold $0<\delta\le1$ small enough for the
construction in Section~\ref{sec:upper111}. If $\max(a,b)\ge\delta$,
then $\min(a,b)\le ab/\delta$ and
$f\ge (\delta/\sqrt3)\min(a,b)$: for $a\ge\delta$ use
$z_n\le\sqrt3$, and for $b\ge\delta$ apply the inequality to
both terms in $f=\min(b,ab/z_n)$. The two upper bounds from
Theorem~\ref{thm:cap110} therefore suffice on this entire branch.
Otherwise the constructed pair gives the distance upper bound.
The mixed prior in Section~\ref{sec:upper111} is supported on
admissible parameters for each sign. Equal prior sign weights
bound $G_M$ from above by half the total variation distance of
the two mixtures, without assuming the prior is least favorable.
For any $b>0$,
\[
 \frac{b}{z_n}\le\sqrt b\min(1,\sqrt{nb})\le
 \frac{\sqrt2 b}{z_n}.
\]
Since $z_n\le\sqrt3$ and $a\le3$, all the remaining error terms
in the reflection bound are $O(ab/(\sqrt N z_n))$. The capacity
bound supplies $O(b/\sqrt N)$ as well. This closes the two positive
rates with the same quantifiers and no lower cutoff on $a$ or $b$.
The equality statement about $h$ is independent of this rate argument.

\paragraph{Size of the nearest-pair gap.}
One consequence, restricted to the positive branch, is the equivalent
ratio formula
\[
 \frac{G_M}{H_M}\asymp
 \sqrt{b/a}\min(1,a/z_n)
 \lesssim\frac{\sqrt b}{(b+1/n)^{1/4}} .
\]
Here the final inequality means an upper bound up to a fixed constant.
Indeed for $a\le z_n$ the ratio expression increases as $\sqrt a$;
for $a\ge z_n$ it decreases as $1/\sqrt a$. Its algebraic maximum
occurs at $a=z_n$, whether or not that value is realizable by a mask.
The expression is also at most $\sqrt a$ because $z_n\ge\sqrt b$.
In particular the ratio is $O(\min(\sqrt a,b^{1/4}))$.
Along any sequence of positive regular masks it tends to zero
if and only if $\min(a,b)\to0$: if the minimum does not tend to
zero there is a subsequence on which the displayed ratio is bounded
below. Equivalently, the divergence of $H_M/G_M$ is characterized by
$h/n\to0$ on this branch. No ratio is assigned to $H_M=G_M=0$,
and no conclusion about pre-design risk is implied.
\subsection{A symmetric family with explicit directions}
\begin{proposition}[simultaneous approach]\phantomsection\label{prop:tilt110}
Let $K\ge4$, $R=1$, and $n,s,t$ be multiples of three with
$0<s,t\le n/4$. Use one entry per specified incidence. Set
$a=s/n$ and $b=t/n$. Take $(K-3)n+s$ common rows,
$(n-s+t)/3$ rows missing just $i$ for each $i$, and $(2n-t)/3$
rows hitting just $i$ for each $i$. Use the count conditions
of Theorem~\ref{thm:product110}. Then
\[
 h=n\min(a,b),\quad H_M\asymp\sqrt{ab/N},\qquad
 G_M\asymp \min(b,a\sqrt b)/\sqrt N.
\]
\end{proposition}
\begin{proof}
The single, pair-union and pair-intersection capacities are
$(5-a-b)/3$, $(8-2a-b)/3$ and $(2-b)/3$, so $\eta=1/3$ works.
Theorem~\ref{thm:product110} gives all the rates. Here is an
explicit alternative to the implicit triangle construction for
the product distance and the $a\sqrt b/\sqrt N$ upper bound.
Choose three unit vectors $p_i$ at
$120$ degrees in a plane and a unit vector $z$ orthogonal to
that plane. On rows missing only $i$ put
\[
    \frac{\sqrt{1-a}\,z+\sqrt b\,p_i}{\sqrt{1-a+b}} .
\]
On rows hitting only $i$ put the planar unit vector perpendicular
to $p_i$ obtained by a quarter turn. On the common rows put $s$
copies of $z$ and $n$ of each remaining axis. The mixed terms
cancel by $\sum_i p_i=0$. The three groups supply respectively
$1-a,0,a$ on $z$ in units of $n$ and $b/2,1-b/2,0$ on each
planar coordinate, by $\sum_i p_ip_i^{\mathsf T}=(3/2)I_2$
on the plane. Use normals proportional to
\[
                   p_j+\frac{\sqrt b}{2\sqrt{1-a}}z .
\]
Since $p_i^{\mathsf T}p_j=-1/2$ for $i\ne j$, all hit rows
annihilate their required normals except the common $z$ rows.
Rotate and correct loadings as in Section~\ref{sec:capProof110}.
On each exceptional row the opposite mean difference has norm
$O(\sqrt b/N)$, proving the distance upper bound. Mix the $s$
locations within disjoint pools among $n+s$ common positions,
using a remaining axis as background. The ordinary likelihood
calculation in \eqref{eq:mom107} now has second moments of the
likelihood differences of order at most $b/N^2$. The location
shift itself is bounded under the anchor and row count assumptions.
Thus the product divergence is $O(s^2 b/N^3)$, as required.
\end{proof}

For fixed $s=3$ compare $t=3$ with $t=3\lfloor n/12\rfloor$.
Both have the same $h=3$. The latter has advantage of order
$N^{-3/2}$, the former of order $N^{-2}$. Their distances
have orders $N^{-1}$ and $N^{-3/2}$ respectively, in the same
order of comparison. Even with a fixed number of informative
blocks and bounded multiplicities the shortfall does not give
a uniform lower bound of order $h/N^{3/2}$.

\paragraph{A joint summary that still loses power.}
The preceding example fixes only the capacity shortfall. A stronger
comparison follows by exchanging $s$ and $t$ in
Proposition~\ref{prop:tilt110}. Take $K=4$, $n=3k^2$, $k\ge4$,
and compare $(s,t)=(3,3k)$ with $(3k,3)$. Both masks have the
same size, three specified block counts, and exact row-erasure cost
$h=3$. In fact each block misses $(5n-s-t)/3$ rows, and the
product $ab=k^{-3}$ agrees exactly. Their nearest-pair distances
are both of order $N^{-5/4}$, not necessarily exactly equal.
Yet the two advantages have orders $N^{-7/4}$ and $N^{-3/2}$,
respectively. The ratio grows as $N^{1/4}$. This uses the same
anchor counts, filler partition and one entry per specified hit
in each design; the row-degree histograms are not identical.

More generally, within this family, $0<a\le b\le1/4$ and the
exchange of $a,b$ preserves the block counts, $h$, and the
product distance proxy $ab$. For the unit-row rate proxy
$g(a,b)=\min(b,a\sqrt b)$ the exchanged ratio is
\[
 \frac{g(b,a)}{g(a,b)}=\min\{b^{-1/2},\sqrt{b/a}\}\le a^{-1/4}.
\]
Equality holds at $b=\sqrt a$ when that value is admissible.
Since a positive integral deficit has $a\ge1/n$, the exchange
loss is at most of order $N^{1/4}$, attained by the displayed
sequence. Any positive estimate using only the common summary
$(N,|E_1|,|E_2|,|E_3|,h,ab)$ incurs worst-case symmetric
multiplicative distortion at least of order $N^{1/8}$ on that
pair, by the geometric-mean bound. This does not apply to an
estimate supplied with the exact value of $H_M$ or the full row
histogram. It is a consequence of the matching statistical rates,
not of the ambiguity or frame feasibility criteria alone.

\paragraph{Even the whole capacity-erasure profile is insufficient.}
For the same exchanged masks, \eqref{eq:residual188} gives the identical
profile $h_j=(3-j)_+$ for every integer budget $j\ge0$. Thus even
augmenting the common summary by the complete optimal residual-capacity
curve leaves the $N^{1/8}$ worst-case multiplicative distortion unchanged.
This is a direct consequence of the existing rate comparison and the
capacity identity, not a new recovery or frame theorem. The curve is
an optimum over row erasures, not the list of capacities for all
specific erased subsets. The comparison does not identify optimal
risk-based erasures and does not exclude the exact $H_M$ as additional
information.

\paragraph{Reversing the distance ordering.}\label{sec:reverse218}
The same family also rules out a monotone calibration of the exact
$H_M$ even when the entire optimal capacity-erasure curve is supplied.
Let $K=4$, $n=3k^2$ and fix $0<\lambda<1$. Compare the masks
\[
 A:(s,t)=(3,3k),\qquad B:(s,t)=(3\lfloor\lambda k\rfloor,3).
\]
For all sufficiently large integers $k$, both have $h=3$, and
\eqref{eq:residual188} gives $h_j=(3-j)_+$ for every integer $j\ge0$.
Write $d=\lfloor\lambda k\rfloor$. Proposition~\ref{prop:tilt110}
applies with the same uniform constants: $a_A=k^{-2}$, $b_A=k^{-1}$,
$a_B=d/k^2$, $b_B=k^{-2}$. Their products have ratio $d/k\le\lambda$.
Consequently $H_B/H_A\le (C_0/c_0)\sqrt\lambda$, where $C_0,c_0$
are the upper and lower distance constants in that proposition.
Choose $\lambda<(c_0/C_0)^2$ once and for all. This forces $H_B<H_A$
for every sufficiently large $k$, without evaluating either exact distance.
The gain rate proxies (including the common factor $N^{-1/2}$) are
\[
 g_A=k^{-5/2}/\sqrt N,\qquad g_B=d k^{-3}/\sqrt N,
\]
so $G_B/G_A\asymp d/\sqrt k\asymp N^{1/4}$ for this fixed $\lambda$.
In particular every positive prediction nondecreasing in $H_M$ with
$N$ and $(h_j)_{j\ge0}$ fixed has worst symmetric multiplicative
error $\Omega(N^{1/8})$ on this pair: if its error is at most $D$,
then $G_B/D\le f(H_B)\le f(H_A)\le DG_A$.
This is a direct consequence of the matched rates, not a new rate theorem.
Unlike the exchanged pair above, these masks need not match the three
specified block counts. The conclusion does not exclude nonmonotone
use of the exact distance, or estimates using additional mask summaries.

\section{The role of the observation channels and the loss}\label{sec:channels218}
\subsection{What the anchor channel rules out}
Here return to the exact frame constraint \eqref{eq:cap105}, with
any fixed $K\ge2$, and omit the anchor observations only. Write
$G_M^{\mathrm{no\,anchor}},H_M^{\mathrm{no\,anchor}}$ for the resulting
experiment. The following finite-size criterion isolates a
rotational ambiguity even when the reference data are dense.

\begin{proposition}[anchor ablation at a complete column]\phantomsection\label{prop:anchor144}
Suppose $0<\Delta\le\epsilon<\min(1,c)$ and
$q=1-2\Delta/(1+\epsilon)>0$. If
\begin{equation}\label{eq:anchor144}
 \epsilon^2\ge c^2(1-q^2),
\end{equation}
then the anchor-free experiment has zero advantage and distance
on every mask, for every known partition and every $\xi\ge0$.
Conversely, if some column hits every row, the inequality is
necessary for zero advantage or zero distance. In particular the
anchor-free complete-column threshold has order $\sqrt\Delta$
as $\Delta,\epsilon\to0$.
\end{proposition}
\begin{proof}
Take $u_+=\epsilon$, $u_-=\epsilon-2\Delta$ and $v=\epsilon-\Delta$.
They obey the margin and neighborhood constraints. Let $Q$ be a
rotation in the first two coordinates with $e_1^{\mathsf T}Qe_1=q$.
Set every $F_j^-=cq e_1$, every $F_j^+=cq Qe_1$; take any unit
flat exact frame $V^-$ and $V^+=V^-Q^{\mathsf T}$. Both frames
satisfy the cap for every $R\ge1$. The first loading is within
$c(1-q)$ of $ce_1$; the second is at distance $c\sqrt{1-q^2}$.
The latter dominates the former. Hence \eqref{eq:anchor144}
ensures admissibility, even at $\xi=0$. All reference products
are unchanged, and the calibration means agree since
$(1+u_+)q=1+u_-$. Responses agree as well. This proves sufficiency.

For necessity, identical laws give the same response parameter.
For a complete column equality of its reference mean vector and
the two frame identities imply $\|F^+\|=\|F^-\|=d>0$.
The calibration means and separation give
\[
 \frac{F_1^+}{F_1^-}=\frac{1+u_-}{1+u_+}
 \le 1-\frac{2\Delta}{1+\epsilon}=q.
\]
The angle between any admissible loading and $e_1$ has sine
at most $\epsilon/c$: the distance from $ce_1$ to its ray
is $c$ times that sine, and its first coordinate is positive.
Thus $F_1^+/F_1^-\ge F_1^+/d\ge\sqrt{1-\epsilon^2/c^2}$.
This forces \eqref{eq:anchor144}.

\paragraph{Compact mean sets.}\label{sec:compact144}
If the inequality fails, the two mean sets are compact and disjoint.
The finite-experiment argument below shows that both distance and
advantage are then strictly positive, without requiring anchors.
In fact let $k_0=\sqrt{1-\epsilon^2/c^2}>q$. Write $d_\pm=\|F^\pm\|$
for the complete column of an arbitrary opposite pair, $e$ for its
reference mean-vector difference, $y$ for its calibration mean
difference (positive sign minus negative sign), and $w=v_+-v_-$.
The frame identities imply $|d_+-d_-|\le\|e\|$. The angular
bound gives $F_1^+\ge k_0d_+$, while $F_1^-\le d_-$.
Since $u_+-u_-\ge2\Delta-|w|$, we have
\begin{align*}
 y &\ge [(1+u_+)k_0-(1+u_-)]d_-
              -(1+\epsilon)k_0\|e\|\\
   &\ge (c-\epsilon)(1+\epsilon)(k_0-q)
              -(c+\epsilon)|w|-(1+\epsilon)k_0\|e\|.
\end{align*}
The response mean-vector difference has norm $\sqrt l|w|$.
Cauchy--Schwarz, applied to these three disjoint groups of
coordinates, gives the explicit lower bound
\[
 H_M^{\mathrm{no\,anchor}}\ge
 \frac{(c-\epsilon)(1+\epsilon)(k_0-q)}
 {2\sqrt{1+(c+\epsilon)^2/l+(1+\epsilon)^2k_0^2}}.
\]
This controls the nearest-pair distance on the identifiable side
of the threshold, not the minimax advantage rate.
\end{proof}
The criterion is an ablation of an observation channel, not a
claim that the anchor count in the original experiment is optimal.
If calibration is omitted, $u$ is unobserved; if response is
omitted, $v$ is unobserved. In either case holding the remaining
parameters fixed and changing only the omitted scalar across the
margin gives identical laws. These elementary obstructions and
Proposition~\ref{prop:anchor144} explain why the side channels
cannot in general be discarded. The exact anchor-free converse
uses a complete column and does not extend to arbitrary sparse
masks without further arguments.

\subsection{Finite-experiment duality and the error criterion}
\label{sec:risk145}
For a fixed finite mask in any of the compact Gaussian classes here,
let $\mathcal M_+,\mathcal M_-$ be its two nonempty compact mean sets.
Let $\mathcal P_+,\mathcal P_-$ be the sets of densities obtained by
mixing the corresponding Gaussian laws over arbitrary probability
measures on the mean sets. Define
\[
 d_M=\min_{p\in\mathcal P_+,\,q\in\mathcal P_-}
                 \tfrac12\|p-q\|_1.
\]
The following distinction is useful for interpreting all of the
mixture converses in the paper. Classical minimax duality
\cite{sion1958} gives
\begin{equation}\label{eq:risk145}
 2G_M=\min_{\substack{0\le\pi\le1,\ p\in\mathcal P_+,\\
                               q\in\mathcal P_-}}
                  \|\pi p-(1-\pi)q\|_1,
 \qquad
 \frac{d_M}{2-d_M}\le 2G_M\le d_M.
\end{equation}
The unweighted convex-hull distance $d_M$ is the classical optimal
power-minus-size gap of Kraft's theorem (see \cite[discussion of Kraft's Theorem~5]{bertanha2020}). It is not itself
the exact maximum-error criterion. In our small-advantage regimes
\eqref{eq:risk145} nevertheless gives $d_M\asymp G_M$. In contrast,
the minimum total variation between individual opposing Gaussian
laws is exactly $2\Phi(H_M)-1$. Thus the matching rates in
Theorems~\ref{thm:one107}, \ref{thm:bridge107}, \ref{thm:window108}
and \ref{thm:product110} quantify a mask-dependent gap between
point separation and mixture separation (where the respective
hypotheses and rate statements apply). Theorem~\ref{thm:cap110}
computes the zero set, not a general positive matching rate.
The generic duality does not evaluate either distance for these
constrained parameter families; the explicit tests and feasible
mixtures supply that missing quantitative step.
In particular, equal-prior mixtures give valid upper bounds on
$G_M$, but their minimum total variation divided by two need not
be the exact worst-parameter advantage.

To justify the formula, Gaussian densities depend continuously in
$L^1$ on their means. On either compact mean set this map can be
uniformly approximated in $L^1$ by finite sums of fixed densities
weighted by a continuous partition of unity on a finite open cover.
Integrating those approximations shows that weak convergence of
mixing probabilities implies norm convergence of their mixture
densities. Thus $\mathcal P_\pm$ are compact and convex by weak
compactness of probabilities on compact metric spaces. They equal
the closed convex hulls of the individual densities. The signed
hull $D=\{\pi p-(1-\pi)q\}$ is likewise compact and convex in $L^1$.
The randomized test with probability $(1+\psi)/2$ of declaring plus,
where $\|\psi\|_\infty\le1$, has worst-case gain
$\tfrac12\inf_{g\in D}\int\psi g$. The pairing is bilinear,
continuous for the weak-star topology on the $L^\infty$ unit ball
at fixed $g$ and continuous for the norm topology on $D$ at fixed
$\psi$. The test ball is weak-star compact by Banach--Alaoglu.
These are the convexity, continuity and compactness hypotheses of
Sion's theorem \cite{sion1958}. Interchanging the extrema gives
$\inf_{g\in D}\sup_{\|\psi\|_\infty\le1}\int\psi g=\min_{g\in D}\|g\|_1$.
The minimum is attained by compactness of $D$; the maximum is
attained because the infimum of weak-star continuous pairings is
upper semicontinuous on the compact test ball.

For the inequalities, the choice $\pi=1/2$ proves the upper bound.
For any weighted pair, interchange the labels if necessary so
$\pi\ge1/2$, and set $t=2\pi-1$. The signed density has total mass
$t$, so its norm is at least $t$. On $A=\{p\ge q\}$ its integral
is at least $\pi\int_A(p-q)\ge\pi d_M$. Its norm is therefore also
at least $2\pi d_M-t=d_M-(1-d_M)t$. The maximum of these two
bounds is at least $d_M/(2-d_M)$ for $0\le t\le1$.
This inequality is sharp for general laws: take $p=(d,1-d)$,
$q=(0,1)$ on two points and $\pi=1/(2-d)$, for $0<d<1$.
We do not claim sharpness of this constant within the matrix model.

Even for Gaussian mean families a balanced sign prior need not
be least favorable. For the null $\mathcal N(0,1)$ against
$\mathcal N(a,1)$ or $\mathcal N(-a,1)$, reflection symmetrizes
the test, so the alternative mixture has equal weights internally.
With balanced sign priors the likelihood-ratio test rejects for
$|X|>t_a=\operatorname{arcosh}(e^{a^2/2})/a$.
As $a\downarrow0$, $t_a\to1$ and its two error probabilities
converge to $2\Phi(-1)$ and $1-2\Phi(-1)$, which differ.
This unique Bayes test (up to null sets) cannot attain its
average error as a uniform bound; the minimax test exists by
weak-star compactness, so the inequality is strict for small
positive $a$. This counterexample is a separate Gaussian experiment,
not a counterexample to our mask-specific rate theorems.

Finally, the two mixture sets intersect if and only if the two
mean sets intersect. Indeed Gaussian convolution is injective
on probability measures by its nonvanishing characteristic
function. A common mixture would therefore give a probability
measure supported on both mean sets. Compactness and
\eqref{eq:risk145} prove $G_M=0$ if and only if $H_M=0$,
including when an auxiliary channel is removed. This is a
fixed-size statement; it does not imply a uniform rate as the
mean sets, dimension and mask vary with $N$.
\subsection{Comparison with recovery and general composite tests}\label{sec:compare173}
The following comparisons concern what the cited guarantees imply,
not whether their methods could be adapted to this experiment.

\paragraph{Convex means and unions.}
The Gaussian closest-point argument in
\cite[Sec.~2.3.1]{goldenshluger2015testing} needs convex mean sets.
Even a fixed-sign slice of our mean set is nonconvex when the anchors
are retained in every coordinate: with $u,v,F$ fixed, both $V$ and $-V$
are allowed. Averaging their means makes all anchors zero, forcing
$V=0$ in any representation of that average, contrary to
\eqref{eq:cap105}. Convexifying the distributions instead retains
mixtures, as in \eqref{eq:risk145}. The union-of-hypotheses result
\cite[Prop.~3.1]{goldenshluger2015testing} already aggregates pairwise
detectors through a matrix norm. For the elementary hypercube example
in the introduction, its singleton-pair affinity matrix has one row
with $2^s$ entries $\exp(-a^2/8)$; its norm is
$2^{s/2}\exp(-a^2/8)$, exceeding one for $s\ge1$ and $a\le1$.
This particular application gives no nontrivial risk bound. It is
not an impossibility result for all union decompositions or detectors.
The separation results of \cite[Thms.~3.1, 3.6]{blanchard2018}
already show that geometry affects fixed-total-error separation rates.
Our comparison fixes the experiment, not the target total error.

\paragraph{An obstruction to a finite convex representation.}
The preceding nonconvexity is stronger than the failure of a single
convex description. Select one anchor for each row and coordinate,
and let $P$ denote this coordinate projection of the mean vector.
Under \eqref{eq:cap105}, $\|P\mu\|=c\|V\|_F/\sqrt n=K$.
For two different frames the projected midpoint has strictly smaller
norm, by strict convexity of the Euclidean ball. Thus a convex subset
of a sign's mean set can contain only one frame. The parameter space
contains a continuous family of frames obtained by rotating an
orthonormal basis repeated $n$ times; fixing $u=\Delta$, $v=0$ and
all $F_j=ce_1$ gives a positive-sign law for every such frame.
Consequently neither sign mean set (use $u=-\Delta$ for the other)
is a finite or countable union of convex subsets when every anchor
coordinate is observed.

Even some approximate convex covers must be large. Start with the
same repeated basis and independently change the signs of its $N$
rows. If two sign strings differ at $d$ places, their anchor midpoint
has norm $K\sqrt{1-d/N}$. Its distance from the anchor projection of
the legal mean set is at least $K(1-\sqrt{1-d/N})$, hence so is the
full mean-space distance. A greedy Hamming packing gives at least
$2^N/\sum_{j=0}^{\lfloor N/4\rfloor}\binom{N}{j}$ sign strings at
mutual distance greater than $\lfloor N/4\rfloor$. The denominator
is at most $2^{N H_2(1/4)}$, where $H_2$ is binary entropy: sum the
binomial probabilities at success probability $1/4$ and use the
smallest weight on this range. Thus any cover of a sign mean set by
convex sets contained in its Euclidean $\delta$-neighborhood, for
$\delta<K(1-\sqrt{3}/2)$, needs at least
$2^{N(1-H_2(1/4))}$ pieces. Each piece can contain at most one of the
packed means, since it must also contain their midpoint if it
contains two. This elementary obstruction concerns covers in the
native observed mean coordinates with all anchor coordinates
retained, not complexity of arbitrary inference algorithms.
It strengthens the distinction from the finite-union hypothesis
of \cite[Sec.~1]{juditsky2020union}; it does not rule out other
parameterizations, reductions, or distribution-space techniques.

\paragraph{Bounded perturbations and statistical advantage.}
A deterministic comparison makes the difference from optimal
recovery explicit (cf. \cite{donoho1994}). Replace the Gaussian
error by an arbitrary vector of Euclidean norm at most $s$, leaving
the two compact opposing mean sets unchanged. Their closed
$s$-neighborhoods are disjoint exactly when $s<H_M$: necessity
at equality or above uses the midpoint of a closest pair, and
sufficiency is the triangle inequality. In the disjoint case a
sign rule is always correct. In the intersecting case even a
randomized rule cannot guarantee correct probability above $1/2$
at the common observation, and guessing attains $1/2$. Thus the
robust deterministic advantage is exactly $\tfrac12\mathbf1_{\{s<H_M\}}$.
For the two masks $A,B$ in Section~\ref{sec:prodProof110} with the
same optimal capacity-erasure curve and $H_B<H_A$, take any
$s\in[H_B,H_A)$. Mask $A$ then permits exact robust sign recovery
and $B$ does not, while under the original Gaussian experiment
$G_B/G_A\asymp N^{1/4}$. This is an opposite ranking under two
different noise criteria, not a contradiction of classical
optimal recovery, nor a claim about squared-error estimation.

\paragraph{Why approximating risk is not enough.}
An upper bound on the maximum sign error gives a lower bound on gain
only after subtraction from $1/2$. In the two designs of
Theorem~\ref{thm:bridge107}, at $r=1$ both risks tend to $1/2$,
so their ratio tends to one although the ratio of gains has order
$\sqrt N$. A multiplicative approximation to error therefore does
not imply a multiplicative approximation to gain. For the same reason,
fixed-confidence recovery results such as
\cite[Prop.~3.2]{juditsky2020union}, which compare estimation radii
with a repetition allowance, do not directly identify our rates.
There is nevertheless a direct implication for estimation: for any
estimate $\widehat t$ of $t=u-v$ and any $0\le d<\Delta$,
\[
 \sup_{\theta\in\Theta}P_\theta(|\widehat t-t|>d\mid M)
 \ \ge\ R_M .
\]
Indeed, the sign of $\widehat t$ is wrong only when its error in
estimating $t$ is at least $\Delta$. Taking its maximum sign error
and then using the definition of $R_M$ proves the inequality.
Consequently a radius smaller than $\Delta$ cannot achieve any
fixed error bound strictly below $1/2$ along the above designs for
all sufficiently large $N$. This elementary transfer is not a
matching estimation-rate result.

\paragraph{Decision and matrix targets.}
The decision rule of \cite[Assumption~1 and Lemma~3]{yata2021}
uses linear mean and welfare maps on a convex symmetric parameter
class. Neither the frame constraint nor the bilinear mean map here
fits those assumptions in the native parameterization. Moreover,
regret weights the sign error by the welfare contrast, whereas our
loss is unweighted; on the fixed-gap slice the weights coincide up
to scale. Randomization and failure of a linear threshold are already
known for regret under partial identification
\cite[Thm.~3]{montiel2026}. Our claim is not priority for either.

The deterministic sampling conditions of \cite{pimentel2015deterministic}
address the number of rank-constrained completions of observed entries.
Our exact-ambiguity criterion concerns equality of the entire observed
law across two calibrated sign classes, with anchors and a response
channel. It does not characterize matrix completion.
For matrix recovery, \cite[Thm.~2]{chatterjee2019completion} uses
asymptotic graphon support and global approximation. In contrast,
\cite[full version, Thms.~2, 4--5, 9]{chenxi2025} gives exact
connectivity obstructions, resistance-dependent squared error for
additive models and path-based bounds for rank one. Their experiment
has noisy matrix entries; our calibrated target is a contrast of two
scalars observed through additional channels. Thus neither a
connectivity criterion nor a resistance bound for entrywise recovery
alone proves the two equal-margin designs' gain ratio or the joint
capacity crossing in Theorems~\ref{thm:window108}, \ref{thm:cap110}
and~\ref{thm:product110}. The matching rates and exact capacity
criterion, under their respective assumptions, are the claims here.

\end{document}